%% file: main.tex
\pdfoutput=1
\documentclass{article}

\usepackage{microtype}
\usepackage{graphicx}
\usepackage{booktabs}
\usepackage{multirow}
\usepackage{hyperref}
\usepackage[preprint]{icml2026}

\usepackage{amsmath}
\usepackage{amssymb}
\usepackage{mathtools}
\usepackage{amsthm}
\usepackage{enumitem}

\theoremstyle{plain}
\newtheorem{theorem}{Theorem}
\newtheorem{proposition}{Proposition}
\newtheorem{lemma}{Lemma}
\newtheorem{corollary}{Corollary}
\theoremstyle{remark}
\newtheorem{remark}{Remark}

\newenvironment{formalstatement}[3]{%
  \par\medskip\noindent\textbf{#1~\ref{#2} (Formal Statement: #3).}\itshape\ %
}{\par\medskip}

\newcommand{\R}{\mathbb{R}}
\newcommand{\E}{\mathbb{E}}
\newcommand{\Prob}{\mathbb{P}}
\newcommand{\Sphere}{\mathbb{S}}
\newcommand{\Unif}{\mathrm{Unif}}
\newcommand{\Tr}{\mathrm{Tr}}
\newcommand{\Cov}{\mathrm{Cov}}
\newcommand{\Span}{\mathrm{span}}
\newcommand{\ind}{\mathbf{1}}
\newcommand{\cur}{\mathrm{cur}}
\newcommand{\pre}{\mathrm{pre}}
\newcommand{\rev}{\mathrm{rev}}
\newcommand{\old}{\mathrm{old}}
\newcommand{\newv}{\mathrm{new}}
\newcommand{\eff}{\mathrm{eff}}
\newcommand{\exact}{\mathrm{exact}}
\newcommand{\drift}{\mathrm{drift}}
\newcommand{\oprod}[2]{\prod_{#1}^{\rightarrow #2}}

\icmltitlerunning{Why Edits Erase Untouched Facts: Capacity Separation in Delta-Rule Memory}

\begin{document}

\twocolumn[
  \icmltitle{Why Edits Erase Untouched Facts:\texorpdfstring{\\}{ }Capacity Separation in Delta-Rule Memory}

  \icmlsetsymbol{corr}{*}

  \begin{icmlauthorlist}
    \icmlauthor{Zhecheng Hu}{fudan}
    \icmlauthor{Yuanyi Xu}{fudan}
    \icmlauthor{Siyu Li}{ruc}
    \icmlauthor{Zhixu Li}{ruc,corr}
    \icmlauthor{Wei Wang}{fudan,corr}
  \end{icmlauthorlist}

  \icmlaffiliation{fudan}{Fudan University, Shanghai, China;}
  \icmlaffiliation{ruc}{Renmin University of China, Beijing, China}

  \icmlcorrespondingauthor{Zhixu Li}{zhixuli@ruc.edu.cn}
  \icmlcorrespondingauthor{Wei Wang}{weiwang1@fudan.edu.cn}
  \icmlkeywords{Linear Attention, Delta-Rule Memory, Associative Memory, Capacity Separation, Mechanistic Interpretability}

  \vskip 0.3in
]

\printAffiliationsAndNotice{\textsuperscript{*}Corresponding authors. }

\begin{abstract}
Modern linear sequence models store and overwrite key-value associations in a fixed-size matrix memory via delta-rule writes. Tying erasure to writing through one coupled gate creates a retention barrier: repeatedly editing one set of facts erases untouched facts, even when every edit is reverted so the final dictionary matches the initial one. Although a matrix memory has area equal to its key times value dimension, we prove that coupled delta updates with arbitrary unit keys cap reliably retrievable writes at linear in the key dimension alone. This deterministic barrier holds across insertion and revision passes, even with per-channel forgetting or separate erasure. As an idealized reference, Exact-Diff cancels revision history at stable keys given external old values; under random keys and values, its achievable load scales with the matrix area. On correlated dialogue streams, passing old values only to decoupled GDN-2 gates offers little benefit in our scaffold, whereas opening its write vector learns approximate subtraction yet still trails Exact-Diff under repeated edits. Controlled sweeps, causal surgery on a frozen language model, and a fixed-budget Wikipedia replay confirm why the write interface governs revision capacity and where dense matrix memory yields to explicit archives.
\end{abstract}

\input{sections/01_intro}
\input{sections/02_theory}
\input{sections/03_controlled}
\input{sections/04_gdn13b}
\input{sections/05_boundaries}
\input{sections/06_related}
\input{sections/07_conclusion}

\section*{Impact Statement}

This paper presents theoretical and mechanistic work aimed at understanding memory capacity and failure modes in linear fast-weight sequence models. There are many potential societal consequences of advancing machine learning architectures, none which we feel must be specifically highlighted here.

\bibliography{references}
\bibliographystyle{icml2026}

\newpage
\appendix
\onecolumn
\input{appendix/A_proofs}
\input{appendix/B_tables}

\end{document}

%% file: sections/01_intro.tex
\section{Introduction}
\label{sec:intro}

Long-horizon language-model and agent workflows routinely pair stable early constraints with frequently revised working state: a coding agent must retain initial specifications while editing and reverting active code, and a dialogue assistant must preserve settled preferences while other booking slots change repeatedly. To reduce long-context memory use, recent production models such as Qwen3-Next \citep{qwen3next2025} and Kimi Linear \citep{kda2025} replace most quadratic attention layers with fixed-size recurrent matrices, yet still retain some full-attention layers and their growing KV caches. Inside a fixed-size recurrent layer, early constraints and repeatedly edited variables must share the same $d_v \times d_k$ state matrix even though per-head key dimensions are typically $64\text{--}256$, far smaller than the number of entities accumulated over a long session.

\begin{figure*}[t]
  \centering
  \includegraphics[width=0.98\textwidth]{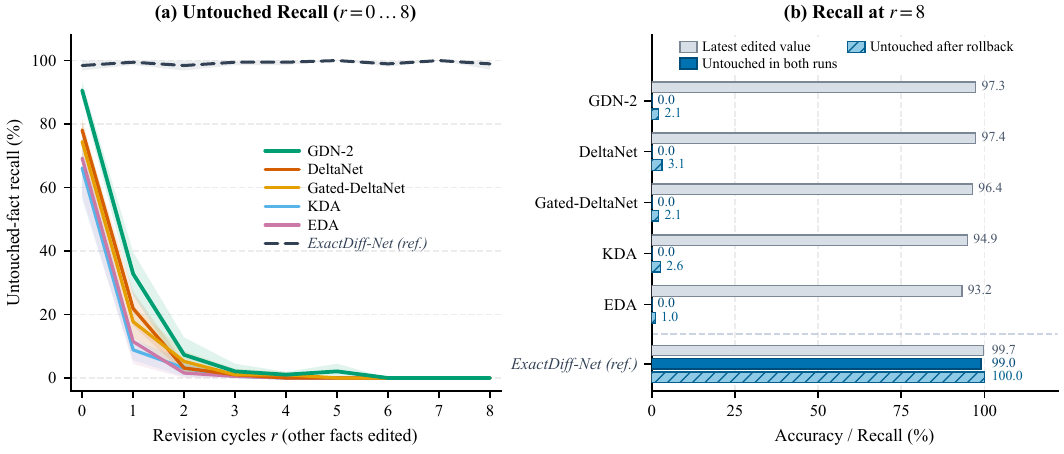}
  \caption{Revision-induced erasure across five trained delta-rule models and the ExactDiff-Net reference at matched 8\,KiB BF16 state ($N=64$; Section~\ref{sec:p1c}). (a) Two-world untouched recall across revision cycles $r=0\dots 8$ (mean $\pm$ 1 sample SD across 3 training seeds). (b) Accuracy at $r=8$: World-A latest accuracy on edited facts, two-world recall on the untouched fact, and World-A recall of the untouched fact on a separate exact-rollback stream.}
  \label{fig:intro_hook}
\end{figure*}

Can a delta-rule matrix compress more non-orthogonal facts than its key dimension and repeatedly overwrite one subset without corrupting the rest? Consider storing $N$ key-value bindings where one target fact $k_0 \mapsto v_0$ is written once and never edited again, while the remaining entries undergo repeated revision cycles, including exact rollback that restores every edited entry to its initial value. Figure~\ref{fig:intro_hook} previews this failure across five trained delta-rule families at matched 8\,KiB state ($N=64$, Section~\ref{sec:p1c}): all five recall the untouched fact reliably before revisions begin ($66\text{--}91\%$), yet fall to $0\%$ untouched recall by eight cycles ($1\text{--}3\%$ untouched recall even after exact rollback) while maintaining $93\text{--}97\%$ latest-value accuracy on edited facts.

To understand this collapse, recall how DeltaNet \citep{yang2024parallelizing} and Gated-DeltaNet \citep{yang2025gated} overwrite specific bindings inside a matrix state $W_t \in \R^{d_v \times d_k}$ via the error-corrective delta rule:
\begin{equation}
  W_t = \alpha_t W_{t-1}\bigl(I_{d_k}-\beta_t k_t k_t^\top\bigr)
        + \beta_t v_t^{\newv} k_t^\top .
  \label{eq:delta_intro}
\end{equation}
Because a single gate $\beta_t$ couples writing with state contraction along $k_t$, edits to non-orthogonal keys can erode the signal for an untouched key $k_0$, and reverting an edited entry applies additional contractions instead of undoing earlier ones. If an external write interface instead supplies the superseded value $v_t^{\old}$, the memory can replace that key's contribution directly without contracting unrelated entries. To isolate this mechanism as a constructive reference, we analyze \emph{Exact-Diff}:
\begin{equation}
  W_t = W_{t-1} + \bigl(v_t^{\newv}-v_t^{\old}\bigr) k_t^\top .
  \label{eq:sd_intro}
\end{equation}
With stable keys and exact superseded values, Exact-Diff cancels revision history telescopically so its state depends solely on the current dictionary; accordingly, the trained ExactDiff-Net reference in Figure~\ref{fig:intro_hook} stays near 100\% across cycles with minor finite-seed variation. Exact-Diff serves as an idealized constructive reference rather than a drop-in layer: it uses the same $d_v \times d_k$ matrix dimensions to mark the edit-invariant achievable load, with the external source of old values accounted for separately.

Our main contributions are threefold:
\begin{itemize}[leftmargin=*,itemsep=2pt,topsep=2pt]
  \item \emph{Capacity separation and erasure theory (Section~\ref{sec:theory}).} We prove a structural gap for $d_v \times d_k$ matrix memory: under paired worlds at fixed positive margin, coupled delta updates, including diagonal-decay KDA and address-decoupled EDA, cap same-pass passing writes at $O(d_k)$, and when revised keys span key space under bounded gates, repeated edits or exact rollback erase untouched facts; by contrast, Exact-Diff achieves edit-invariant load scaling with matrix area up to sharp self-readout and key-drift boundaries.
  \item \emph{Controlled benchmarks and dialogue-stream transfer (Section~\ref{sec:controlled}).} Scaling, rollback, and history controls across fixed rules and trained recurrent models, including empirical evaluation of gate-decoupled GDN-2, confirm that extra edits erase untouched facts even when the final dictionary is identical. On MultiWOZ-derived dialogue streams, feeding old values only to GDN-2's gates yields little gain, whereas exposing old values to its write vector enables learned approximate subtraction that still drifts behind explicit differencing under repeated edits.
  \item \emph{Pretrained model interventions and system boundaries (Sections~\ref{sec:gdn13b}--\ref{sec:boundaries}).} Causal write-gate sweeps and surgical state restoration show that restoring the projection residual can improve continuous readout in one frozen 1.3B Gated-DeltaNet checkpoint, while a 64\,KiB Wikipedia replay delineates where explicit lookup and mergeable archives outperform dense matrix memory.
\end{itemize}

%% file: sections/02_theory.tex
\section{Theory: Capacity Separation}
\label{sec:theory}

\subsection{Two-World Setup and Difference Propagation}
\label{sec:setup}

We analyze a fixed-size state matrix $W_t \in \R^{d_v \times d_k}$ storing $N$ unit-norm key-value bindings ($k_i \in \Sphere^{d_k-1}$, $v_i \in \Sphere^{d_v-1}$). The stream writes one untouched target fact $k_0 \mapsto v_0$, inserts the remaining $N-1$ bindings, and then runs $r \ge 0$ revision cycles over a subset of $M \le N-1$ bindings indexed by $j \in \{1,\dots,M\}$, with $r=0$ reducing to pure single-pass insertion. Once the stream finishes, we query $W_T$ on $k_0$ and on $k_1,\dots,k_M$ to test whether the memory retains $k_0$'s original value alongside each binding's latest value.

Given query key $k$ and $C \ge 2$ unit candidates $\mathcal{C} \subset \Sphere^{d_v-1}$ containing the true value $v$, linear readout $W_T k$ scores candidates by $\langle c, W_T k \rangle$. To ensure retrieval relies on retained state rather than a fixed bias, each fact is tested on a counterfactual pair of streams: World~A is the common baseline stream, and World~B replaces only that fact's final written value by another candidate $v^- \in \mathcal{C}\setminus\{v\}$ while keeping the prior state and all subsequent keys, values, and gates identical. Let $U_r(\gamma)$ denote the event that $k_0$'s true value beats every distractor by margin $> \gamma$ in both worlds, and let $R_j(\gamma)$ ($j=1,\dots,M$) denote the same two-world $\gamma$-margin event on binding $j$'s final write; either event requires $(W_T^{(A)} - W_T^{(B)})k$ to separate the two answers by $> 2\gamma$ (Lemma~\ref{lem:margin}). For any passing fraction $p \in (0, 1]$, define the joint success event
\begin{equation}
  E_{\ge p}(\gamma) \;:=\; U_r(\gamma) \cap \left\{\frac{1}{M}\sum_{j=1}^{M}\ind\{R_j(\gamma)\} \ge p\right\},
  \label{eq:joint_event}
\end{equation}
where $p = 1$ requires $k_0$ and all $M$ evaluated bindings to pass simultaneously.

\begin{figure}[t]
  \centering
  \includegraphics[width=0.92\columnwidth]{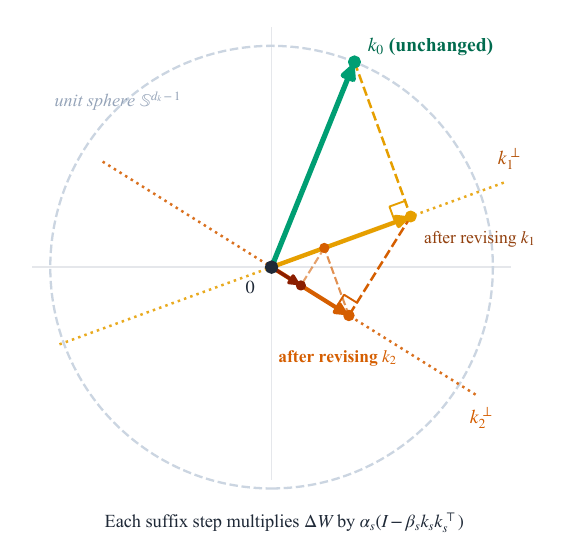}
  \caption{Key-space projection contraction under \eqref{eq:step_diff} ($\beta=1$). Each edit to non-orthogonal keys $k_1, k_2$ projects $\Delta W$ onto $k_t^\perp$, contracting $k_0$'s signal toward zero even under exact rollback.}
  \label{fig:overview}
\end{figure}

Subtracting the Delta update~\eqref{eq:delta_intro} between Worlds~A and~B exposes why edits erase untouched facts. Because every step after $k_0$ uses identical keys, values, and gates in both worlds, the shared write term $+\beta_t v_t^{\newv} k_t^\top$ cancels exactly, leaving the state difference $\Delta W_t=W_t^{(A)}-W_t^{(B)}$ that carries $k_0$'s retrieval signal under a pure contraction recursion:
\begin{equation}
  \Delta W_t = \alpha_t \Delta W_{t-1}
  \bigl(I_{d_k}-\beta_t k_t k_t^\top\bigr).
  \label{eq:step_diff}
\end{equation}
Equation~\eqref{eq:step_diff} yields two immediate consequences. First, for any $0<\beta_t<2$, the factor $I_{d_k}-\beta_t k_t k_t^\top$ scales the component along $k_t$ by $1-\beta_t$, and at unit gate $\beta_t=1$ it projects $\Delta W_{t-1}$ orthogonally onto $k_t^\perp$; once the active load exceeds $d_k$, later keys cannot stay orthogonal to $k_0$, so edits to other facts can erode $k_0$'s signal. Second, the newly written value $v_t^{\newv}$ does not appear in \eqref{eq:step_diff} at all: reverting an edited entry back to its original value cannot undo earlier projections and instead applies yet another contraction factor, driving the two-world contrast at $k_0$ below $2\gamma$ until retrieval fails (Figure~\ref{fig:overview}). By contrast, Exact-Diff cancels edited entries additively without multiplicative contraction, leaving the untouched readout contrast intact across cycles.

\subsection{Coupled-Gate Capacity Bounds}
\label{sec:main_theorems}

A natural question is whether shrinking the write gate $\beta_t$ can avoid the contraction in Figure~\ref{fig:overview}. Because the same gate controls both writing and erasure, shrinking $\beta_t$ protects earlier facts only by weakening new writes. We first show that repeated edits and even exact rollback erase untouched facts once the revised keys span key space, and then prove a deterministic $O(d_k)$ ceiling on reliably retrievable writes for arbitrary unit keys.

\begin{proposition}[Rollback Invariance and Finite-Round Erasure]
\label{prop:rollback}
Under Section~\ref{sec:setup} for \eqref{eq:delta_intro} with $\alpha_t\in(0,1]$ and $\beta_t\in[0,2]$, holding subsequent keys and gates fixed, $(W_T^{(A)}-W_T^{(B)})k_0$ is invariant to all subsequent values. If $\Span\{k_1,\dots,k_M\}=\R^{d_k}$ and $\beta_t$ stays in a closed subinterval of $(0,2)$, then for every fixed $\gamma>0$, $U_r(\gamma)$ fails deterministically after finitely many cycles.
\end{proposition}

In other words, even rolling every modified fact back to its original value cannot undo earlier contraction at $k_0$, and once the edited keys span $\R^{d_k}$, repeated revisions eventually erase $k_0$ below margin $\gamma$. Proposition~\ref{prop:rollback} leaves open whether shrinking $\beta_t$ can beat $O(d_k)$ capacity; Theorem~\ref{thm:delta} rules this out deterministically for every $r \ge 0$.

\begin{theorem}[Deterministic $O(d_k)$ Ceiling for Coupled Delta]
\label{thm:delta}
Under Section~\ref{sec:setup} with $r\ge 0$, $\gamma\in(0,2)$, and $\beta_t\in[0,1]$, for arbitrary unit keys $k_1,\dots,k_M\in\Sphere^{d_k-1}$,
\[
  \sum_{j=1}^{M}\ind\{R_j(\gamma)\} \;<\; \frac{4d_k}{\gamma^2}.
\]
In particular, $\frac{1}{M}\sum_{j=1}^{M}\ind\{R_j(\gamma)\}\ge p$ (and hence $E_{\ge p}(\gamma)$) for $p\in(0,1]$ requires $M < 4d_k/(p\gamma^2) = O(d_k)$.
\end{theorem}

Notably, Theorem~\ref{thm:delta} holds deterministically for arbitrary unit keys without even requiring $U_r(\gamma)$: each passing write consumes at least $\gamma^2/4$ from the $d_k$-dimensional norm budget $\|I_{d_k}\|_F^2 = d_k$ of the accumulated contraction product, capping total passes below $4d_k/\gamma^2$ at fixed raw margin $\gamma > 0$. This fixed-scale ceiling is compatible with area-scaling pure-insertion capacity under tiny write gates and scale-free or rescaled readout \citep{lindqvist2026eliciting}: at $\gamma=0$ and $r=0$, shrinking $\beta \to 0$ recovers scaled additive memory as tested in Section~\ref{sec:joint_gamma}.

Once revisions occur ($r \ge 1$), however, tiny gates fail to clear superseded values, whereas non-vanishing overwrite gates collapse $U_r(0)$ at $O(d_k\log(d_v/\delta^2))$ even under scale-free readout by Proposition~\ref{prop:zero_margin}. Inside the $O(d_k)$ ceiling, tracking $U_r(\gamma)$ also explains why repeated revisions and exact rollback erase $k_0$ near $N \approx d_k$ while revised writes still pass at $90\text{--}97\%$ (Proposition~\ref{prop:rollback}, Figure~\ref{fig:intro_hook}, Sections~\ref{sec:p0}--\ref{sec:p1c}), and tightens prescribed-subset margin scaling on spherical keys from $O(d_k/\gamma^2)$ to $\widetilde{O}(d_k/\gamma)$ by Proposition~\ref{prop:spherical_delta}.

Both Theorem~\ref{thm:delta} (arbitrary unit keys) and Proposition~\ref{prop:spherical_delta} (spherical keys) extend verbatim when a shared non-expansive factor $Q_t$ precedes the coupled correction (Corollary~\ref{cor:eda_kda}), covering diagonal-decay KDA \citep{kda2025} and address-decoupled EDA \citep{eda2026}. General GDN-2 \citep{gdn2_2026} uses independent erase and write gates and therefore falls outside both bounds.

\subsection{History-Invariant Capacity of Exact-Diff}

Taking $v_t^{\old}=0$ on initial insertion, Exact-Diff subtracts the previous contribution at the same key before adding the new one. In exact real arithmetic, the final matrix is therefore $W_T = \sum_i v_i^{\cur}k_i^\top$ after any number of revisions or rollbacks, depending solely on the current dictionary. Because each independent interfering binding contributes variance of order $1/(d_k d_v)$ to a candidate inner product, total crosstalk stays below margin $\gamma$ up to loads scaling with the full matrix area $d_k d_v$.

\begin{theorem}[History-Invariant Capacity of Exact-Diff]
\label{thm:sd}
Run Exact-Diff~\eqref{eq:sd_intro} from $W_0=0$ with exact $v_t^{\old}$, independent $\Unif(\Sphere^{d_k-1})$ keys and $\Unif(\Sphere^{d_v-1})$ final values, and separated or independent $\Unif(\Sphere^{d_v-1})$ candidates. For fixed $\gamma\in[0,1/2)$ and $\delta\in(0,1)$, $\Prob(E_{\ge p}(\gamma))\ge 1-\delta$ holds up to
\[
  N \;=\; \begin{cases}
    \Omega\big(d_k d_v/\log C\big), & \text{fixed } p\in(0,1),\\
    \Omega\big(d_k d_v/\log(d_k d_v C)\big), & p = 1.
  \end{cases}
\]
\end{theorem}

Putting Theorems~\ref{thm:delta} and~\ref{thm:sd} side by side establishes a polynomial capacity gap inside the exact same $d_v \times d_k$ matrix:

\begin{corollary}[Capacity Separation at Matched State Size]
\label{cor:sep}
Under Theorems~\ref{thm:delta} and~\ref{thm:sd} with fixed $r\ge 0$, $\gamma\in(0,1/4]$, $C\ge 2$, $\delta\in(0,1/2)$, $p\in(0,1]$, $M=N-1$, and $d_v=\Theta(d_k^\kappa)$ ($\kappa>0$), let $N_{\mathrm{ED}}^*$ and $N_{\mathrm{Delta}}^*$ be the largest loads satisfying $\Prob(E_{\ge p}(\gamma))\ge 1-\delta$. Then $N_{\mathrm{ED}}^*/N_{\mathrm{Delta}}^* = \Omega(d_k^\kappa)$ for $p\in(0,1)$ and $\Omega(d_k^\kappa/\log d_k)$ for $p=1$.
\end{corollary}

Both rules occupy the same $d_v \times d_k$ recurrent matrix, with the $O(d_k)$ ceiling holding deterministically for arbitrary unit keys and Exact-Diff's old-value interface accounted for separately.

A natural follow-up is why one cannot avoid contraction simply by turning erasure off and adding new values directly via $W_t = W_{t-1} + v_t^{\newv} k_t^\top$. Without subtracting superseded values, past versions accumulate in the matrix: fresh distractors still tolerate high load at fixed $r$, yet the moment an overwritten old value competes as a candidate, it receives the exact same direct score as the new value and revision recall collapses.

\begin{proposition}[Additive Writes Under Fresh and Stale Candidates]
\label{prop:additive_boundary}
For $W_t=W_{t-1}+v_t^{\newv}k_t^\top$ from $W_0=0$ with independent spherical keys and values at fixed $r\ge 1$, fresh distractors allow $\Prob(E_{\ge p}(\gamma))\ge 1-\delta$ up to $N=\Omega_r(d_k d_v/\log C)$ for $\gamma\in[0,1/2)$ and $p\in(0,1)$. If $C\ge 3$ and each revised candidate set includes its immediately superseded value, then $\Prob(R_j(\gamma))\le 1/3$ and $\Prob(E_{\ge p}(\gamma))\le 1/(3p)$ for every $\gamma\ge 0$.
\end{proposition}

Under fresh distractors, the accumulated crosstalk variance scales as $[r+(r+1)N/d_k]/d_v$, shrinking the admissible load as $r$ grows. Once stale versions enter the candidate set, $\Prob(E_{\ge p}(\gamma))$ drops to at most $5/12$ at $p=0.80$, ruling out pure addition for revision-heavy memory.

\subsection{Structural Boundaries of Exact Cancellation}

Exact cancellation depends on two structural conditions: an external source for $v_t^{\old}$ and stable keys across revisions. Trying to read $v_t^{\old}$ back from the linear state itself collapses immediately to unit-step Delta:

\begin{proposition}[Self-Readout Equivalence and Partial Lookups]
\label{prop:self_read}
Replacing $v_t^{\old}$ in~\eqref{eq:sd_intro} by linear self-readout $W_{t-1}k_t$ yields unit-step Delta ($\alpha_t=\beta_t=1$):
\[
  \begin{aligned}
    &W_{t-1} + \big(v_t^{\newv} - W_{t-1}k_t\big)k_t^\top \\
    &\quad = W_{t-1}\big(I_{d_k} - k_t k_t^\top\big) + v_t^{\newv}k_t^\top.
  \end{aligned}
\]
In a hybrid stream of exact-difference and fallback Delta steps, exact-difference steps preserve $\Delta W_t$ and only the Delta steps contract it.
\end{proposition}

\begin{figure}[t]
  \centering
  \includegraphics[width=0.98\columnwidth]{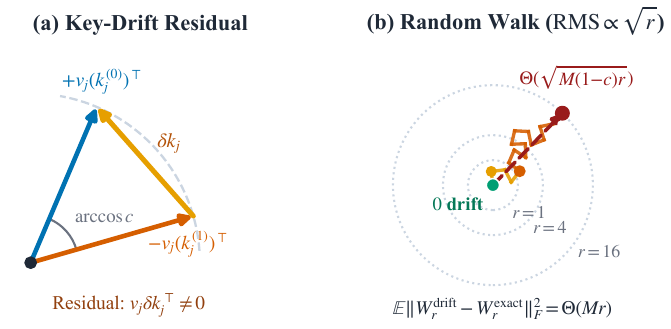}
  \caption{Key-drift geometry (Theorem~\ref{thm:bound}). (a) Drift between edits leaves an uncancelled residual $v_j\delta k_j^\top$. (b) Independent drift steps accumulate as an isotropic random walk with $\Theta(\sqrt{r})$ RMS norm.}
  \label{fig:theory_mech}
\end{figure}

Second, if a fact's key representation drifts between edits, subtracting at the new key fails to cancel the old outer product and leaves growing residuals across cycles (Figure~\ref{fig:theory_mech}).

\begin{theorem}[Key-Drift Residual Growth]
\label{thm:bound}
Suppose revised keys drift independently each cycle at cosine $c\in[0,1)$ from their original keys under independent zero-mean unit values. Let $W_r^{\drift}$ and $W_r^{\exact}$ denote naive Exact-Diff and exact-move states after $r\ge 1$ cycles. Then $\E\big[\|W_r^{\drift}-W_r^{\exact}\|_F^2\big] = \Theta(M(1-c)r)$.
\end{theorem}

At fixed $M$ and $c$, the root-mean-squared drift residual therefore grows as a $\Theta(\sqrt{r})$ random walk (Figure~\ref{fig:theory_mech}). Full formal statements, explicit constants, and proofs for this section (including Propositions~\ref{prop:spherical_delta} and~\ref{prop:zero_margin} and Corollary~\ref{cor:eda_kda}) appear in Appendix~\ref{app:proofs}, and Table~\ref{tab:update_compare} summarizes the update rules.

%% file: sections/03_controlled.tex
\section{Controlled and Transfer Experiments}
\label{sec:controlled}

We use \emph{two-world recall} (PairJoint) for the fraction of pairs in which both worlds retrieve the unchanged fact. Two-world average accuracy averages the two answers. Appendix~\ref{app:tables} gives full protocols and results.

\subsection{Untouched-Fact Recall After Exact Rollback}
\label{sec:p0}

Within each world, every method starts from the same additive state before revisions. On spherical bindings, DeltaNet's unchanged two-world average accuracy falls from roughly 90\% to 2\% after eight rollback cycles, even though every even cycle restores the original dictionary. Exact-Diff retains roughly 91\% unchanged accuracy.

\begin{figure*}[t]
  \centering
  \includegraphics[width=0.92\textwidth]{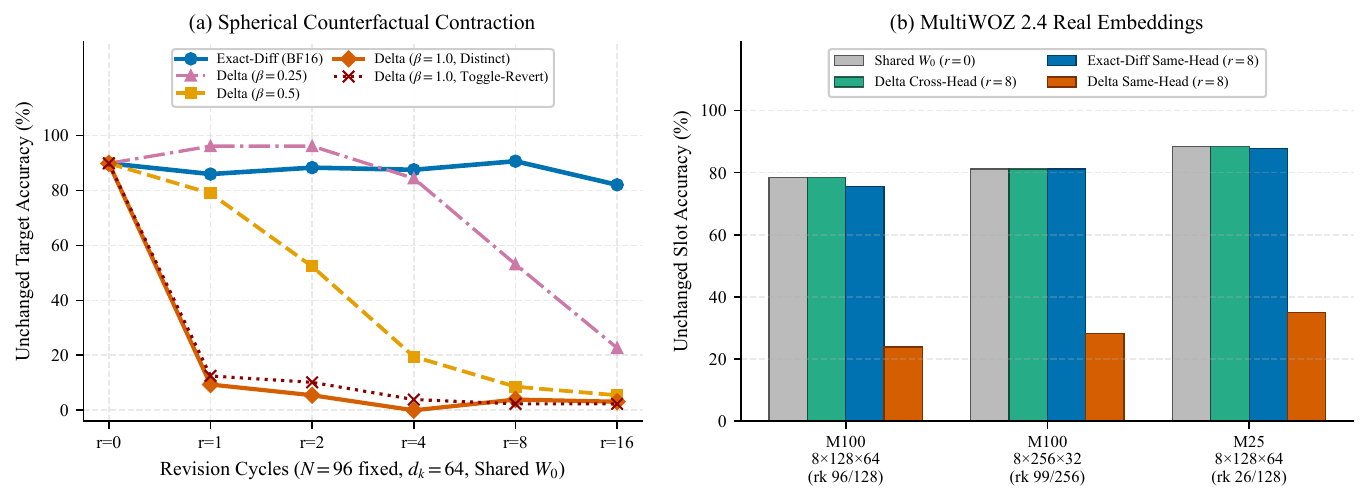}
  \caption{Two-world average accuracy from a shared initial state. (a) Spherical bindings (64 BF16 trials). (b) Frozen dialogue embeddings (30 targets $\times$ 3 seeds; Appendix Table~\ref{tab:p0_mwoz}).}
  \label{fig:p0}
\end{figure*}

On MultiWOZ~2.4 slots \citep{ye2022multiwoz} encoded by frozen Qwen3-Embedding-0.6B \citep{qwen3embedding2025}, Exact-Diff leads by roughly 52 percentage points across the three configurations. Same-head revisions hurt DeltaNet even when the revised keys span only 26 of 128 dimensions on average. Routing the revisions strictly to other heads removes the observed drop (Figure~\ref{fig:p0}).

\subsection{Scaling and Revision-History Controls}
\label{sec:joint_gamma}

\begin{figure*}[t]
  \centering
  \includegraphics[width=0.92\textwidth]{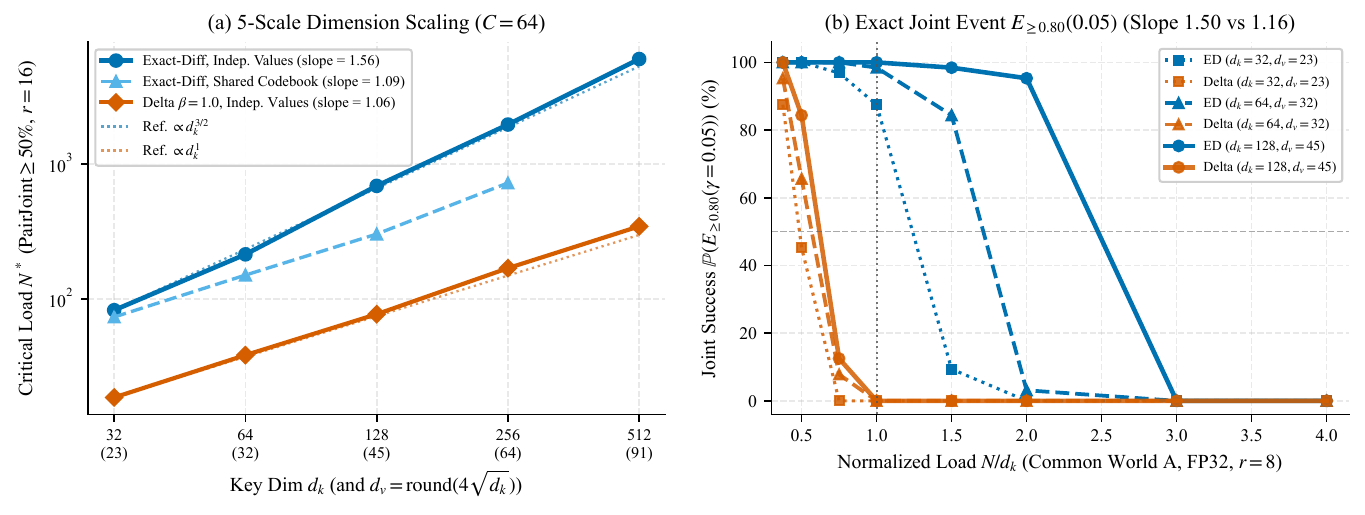}
  \caption{Critical load at $C=64$ candidates. (a) Unchanged two-world recall at $r=16$ across five independent-value and four codebook scales. (b) Joint $\gamma=0.05$ test (unchanged fact plus $\ge 80\%$ revised facts) across three scales at $r=8$ (64 paired FP32 streams; Appendix Table~\ref{tab:joint_gamma}).}
  \label{fig:p1}
\end{figure*}

Figure~\ref{fig:p1}(a) measures the load at which unchanged two-world recall crosses 50\%. With independent values and $d_v=\mathrm{round}(4\sqrt{d_k})$, the finite-grid slopes are $1.56$ for Exact-Diff and $1.06$ for DeltaNet. A shared 64-value codebook reduces the Exact-Diff slope to $1.09$, with a finite-load advantage still visible at $d_k=256$. Holding $d_v$ fixed also gives near-linear slopes. At $d_k=64$, a validation-tuned fixed gate succeeds at $N=48$. At $N=96$, no tested fixed or decaying schedule reaches the 85\% revised-accuracy floor on validation (Appendix~\ref{app:protocols}).

The joint test branches each counterfactual from the same reference stream and runs each rule from zero in stepwise FP32. Across the three scales, the Exact-Diff crossing fits a slope of $1.50$ and exceeds $d_k$. The tested coupled Delta crossings lie below $d_k$. At $d_k=128$ and $N=256$, Exact-Diff passes the 80\% joint test on 61 of 64 streams. None passes on every revised fact.

\begin{table}[t]
\centering
\caption{Pure insertion ($r=0$) vs.\ single-cycle stale revision ($r=1$) at $d_k=128, d_v=45, N=256$ (\%, $E_{\ge 0.80}$, 64 paired FP32 streams; 3-scale thresholds in Appendix Table~\ref{tab:history_spot_checks}).}
\label{tab:r0_control}
\resizebox{\columnwidth}{!}{%
\begin{tabular}{@{}lcccc@{}}
\toprule
Method & \multicolumn{2}{c}{Pure Insert ($r{=}0$)} & \multicolumn{2}{c}{Stale Rev. ($r{=}1$)} \\
\cmidrule(lr){2-3}\cmidrule(lr){4-5}
 & $\gamma{=}0.05$ & $\gamma{=}0$ & $\gamma{=}0.05$ & $\gamma{=}0$ \\
\midrule
Exact-Diff & \textbf{90.6} & \textbf{95.3} & \textbf{90.6} & \textbf{95.3} \\
Pure Add & 90.6 & 95.3 & 0.0 & 0.0 \\
Delta ($\beta{=}1.0$) & 0.0 & 0.0 & 0.0 & 0.0 \\
Delta ($\beta{=}0.5$) & 0.0 & 9.4 & 0.0 & 0.0 \\
Delta ($\beta{=}0.10$) & 0.0 & 90.6 & 0.0 & 0.0 \\
Delta ($\beta{=}0.02$) & 0.0 & 93.8 & 0.0 & 0.0 \\
\bottomrule
\end{tabular}}
\end{table}

Table~\ref{tab:r0_control} compares pure insertion against single-cycle stale revision above the key-dimension ceiling at $N = 2d_k$. At fixed raw margin $\gamma=0.05$, every tested coupled Delta gate scores $0.0\%$ even without revisions, illustrating the finite-scale fixed-margin trade-off behind Theorem~\ref{thm:delta}: larger gates contract $k_0$ exponentially over $2d_k$ spherical steps, whereas smaller gates produce raw write signals too weak to clear the positive margin floor (Theorem~\ref{thm:delta}'s worst-case deterministic bound $4d_k/\gamma^2$ is much looser numerically at this margin). Under scale-free readout ($\gamma=0$), tiny single-pass gates recover scaled additive behavior and reach $90.6\text{--}93.8\%$, aligning with area-scaling pure-insertion capacity \citep{lindqvist2026eliciting}, yet collapse back to $0.0\%$ once a single revision cycle introduces superseded candidates while Exact-Diff retains $90.6\text{--}95.3\%$.

\begin{table}[t]
\centering
\caption{Scalar decoupled gating under revision at $d_k=128, d_v=45, N=128$ (\%, $E_{\ge 0.80}(\gamma=0.05)$). Lists joint recall across $r=1/8/32$ under fresh and stale candidates, plus three-scale stale slopes from $r=1$ to $r=32$ (full 3-scale thresholds in Appendix Table~\ref{tab:history_controls}).}
\label{tab:history_summary}
\resizebox{\columnwidth}{!}{%
\begin{tabular}{@{}lccc@{}}
\toprule
Rule (write $=1$, erase $=e$) & Fresh ($r{=}1/8/32$) & Stale ($r{=}1/8/32$) & Slope ($r{:}1{\to}32$) \\
\midrule
Pure Add ($e{=}0$) & 14.1 / 0.0 / 0.0 & 0.0 / 0.0 / 0.0 & $-$ \\
Decoupled ($e{=}0.10$) & 96.9 / 0.0 / 0.0 & 0.0 / 0.0 / 0.0 & $-$ \\
Decoupled ($e{=}0.25$) & 93.8 / 9.4 / 0.0 & 46.9 / 4.7 / 0.0 & $1.67 \to -$ \\
Decoupled ($e{=}0.50$) & 85.9 / 7.8 / 0.0 & 85.9 / 7.8 / 0.0 & $1.38 \to 1.14$ \\
Delta ($\beta{=}1.0$) & 3.1 / 0.0 / 0.0 & 3.1 / 0.0 / 0.0 & $1.23 \to 1.11$ \\
Exact-Diff & \textbf{100.0 / 100.0 / 100.0} & \textbf{100.0 / 100.0 / 100.0} & $\mathbf{1.50 \to 1.50}$ \\
\bottomrule
\end{tabular}}
\end{table}

Can untying erase and write gates (either turning erasure off in Pure Add, or pairing unit write gain with a smaller fixed erase gate $e < 1$ after additive initialization) bypass Theorem~\ref{thm:delta}'s $O(d_k)$ ceiling? Table~\ref{tab:history_summary} tests this across $r\in\{1,8,32\}$ at fixed keys, final values, and immediately preceding values, replacing one distractor per revised fact with its superseded value while holding the candidate count fixed (matched-initialization tied gates and strict zero-margin checks control global score scaling; full results appear in Appendix Table~\ref{tab:history_controls}).

Under fresh distractors at $N=d_k$, weak decoupled erasure succeeds after one cycle before collapsing below ten percent by eight cycles. Once overwritten values enter the candidate set, decoupled gating hits a sharp trade-off: weak erasure drops immediately to zero because stale values survive, whereas stronger erasure ($e=0.50$) reaches $85.9\%$ after one cycle only to fall to $7.8\%$ by eight cycles and zero by 32 cycles. Across three scales, the best decoupled arm drops from slope $1.38$ to $1.14$ (matching Delta's $1.11$), while Exact-Diff remains at $100.0\%$ and slope $1.50$ across all cycles.

A companion single-head FP32 control with shared non-uniform diagonal decay and $\beta=0.50$ checks Corollary~\ref{cor:eda_kda} directly (Appendix Table~\ref{tab:kda_eda_mech}). At the largest scale and one stale-candidate cycle, adding diagonal decay in KDA and independent random-address erasure in EDA contracts the crossing load monotonically below Delta, while the tested untied GDN-2 schedules raise the one-cycle crossing over tied KDA yet fall below the grid by eight cycles.

\subsection{Trained Recurrent Models}
\label{sec:p1c}

We compare seven recurrence rules inside a shared 8\,KiB BF16 toy scaffold across three training seeds on a 256-key, 64-value task trained up to $N=48$ and three revision cycles. All models receive the same keys, old values, and new values, and train under a query-uniform loss where the single unchanged fact carries weight $1/N$. In the five single-layer Delta-family baselines, the old value enters only the gate heads while the write content vector is projected solely from the new value (in the two-layer model, the first-layer projection mixes keys and values as well); ExactDiff-Net explicitly subtracts the old value inside the write vector. All seven rules solve in-distribution pure insertion nearly perfectly. On overloaded pure insertion ($N=64, r=0$), GDN-2 leads all non-Exact-Diff rules at $90.6\%$ two-world recall, before dropping to $7.3\%$ at $r=2$ and $0.0\%$ at $r=8$ even as its revised-fact accuracy stays at $97.3\%$ (a retention gap already visible at the training edge $N=48, r=3$, where GDN-2 reaches $99.2\%$ revised accuracy but only $17.7\%$ two-world recall).

Under eight revision cycles at $N=64$ (Table~\ref{tab:p1c}), all six non-Exact-Diff rules collapse to near-zero unchanged two-world recall and single-world rollback while still retrieving most revised values with minimal stale top-1 errors. On the logged $N=64, r=8$ fixed-key streams, EDA keeps its independent erase gate near zero while maintaining a large coupled write gate, and GDN-2 keeps its erase gate near $0.40$ to suppress superseded values; ExactDiff-Net retains $99.0\%$ unchanged recall and full rollback accuracy at the same load. Because this scaffold feeds old values only to single-layer gates, weights queries uniformly, varies gate-head parameter counts, and allows second-layer keys to diverge between worlds in the two-layer model, Table~\ref{tab:p1c} evaluates gated recurrence rules under this setup rather than full architectures or old-value-equipped write heads. Training-edge checks at $N=48, r=3$, stale-competition margins, logged gate means, and FP32 difference-propagation checks for KDA and EDA appear in Appendix Table~\ref{tab:p1c_full}.

\begin{table}[t]
\centering
\caption{Trained recurrence rules at $r=8$ in a shared 8\,KiB BF16 scaffold (\%, 3 seeds, 64 streams/point). PJ: unchanged two-world recall; Rev: World~A revised accuracy; Tog.: exact rollback (Appendix Table~\ref{tab:p1c_full}).}
\label{tab:p1c}
\resizebox{\columnwidth}{!}{%
\begin{tabular}{@{}lccccc@{}}
\toprule
Rule (8\,KiB state) & \multicolumn{3}{c}{$N{=}64, r{=}8$} & $N{=}128$ & $N{=}192$ \\
\cmidrule(lr){2-4}
 & PJ & Rev & Tog. & PJ (Rev) & PJ (Rev) \\
\midrule
DeltaNet (1L) & 0.0 & 97.4 & 3.1 & 0.0 (72.6) & 0.0 (50.8) \\
Gated-DN (1L) & 0.0 & 96.4 & 2.1 & 0.0 (71.1) & 0.0 (49.9) \\
Gated-DN (2L) & 0.5 & 88.1 & 4.7 & 0.0 (60.1) & 0.0 (41.9) \\
KDA (1L) & 0.0 & 94.9 & 2.6 & 0.0 (67.5) & 0.0 (47.2) \\
EDA (1L) & 0.0 & 93.2 & 1.0 & 0.0 (64.5) & 0.0 (45.3) \\
GDN-2 (1L) & 0.0 & 97.3 & 2.1 & 0.0 (76.5) & 0.0 (55.0) \\
ExactDiff-Net & \textbf{99.0} & \textbf{99.7} & \textbf{100.0} & \textbf{89.6} (\textbf{94.1}) & \textbf{72.9} (\textbf{82.2}) \\
\bottomrule
\end{tabular}}
\end{table}

\subsection{Transfer to Correlated Dialogue Streams}
\label{sec:mwoz_transfer}

To test whether the old-value interface transfers beyond spherical scaffolds to correlated text representations, we construct MultiWOZ-derived controlled revision streams from frozen Qwen3-Embedding-0.6B encodings of official MultiWOZ~2.4 splits. Sessions are disjoint across train, validation, and test splits, centering and negative padding use training values only, and 16-way candidate sets are randomly permuted under strict tie-breaking with the real immediately superseded value always included. Inside a matched 8\,KiB BF16 state with four heads, we compare five arms trained for 1,800 steps across three seeds under a balanced loss giving equal weight to the untouched binding and the remaining bindings, an identical revision-step indicator, and exact tensor-matched initialization with $W_{\mathrm{write,old}}=0$. Three decoupled GDN-2 arms isolate new-value-only updates, old-value gating only, and an unconstrained linear old-value write branch; a fourth arm ties erase and write gates into one head scalar on the same scaffold, matching KDA's coupled form with old-value writing; the fifth applies explicit Exact-Diff. At each load, all revision counts share the same dialogues, keys, final dictionary, immediately superseded values, and candidate sets. All five arms master low-load pure insertion on both validation ($97.4\text{--}100.0\%$) and test (Table~\ref{tab:mwoz_transfer}).

\begin{figure*}[t]
  \centering
  \includegraphics[width=\textwidth]{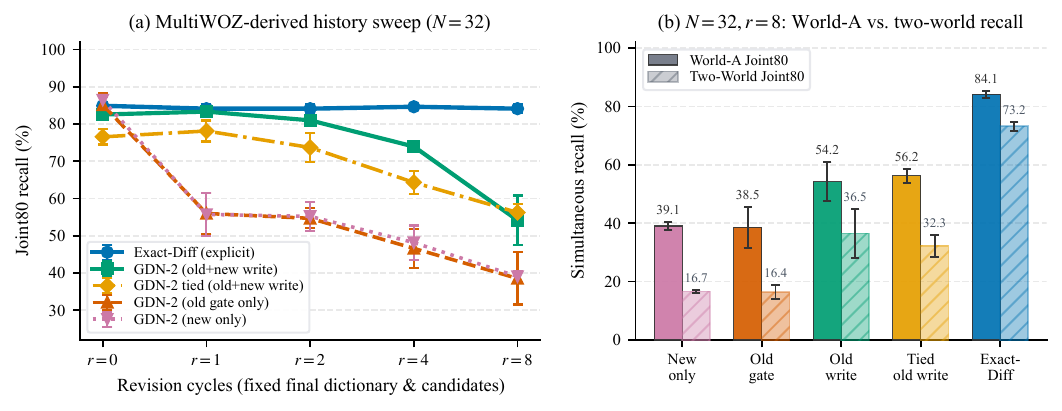}
  \caption{MultiWOZ-derived transfer at matched 8\,KiB BF16 state (3 seeds, 128 shared streams/condition). (a) Fixed-final-dictionary Joint80 across $r\in\{0,1,2,4,8\}$ at $N=32$. (b) World-A and two-world Joint80 at $N=32, r=8$.}
  \label{fig:mwoz_transfer}
\end{figure*}

Once revisions begin, passing old values solely to GDN-2's gates remains close to the new-value-only arm across the reported regimes (within $-1.6$ to $+0.5\,$pp in Figure~\ref{fig:mwoz_transfer}(a) and Table~\ref{tab:mwoz_transfer}, peaking at $+4.4\,$pp in the archived $N=48, r=2$ condition). Opening the linear write branch to the old value delivers large paired gains across all three seeds, lifting Joint80 by $+24.7\,$pp at the training edge and by $+27.3\,$pp at $N=32$ under one and four cycles. Without any hardcoded negative sign from zero initialization, gradient descent reduces GDN-2's revision erase gate tenfold ($0.318$ to $0.031$) and aligns $W_{\mathrm{write,old}}(u)$ with $-W_{\mathrm{write,new}}(u)$ across training and unseen test-only values (mean cosine $0.884$ on test values and $0.895$ on strictly unseen values). Zeroing only $W_{\mathrm{write,old}}$ at evaluation while keeping all learned gates fixed collapses eight-cycle Joint80 to $0.0\%$ and multiplies stale top-1 errors nearly eightfold (Appendix Table~\ref{tab:mwoz_transfer_full}), causally confirming learned cancellation.

\begin{table}[t]
\centering
\caption{MultiWOZ-derived transfer (\%, 3-seed mean, 128 shared streams, 8\,KiB BF16). Reports World-A Joint80, two-world Joint80 (2W) at $N=32, r=8$, and unchanged/revised accuracy (U/R) at $N=48, r=8$ (Appendix Table~\ref{tab:mwoz_transfer_full}).}
\label{tab:mwoz_transfer}
\resizebox{\columnwidth}{!}{%
\begin{tabular}{@{}lcccccc@{}}
\toprule
Arm (8\,KiB state) & $N{=}16$ & $N{=}24$ & \multicolumn{3}{c}{$N{=}32$ (fixed final dict.)} & $N{=}48$ \\
\cmidrule(lr){4-6}
 & $r{=}0$ & $r{=}3$ & $r{=}1$ & $r{=}4$ & $r{=}8$ (2W) & $r{=}8$ (U/R) \\
\midrule
GDN-2 (new only) & 96.4 & 68.5 & 55.7 & 48.2 & 39.1 (16.7) & 9.1 (33/75) \\
GDN-2 (old gate only) & 96.1 & 66.9 & 56.0 & 46.6 & 38.5 (16.4) & 9.6 (33/76) \\
GDN-2 (old+new write) & \textbf{96.6} & 91.7 & 83.3 & 74.0 & 54.2 (36.5) & 6.8 (73/71) \\
GDN-2 tied (old+new) & 95.3 & 83.3 & 78.1 & 64.3 & 56.2 (32.3) & 26.8 (45/82) \\
Exact-Diff (explicit) & 96.4 & \textbf{92.7} & \textbf{84.1} & \textbf{84.6} & \textbf{84.1} (\textbf{73.2}) & \textbf{53.9} (\textbf{82/83}) \\
\bottomrule
\end{tabular}}
\end{table}

Tying erase and write gates into a single head scalar on the same scaffold also benefits from old-value writing, yet trails untied old+new write GDN-2 through four cycles because its coupled revision gate erodes untouched retention. By eight cycles at $N=48$, untied old+new write GDN-2 drops to $6.8\%$ World-A Joint80 despite retaining more untouched facts ($73\%$ vs.\ $45\%$), making the tied old+new write arm the strongest trained baseline at $26.8\%$, or $30.0\%$ under exact rollback.

Explicit Exact-Diff remains flat across all eight cycles at $N=32$, leading the strongest trained baselines by $+27.9\,$pp on World-A Joint80 against tied old+new write and $+36.7\,$pp on two-world Joint80 against untied old+new write (Table~\ref{tab:mwoz_transfer}). At $N=48, r=8$, Exact-Diff holds $53.9\%$ World-A Joint80, $+27.1\,$pp above the strongest trained baseline of $26.8\%$, and maintains $52.9\%$ vs.\ $30.0\%$ under exact rollback with comparable learned key geometry (Appendix Tables~\ref{tab:mwoz_transfer_full} and~\ref{tab:mwoz_paired_audit}). The fixed-gate ablation isolates the learned old-value write branch as the driver of the gain over gate-only baselines, while the remaining gap to explicit Exact-Diff reflects both approximate subtraction and differences in learned gating and decay.

%% file: sections/04_gdn13b.tex
\section{Pretrained Gated-DeltaNet Interventions}
\label{sec:gdn13b}

Does opening a write gate also cost retention in a pretrained language model? We test one frozen 1.3B pure Gated-DeltaNet checkpoint on two single-token key-value templates, Registry and Notes. On disjoint development streams, we select six retrieval layers by projection-residual readout and lock this mask, RET6, for targeted interventions, alongside separate layer-mask controls in Appendix~\ref{app:gdn13b} (Figure~\ref{fig:gdn13b_proto}).

\begin{figure*}[t]
  \centering
  \includegraphics[width=0.96\textwidth]{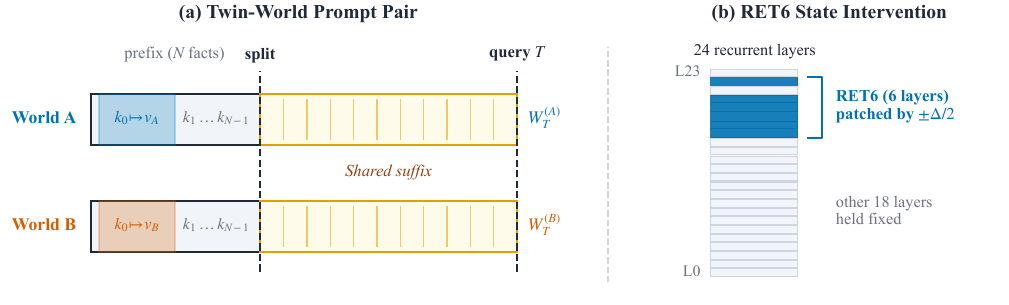}
  \caption{Twin-world prompt pair and RET6 intervention protocol. (a) Paired prompts differ in one prefix binding before an identical suffix and query at $T$. (b) At query time, only the six dev-selected RET6 recurrent states receive $\pm\Delta/2$ perturbations; short-convolution caches, two-world state means, and the remaining 18 layers stay fixed.}
  \label{fig:gdn13b_proto}
\end{figure*}

\subsection{Headwise Retention and Write-Gate Profile}
\label{sec:gdn13b_setup}

In a deep network, identical suffix tokens can still induce different keys, values, and gates across paired worlds because earlier layers carry the swapped prefix fact. The final state difference therefore splits into three terms: the propagated prefix difference, suffix operator differences, and suffix write differences.

\begin{figure*}[t]
  \centering
  \includegraphics[width=0.98\textwidth]{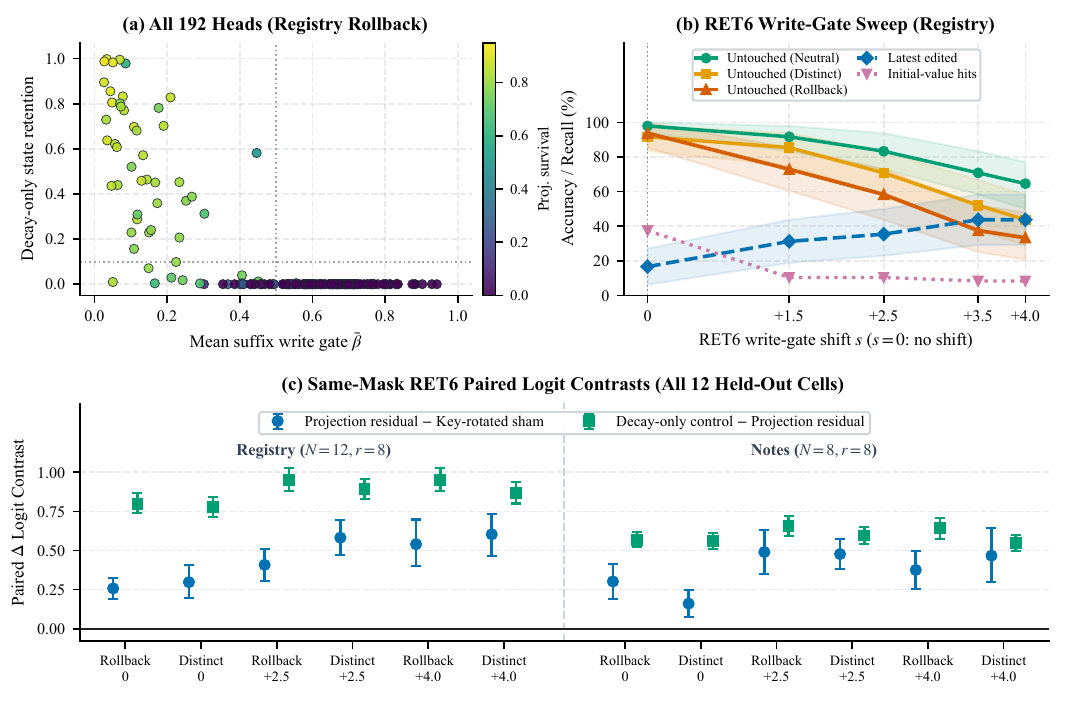}
  \caption{Frozen 1.3B Gated-DeltaNet analyses and interventions. (a) Decay-only state retention vs.\ mean suffix write gate across all 192 heads on Registry rollback ($N=16, r=12, n=24$); dotted thresholds at $\bar{\beta}=0.50$ and retention $0.10$ contain $0/192$ heads. (b) RET6 write-gate sweep on Registry ($N=12, r=8, n=48$); latest edited and initial-value hits measure an edited key in World~A under distinct revisions. (c) Paired two-world logit contrasts across all 12 held-out cells ($n=36$/cell, cellwise 95\% bootstrap CIs; streams reused across six cells/template; all 12/12 CIs exclude zero).}
  \label{fig:gdn13b}
\end{figure*}

On held-out Registry rollback prompts ($N=16, r=12, n=24$), none of the 192 heads combines decay-only state retention above $0.10$ with a mean suffix write gate of at least $0.50$ (Figure~\ref{fig:gdn13b}(a)). RET6 accounts for over 70\% of the sum of per-head readout-difference norms, and its leading heads maintain small suffix gates. In the separate natural-gate diagnostic without intervention, latest-value accuracy on distinct revisions stays below 19\% on both templates.

\subsection{Causal Write-Gate Sweep}

Keeping all weights frozen, we shift suffix write-gate logits upward inside RET6 (Figure~\ref{fig:gdn13b}(b)). On Registry distinct revisions ($N=12, r=8, n=48$), latest-value accuracy rises from $16.7\%$ to $43.8\%$ while unchanged two-world recall drops from $91.7\%$ to $43.8\%$; Notes exhibits the same seesaw. Raising the gate also lowers recall after neutral filler text, and the Notes rollback-minus-neutral binary interaction interval crosses zero. Because shifting gates alters downstream keys, values, and decays in deeper layers, this sweep measures the total effect of gate opening rather than isolated contraction (Appendix~\ref{app:gdn13b}).

\subsection{Surgical Restoration of Projection Residuals}

To test key-projection loss directly at readout, we propagate each stream's prefix state difference along its realized suffix both with and without key projections while retaining scalar decay in both runs; the difference between these two propagated states defines the \emph{projection residual}. At query time $T$, we add opposite halves ($\pm\Delta/2$) of this residual to the two worlds' RET6 states while fixing their state mean, short-convolution cache, and remaining 18 layers (Figure~\ref{fig:gdn13b_proto}(b)). Against equal-norm controls on the same RET6 mask, we compare a key-rotated sham preserving the residual's singular spectrum, a random matrix sham, and an equal-norm \emph{decay-only control} aligned with the unprojected decay-propagated difference.

\begin{table}[t]
\centering
\caption{Selected RET6 restoration cells ($n=36$/cell; all 12 in Appendix Table~\ref{tab:gdn13b_surg_full}). Margin (smaller two-world candidate margin, logits) and PairJoint (pp, unadjusted two-sided McNemar $p$) compare projection restoration minus equal-norm rotated sham; Revised tracks World-A accuracy from unperturbed to restored.}
\label{tab:gdn13b_surg}
\setlength{\tabcolsep}{2.8pt}
\resizebox{\columnwidth}{!}{%
\begin{tabular}{@{}lcccc@{}}
\toprule
Condition & Gate & Margin gain & PairJoint gain & Revised accuracy \\
 & shift & [95\% CI] & (pp), raw $p$ & (\%) \\
\midrule
Registry Distinct & $+2.5$ & $+0.290$ $[0.227, 0.354]$ & $+11.1$ ($0.125$) & $22.2 \to 19.4$ \\
Registry Rollback & $+4.0$ & $+0.266$ $[0.187, 0.357]$ & $+8.3$ ($0.375$)  & $50.0 \to 50.0$ \\
Registry Distinct & $+4.0$ & $+0.324$ $[0.240, 0.410]$ & $+16.7$ ($0.031$) & $36.1 \to 33.3$ \\
Notes Distinct    & $+2.5$ & $+0.283$ $[0.215, 0.351]$ & $+11.1$ ($0.125$) & $30.6 \to 33.3$ \\
Notes Distinct    & $+4.0$ & $+0.284$ $[0.203, 0.371]$ & $+5.6$ ($0.500$)  & $27.8 \to 27.8$ \\
\bottomrule
\end{tabular}}
\end{table}

Across all 12 held-out cells, restoring the projection residual improves both continuous measures (two-world logit contrast and minimum candidate margin) over both rotated and random shams, with every cellwise 95\% bootstrap interval excluding zero (Figure~\ref{fig:gdn13b}(c)). At the same time, the equal-norm decay-only control yields a larger logit-contrast gain than projection restoration in all 12 cells. Together, these contrasts show that restoring the projection residual suffices to improve continuous readout in this checkpoint without establishing projection loss as the sole contributing direction.

Binary retrieval gains remain statistically uncertain and carry a trade-off on edited facts (Table~\ref{tab:gdn13b_surg}): the strongest binary comparison achieves six wins and zero losses (Holm-adjusted $p=0.375$), requiring strictly positive margins in both worlds leaves five wins and zero losses (unadjusted $p=0.063$), and World-A revised-fact accuracy decreases in seven of the 12 cells. Because each template reuses the same 36 streams across its six cells, reported intervals are cellwise, and some shams shift readout relative to the unperturbed baseline. Separating natural failure shares more sharply would additionally require fixing a reference trajectory and accounting for operator-write interactions.

Finally, an appendix probe tests one frozen 3:1 hybrid checkpoint, Qwen3.5-2B (Appendix~\ref{app:gdn13b}, Table~\ref{tab:qwen35_hybrid}). On our paired lookup task, differences in full-attention KV caches alone suffice to preserve candidate recall when recurrent and convolution caches are averaged across the two runs.

%% file: sections/05_boundaries.tex
\section{Interface and System Boundaries}
\label{sec:boundaries}

\subsection{Self-Readout, Partial Lookups, and Key Drift}

Reading the old value back from the same linear state reduces Exact-Diff algebraically to unit-step DeltaNet (Proposition~\ref{prop:self_read}; double-precision check in Appendix~\ref{app:boundaries}). Under the tested offline collision-ranked policy on MultiWOZ~2.4, supplying exact old values to 10\% or 25\% of writes yields no retention gain over pure DeltaNet, since contraction is governed by the keys and gates of the remaining Delta steps (Appendix~\ref{app:boundaries}).

\begin{figure}[t]
  \centering
  \includegraphics[width=\columnwidth]{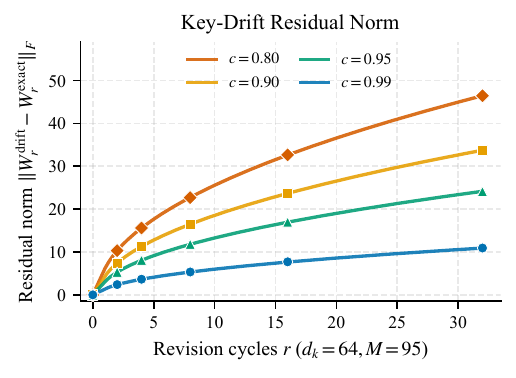}
  \caption{Residual state error under independent key drift ($d_k=64, M=95$), where $c$ is the cosine similarity between each drifted key and its original key. Curves show the theoretical RMS from Theorem~\ref{thm:bound}; points show the empirical mean Frobenius norm across 32 trials.}
  \label{fig:drift}
\end{figure}

When a key representation moves across revisions, exact cancellation requires \emph{ExactMove}, which subtracts the old entry at its previous key address and adds the new entry at its current key address. Subtracting at the current key instead leaves an uncancelled residual whose theoretical RMS grows as $\sqrt{r}$ at fixed nonzero drift, closely tracked by the empirical mean Frobenius norm in Figure~\ref{fig:drift}. At $r=32$, ExactMove maintains 91--100\% single untouched-target accuracy across all four tested drift levels (Appendix~\ref{app:boundaries}).

\subsection{MediaWiki Replay Under a Persistent-State Budget}
\label{sec:mediawiki}

To test how dense matrix memory compares against explicit storage under a fixed byte budget, we replay chronological Wikipedia Infobox edits on 50 locked test pages using frozen Qwen3-Embedding-0.6B embeddings. Each page runs through its natural edit history followed by seven constructed revision stress passes, evaluated at the final checkpoint under a 64\,KiB persistent-state budget (shared candidate tracker and value dictionary sit outside the budget, and quantized lookup expands beyond 64\,KiB in float32 during retrieval). Alongside Exact-Diff and validation-tuned Delta, we compare \emph{Exact-ID}, which looks up values by exact field identifier in a hash table, \emph{INT4 CosMerge}, a quantized key-value archive that merges entries with similar keys, and an \emph{INT4 Ring FIFO} buffer (capacity, shape, and tuning accounting in Appendix~\ref{app:tables}).

\begin{table}[t]
\centering
\caption{Locked 64\,KiB MediaWiki replay at the final checkpoint after natural history and seven stress passes (\%, persistent state only; Appendix~\ref{app:tables}). We credit an Exact-ID lookup only when the gold value also appears in the causal top 32 (unconstrained canonical lookup hits 100.0\% on both splits).}
\label{tab:mw64}
\setlength{\tabcolsep}{4pt}
\resizebox{\columnwidth}{!}{%
\begin{tabular}{@{}lcccc@{}}
\toprule
Method (64\,KiB persistent state) & \multicolumn{2}{c}{Canonical ($3{,}037$)} & \multicolumn{2}{c}{Explicit aliases ($263$)} \\
\cmidrule(lr){2-3}\cmidrule(lr){4-5}
 & Unchanged & Updated & Unchanged & Updated \\
\midrule
Exact-ID & \textbf{99.3} & \textbf{100.0} & \textbf{19.9} & \textbf{33.3} \\
INT4 CosMerge & 53.6 & 66.1 & 5.8 & 10.5 \\
INT4 Ring FIFO & 4.9 & 65.2 & 0.5 & 10.5 \\
Delta (val-tuned) & 27.2 & 70.9 & 2.4 & 10.5 \\
Exact-Diff & 32.2 & 20.0 & 4.4 & 1.8 \\
\bottomrule
\end{tabular}}
\end{table}

Exact-ID dominates canonical queries even under the Top-32 candidate restriction, and INT4 CosMerge also outperforms Exact-Diff on both canonical splits (Table~\ref{tab:mw64}). After the seven stress passes, Exact-Diff retains slightly more unchanged canonical bindings than validation-tuned Delta ($32.2\%$ vs.\ $27.2\%$), yet retrieves only $20.0\%$ of updated values compared with $70.9\%$ for tuned Delta. On explicit aliases, the paired intervals for binding-weighted differences between CosMerge and Exact-Diff include zero (with page-level intervals conditional on the shared replay stream; Appendix~\ref{app:boundaries}).

%% file: sections/06_related.tex
\section{Related Work}
\label{sec:related}

Fixed-size recurrent memories span linear Transformers \citep{katharopoulos2020transformers}, Fast Weight Programmers \citep{schmidhuber1992learning,schlag2021linear}, and state-space models \citep{gu2024mamba,dao2024transformers}, motivating DeltaNet \citep{yang2024parallelizing} and Gated-DeltaNet \citep{yang2025gated}. \citet{nichani2025understanding} proved near-quadratic capacity for static outer-product associative memory under a fixed positive margin, while \citet{schlag2021linear} compared additive and delta-rule updates on latest-value retrieval after repeated overwrites. Complementary studies analyze copying, state expressivity, orthogonal variable tracking, and single-pass capacity under small gates and scale-free readout \citep{arora2024zoology,jelassi2024repeat,merrill2024illusion,statebench2026,lindqvist2026eliciting}. We instead bound joint capacity for coupled Delta under repeated revisions and ask what exact superseded values preserve as edit history grows.

Recent architectural extensions refine delta-rule memory along distinct axes, including mixture-of-memories \citep{du2025mom}, curvature preconditioning \citep{tumma2026preconditioned}, and Kaczmarz normalization \citep{zou2026kla}. Among gated variants, KDA introduces channel-wise diagonal decay \citep{kda2025}, EDA decouples the erase address while keeping its write gate coupled \citep{eda2026}, and GDN-2 separates erase and write gates directly \citep{gdn2_2026}. Corollary~\ref{cor:eda_kda} places KDA and EDA inside our coupled $O(d_k)$ ceiling, whereas GDN-2 lies outside the coupled regime and its general multi-round theoretical capacity remains open. On pretrained Gated-DeltaNet models, prior mechanistic studies analyze head specialization and selective writing \citep{howlinearremembers2026,zhang2026sila}; we complement those observational findings with causal write-gate sweeps and surgical state-difference restoration after controlled edits.

Our proofs draw on cyclic Kaczmarz contraction \citep{strohmer2009randomized,oswald2015convergence} and log-concave anti-concentration \citep{prekopa1973logarithmic,saumard2014log,bobkov2015concentration}, connecting the resulting load bounds with classical associative capacity in Hopfield networks \citep{hopfield1982neural,ramsauer2021hopfield}.

%% file: sections/07_conclusion.tex
\section{Discussion}
\label{sec:conclusion}

A coupled Delta gate ties writing to contraction along the written key. At fixed positive margin, the resulting Frobenius budget deterministically caps recallable writes in a pass at $<4d_k/\gamma^2$ for arbitrary unit keys, while repeated revisions, spherical contraction, and zero-margin anti-concentration govern untouched-fact collapse well inside that budget. Exact differences cancel the history at stable keys, so independent-value capacity scales with the matrix area and depends only on the current dictionary and candidate geometry.

What happens when the write interface supplies an inaccurate old value? Consider two additive Exact-Diff runs sharing the same initial state, keys, new values, and write steps, where one receives exact $v_t^{\old}$ and the other substitutes an estimate $\hat{v}_t^{\old}$ (including state-dependent nonlinear decoding of $W_{t-1}k_t$). Their final states obey the trajectory identity
\[
  W_T - W_T^\star \;=\; \sum_{t \le T} \bigl(v_t^{\old} - \hat{v}_t^{\old}\bigr) k_t^\top,
\]
where stable keys and a compatible initial state ($W_0=0$) make $W_T^\star$ the clean outer-product sum of the current dictionary. Correlated estimation errors can therefore accumulate along the same direction, and state-dependent decoding can alter parallel scans; empirically, a related multi-round drift appears when learned approximate subtraction in old+new write GDN-2 runs for eight cycles on correlated dialogue streams. In coding-agent and dialogue workflows, a sliding window can supply exact old values while recent edits remain local, external editors or tool logs emit explicit diffs, and deferred commits can amortize rapid iterations before first archival, though later edits to archived facts still require canceling or updating the archive. Routing frequently edited state to separate heads or an explicit external store can protect settled constraints when isolation holds, while gate-decoupled recurrences such as GDN-2 \citep{gdn2_2026} leave the coupled regime of Theorem~\ref{thm:delta} and Proposition~\ref{prop:spherical_delta} with general multi-round capacity still open. Any practical design must account for the storage and computation needed to obtain and route these updates.

Several boundaries qualify our findings. The scaling sweeps fix $C=64$, a shared value codebook removes the observed superlinear trend on the tested grid, and key drift leaves uncancelled residuals. Trained-model comparisons evaluate recurrence rules inside shared 8\,KiB scaffolds rather than full production layers, and the MultiWOZ-derived streams use synthetic session assignments and controlled in-ontology edits rather than natural multi-turn timing or end-to-end dialogue state tracking. Our pretrained interventions establish a continuous readout effect in one frozen checkpoint, and on the persistent-state Wikipedia replay, explicit lookup and a mergeable archive outperform Exact-Diff on canonical retrieval.

%% file: appendix/A_proofs.tex
\section{Formal Statements and Complete Proofs}
\label{app:proofs}

This appendix provides the complete formal hypotheses, non-asymptotic constants, and self-contained proofs for all theoretical results in Section~\ref{sec:theory}. It is organized as follows:
\begin{itemize}[leftmargin=*,itemsep=2pt,topsep=4pt]
  \item \textbf{Appendix~\ref{app:formal}} collects notation, two-world coupling definitions, and formal statements of Propositions~\ref{prop:rollback}, \ref{prop:self_read}, and~\ref{prop:spherical_delta} and Theorems~\ref{thm:delta}--\ref{thm:bound}.
  \item \textbf{Appendix~\ref{app:lemmas}} establishes four self-contained technical lemmas (margin necessity, telescoping energy contraction, spherical sub-Gaussian/$\chi^2$ bounds, and log-concave maximum density).
  \item \textbf{Appendices~\ref{app:proof_thm1}--\ref{app:proof_zm}} prove Proposition~\ref{prop:rollback}, Theorem~\ref{thm:delta}, Proposition~\ref{prop:spherical_delta}, their non-expansive pre-factor extension to KDA and EDA (Corollary~\ref{cor:eda_kda}), and the zero-margin diagnostic bound (Proposition~\ref{prop:zero_margin}).
  \item \textbf{Appendix~\ref{app:proof_rest}} proves Theorem~\ref{thm:sd}, Corollary~\ref{cor:sep}, Proposition~\ref{prop:additive_boundary}, Proposition~\ref{prop:self_read}, and Theorem~\ref{thm:bound}.
\end{itemize}

\subsection{Formal Notation and Non-Asymptotic Theorem Statements}
\label{app:formal}

Throughout, $\|\cdot\|_2$ denotes the Euclidean vector norm and spectral matrix norm, $\|\cdot\|_F$ denotes the Frobenius norm, $\lambda_{\min}^+(G)$ denotes the smallest strictly positive eigenvalue of a nonzero positive semidefinite matrix $G$, $\Sphere^{d-1} := \{x \in \R^d : \|x\|_2 = 1\}$ denotes the unit sphere with Haar measure $\Unif(\Sphere^{d-1})$, and the ordered right-product is
\[
  \oprod{s=a}{b} A_s \;:=\; A_a A_{a+1} \cdots A_b,
  \qquad\text{with}\qquad
  \oprod{s=a}{b} A_s \;:=\; I_{d_k} \;\;\text{whenever } a > b.
\]

\paragraph{Bindings and Stream Schedule.}
Fix $N \ge 2$ active bindings $i \in \{0,\dots,N-1\}$ with unit keys $k_0,\dots,k_{N-1} \in \Sphere^{d_k-1}$ and unit values in $\Sphere^{d_v-1}$.
\begin{itemize}[leftmargin=*,itemsep=2pt,topsep=3pt]
  \item \emph{Unchanged target ($i=0$):} Key $k_* := k_0$ is written once at step $t_* \ge 1$ with value $v_0^{\cur}$ and never modified again.
  \item \emph{Evaluated subsequent bindings ($\mathcal{I}_{\rev} \subseteq \{1,\dots,N-1\}$, $M := |\mathcal{I}_{\rev}| \ge 1$):}
  For pure single-pass insertion ($r = 0$), $\mathcal{I}_{\rev}$ consists of $M$ bindings inserted strictly after step $t_*$ at unique steps $t_j > t_*$ with active values $v_j^{\cur} := v_j^{(0)}$ (and $v_i^{\cur} := v_i^{(0)}$ for all $i$).
  For $r \ge 1$, after initialization by $t_{\mathrm{init}} \ge t_*$, baseline stream $\mathcal{S}$ executes $r$ revision cycles over $\mathcal{I}_{\rev}$, updating each $j \in \mathcal{I}_{\rev}$ once per cycle to $v_j^{(\ell)}$ and ending at step $T$ with active values $v_j^{\cur} := v_j^{(r)}$ ($j \in \mathcal{I}_{\rev}$) and $v_i^{\cur} := v_i^{(0)}$ ($i \notin \mathcal{I}_{\rev}$).
\end{itemize}

\paragraph{Margin Retrieval and Common World~A Coupling.}
Given candidate set $\mathcal{C}_i \subset \Sphere^{d_v-1}$ ($|\mathcal{C}_i| = C \ge 2$), linear readout $y = W k_q$ achieves fixed-scale $\gamma$-margin retrieval ($\gamma \ge 0$) for target $v \in \mathcal{C}_i$ iff
\begin{equation}
  m(y; v, \mathcal{C}_i) \;:=\; \langle v, y \rangle - \max_{c \in \mathcal{C}_i \setminus \{v\}} \langle c, y \rangle \;>\; \gamma.
  \label{eq:margin}
\end{equation}
Under \emph{Common World~A Coupling}, World~A is the shared baseline stream $\mathcal{S}$:
\begin{itemize}[leftmargin=*,itemsep=2pt,topsep=3pt]
  \item For the unchanged target $i=0$, counterfactual stream $\mathcal{S}_B^{(0)}$ mutates only step $t_*$ from $v_0^{\cur}$ to a distinct $v_0^- \in \mathcal{C}_0 \setminus \{v_0^{\cur}\}$, with $\Delta v := v_0^{\cur} - v_0^-$. The \emph{Unchanged Target Event} $U_r(\gamma)$ holds iff both worlds achieve margin $> \gamma$ at $k_*$.
  \item For each $j \in \mathcal{I}_{\rev}$ at its final write step $t_j$ (final cycle for $r \ge 1$, or unique post-$t_*$ insertion for $r = 0$) with value $v_j^{\cur} = v_j^{(r)}$, stream $\mathcal{S}_B^{(j)}$ mutates only step $t_j$ to a distinct $v_j^- \in \mathcal{C}_j \setminus \{v_j^{\cur}\}$. The \emph{Evaluated Final-Write Event} $R_j(\gamma)$ holds iff both worlds achieve margin $> \gamma$ at $k_j$.
\end{itemize}
These define the prescribed-subset and fraction-$p$ joint events
\begin{equation}
  E_S(\gamma) \;:=\; U_r(\gamma) \cap \bigcap_{j \in S} R_j(\gamma),
  \qquad
  E_{\ge p}(\gamma) \;:=\; U_r(\gamma) \cap \left\{\frac{1}{M}\sum_{j \in \mathcal{I}_{\rev}} \ind\{R_j(\gamma)\} \ge p\right\}.
  \label{eq:joint_events}
\end{equation}

\bigskip
\begin{formalstatement}{Proposition}{prop:rollback}{Rollback Invariance and Finite-Round Erasure}
Consider the single-state Delta / Gated-Delta recurrence \eqref{eq:delta_intro} ($\alpha_t \in (0,1]$, $\beta_t \in [0,2]$) under the counterfactual pair $(\mathcal{S}, \mathcal{S}_B^{(0)})$ sharing identical keys, values, and gates at all post-intervention steps $t > t_*$, and identical pre-intervention state $W^- := W_{t_*-1}$.
\begin{enumerate}[label=(\alph*),leftmargin=*,itemsep=4pt]
  \item \emph{Exact Linear Contraction Law.} At $t_*$,
  \begin{equation}
    \begin{aligned}
      \Delta W_{t_*} \;:=\; W_{t_*}^{(\mathcal{S})} - W_{t_*}^{(0,B)} &= (\alpha_*^{(A)} - \alpha_*^{(B)})W^- \\
      &\quad + \Big[\beta_*^{(A)} v_0^{\cur} - \beta_*^{(B)} v_0^- - (\alpha_*^{(A)}\beta_*^{(A)} - \alpha_*^{(B)}\beta_*^{(B)}) W^- k_*\Big] k_*^\top.
    \end{aligned}
    \label{eq:inj}
  \end{equation}
  In particular, shared $(\alpha_*,\beta_*)$ yields $\Delta W_{t_*} = \beta_* \Delta v\, k_*^\top$, while $W^- = 0$ yields $\Delta W_{t_*} = (\beta_*^{(A)} v_0^{\cur} - \beta_*^{(B)} v_0^-) k_*^\top$. For every $T \ge t_*$,
  \begin{equation}
    \Delta W_T \;=\; \left(\prod_{s=t_*+1}^{T}\alpha_s\right)\Delta W_{t_*}\oprod{s=t_*+1}{T}\big(I_{d_k}-\beta_s k_s k_s^\top\big).
    \label{eq:contraction}
  \end{equation}
  Across pre-cycle steps ($P_{\pre}, \bar{\alpha}_{\pre}$) and $r \ge 0$ revision cycles with ordered operators $P_1, \dots, P_r$ and decays $\bar{\alpha}_1, \dots, \bar{\alpha}_r$, whenever $\Delta W_{t_*} = \Delta v_{\eff} k_*^\top$,
  \begin{equation}
    \Delta y_r(k_q) \;:=\; \big(W_r^{(\mathcal{S})} - W_r^{(0,B)}\big) k_q \;=\; \bar{\alpha}_{\pre}\left(\prod_{\ell=1}^{r}\bar{\alpha}_\ell\right) \Delta v_{\eff}\,\big(k_*^\top P_{\pre} P_1 \cdots P_r k_q\big).
    \label{eq:output_diff}
  \end{equation}
  Holding fixed the realized post-$t_*$ recurrence operators and $\Delta W_{t_*}$, the additive value terms $\beta_s v_s^{\newv} k_s^\top$ cancel identically, so $\Delta W_T$ is invariant to subsequent revised values (including exact rollback).

  \item \emph{Deterministic Finite-Round Failure Above Full Rank ($\gamma > 0$).} Suppose $(\alpha_*,\beta_*)$ are shared at $t_*$, $M \ge 1$, and per-cycle gates satisfy $\beta_j^{(\ell)} \in [\beta_{\min}, \beta_{\max}] \subseteq (0,2)$ over $U := \Span(\{k_j\}_{j \in \mathcal{I}_{\rev}})$, with spectral norms $\rho_\ell := \|P_\ell|_U\|_2 \in [0, 1)$ bounded explicitly in Lemma~\ref{lem:energy}. If $U = \R^{d_k}$ (a.s.\ for $M \ge d_k$ independent spherical or jointly non-degenerate keys), then $U_r(\gamma)$ at $k_q = k_*$ fails deterministically whenever
  \begin{equation}
    \beta_* \|\Delta v\|_2^2 \, \bar{\alpha}_{\pre} \prod_{\ell=1}^{r} (\bar{\alpha}_\ell \rho_\ell) \;\le\; 2\gamma.
    \label{eq:det_fail}
  \end{equation}
  For identical cycles with $\beta_* > 0$, $\bar{\alpha}\rho \in (0,1)$, and $2\gamma < \beta_*\|\Delta v\|_2^2\bar{\alpha}_{\pre}$, \eqref{eq:det_fail} holds once
  \[
    r \;\ge\; \frac{\ln\!\big(\beta_*\|\Delta v\|_2^2\bar{\alpha}_{\pre}/(2\gamma)\big)}{\ln(1/(\bar{\alpha}\rho))}.
  \]
  Conversely, if $U \subsetneq \R^{d_k}$, pre-cycle keys lie in $U$, and $\bar{\alpha}_{\pre}=\bar{\alpha}_\ell=1$, then
  \[
    \big|k_*^\top P_{\pre}P_1\cdots P_r k_* - \|k_*^\perp\|_2^2\big| \;\le\; \left(\prod_{\ell=1}^r \rho_\ell\right)\|k_*^\parallel\|_2^2.
  \]
\end{enumerate}
\end{formalstatement}

\medskip
\begin{formalstatement}{Theorem}{thm:delta}{Distribution-Free Deterministic Subsequent-Write Ceiling ($r \ge 0$)}
Fix any $r \ge 0$ and $\gamma \in (0, 2)$ (for $\gamma \ge 2$ and $\beta_t \in [0, 1]$, $R_j(\gamma) = \emptyset$). Let the $M$ evaluated writes occur in chronological order at distinct steps $t_1 < \dots < t_M \le T$ in the evaluated pass (final-cycle revisions for $r \ge 1$, or post-$t_*$ insertions for $r = 0$). Under Common World~A Coupling, assume only that $\alpha_t \in (0, 1]$ and $\beta_t \in [0, 1]$ everywhere, and that each pair $(\mathcal{S}, \mathcal{S}_B^{(j)})$ ($j \in \mathcal{I}_{\rev}$) shares pre-intervention state, swap-step $(\alpha_{t_j}, \beta_{t_j}, k_j)$, and all post-swap keys, values, and gates with $\mathcal{S}$. Then deterministically, for arbitrary unit keys $k_1, \dots, k_M \in \Sphere^{d_k-1}$ and without testing the unchanged target $U_r(\gamma)$,
\begin{equation}
  \sum_{j=1}^{M} \ind\{R_j(\gamma)\} \;<\; \frac{4 d_k}{\gamma^2}.
  \label{eq:thm1_frob}
\end{equation}
In particular, passing at least fraction $p \in (0, 1]$ of the $M$ evaluated writes deterministically requires $M < \frac{4 d_k}{p \gamma^2}$.
\end{formalstatement}

\medskip
\begin{proposition}[Spherical Unchanged-Target Contraction on $E_S(\gamma)$ and $E_{\ge p}(\gamma)$ ($r \ge 0$)]
\label{prop:spherical_delta}
Under the assumptions of Theorem~\ref{thm:delta}, assume further:
\begin{itemize}[leftmargin=1.8em,itemsep=1pt,topsep=2pt]
  \item[(i)] the target's initial write gate satisfies a deterministic upper bound $\beta_* \le B_*$ ($B_* > 0$), and $(\mathcal{S}, \mathcal{S}_B^{(0)})$ also shares pre-intervention state, swap-step gates, and all post-swap keys and gates with $\mathcal{S}$;
  \item[(ii)] in the evaluated pass, defining the backward filtration over all post-$t_j$ steps (including any steps interleaved between evaluated writes or after $t_M$), $\mathcal{F}_j := \sigma(k_*, \{k_s, \alpha_s, \beta_s\}_{s > t_j})$, we have $k_j \mid \mathcal{F}_j \sim \Unif(\Sphere^{d_k-1})$ for all $j \in \{1,\dots,M\}$.
\end{itemize}
Set $\theta := \frac{\gamma}{2}(2 - \frac{\gamma}{2}) > 0$ and $\ln_+(x) := \max(0, \ln x)$. Then for every fixed $r \ge 0$:
\begin{enumerate}[label=(\arabic*),leftmargin=*,itemsep=2pt]
  \item For any deterministic pre-specified subset $S \subseteq \mathcal{I}_{\rev}$,
  \begin{equation}
    \Prob\big(E_S(\gamma)\big) \;\le\; \min\!\left\{1,\; \frac{4 B_*^2}{\gamma^2}\exp\!\left(-\frac{\theta |S|}{d_k}\right)\right\}.
    \label{eq:thm1_c1}
  \end{equation}
  \item For any data-dependent passing fraction $p \in (0, 1]$ and $d_k \ge 3$, whenever $M \ge \frac{128\,d_k}{\theta p^3}\ln_+\!\big(\frac{4 B_*^2}{\gamma^2}\big)$,
  \begin{equation}
    \Prob\big(E_{\ge p}(\gamma)\big) \;\le\; \exp\!\left(-\Big(\frac{\ln 2}{2} - \frac{1}{4}\Big) p M\right).
    \label{eq:thm1_c2}
  \end{equation}
\end{enumerate}
\end{proposition}

\medskip
\begin{formalstatement}{Theorem}{thm:sd}{Revision-Invariant Capacity of Exact-Diff}
Consider Exact-Diff \eqref{eq:sd_intro} initialized at $W_0 = 0$ with exact previous values $v_t^{\old}$, stable keys $k_0, \dots, k_{N-1} \stackrel{\mathrm{i.i.d.}}{\sim} \Unif(\Sphere^{d_k-1})$, and linear readout $y_i = W_L k_i$ at any fixed checkpoint $L \ge N$.
\begin{enumerate}[label=(\alph*),leftmargin=*,itemsep=4pt]
  \item \emph{Exact Revision-History Invariance.} In exact real arithmetic, $W_L = \sum_{i=0}^{N-1} v_i^{\cur} k_i^\top$, depending solely on $\{v_i^{\cur}\}_{i=0}^{N-1}$.
  \item \emph{Single-Binding Two-World $\gamma$-Margin Guarantee.} Fix binding $i \in \{0,\dots,N-1\}$, margin $\gamma \in [0, \frac{1}{2})$, and $\delta_0 \in (0, 1)$. Under Common World~A Coupling ($v_i^+ = v_i^{\cur} \in \mathcal{C}_i$, distinct $v_i^- \in \mathcal{C}_i$, $|\mathcal{C}_i| = C \ge 2$), assume $\{v_j^{\cur}\}_{j \neq i} \stackrel{\mathrm{i.i.d.}}{\sim} \Unif(\Sphere^{d_v-1})$ are jointly independent of $(K, \mathcal{C}_i, v_i^{\cur}, v_i^-)$, and either:
  \begin{itemize}[leftmargin=1.8em,itemsep=1pt,topsep=2pt]
    \item[(i)] almost surely, $\langle v, c \rangle \le \frac{1}{2}$ for each $v \in \{v_i^{\cur}, v_i^-\}$ and all $c \in \mathcal{C}_i \setminus \{v\}$; or
    \item[(ii)] $v_i^{\cur} \sim \Unif(\Sphere^{d_v-1})$, $\mathcal{C}_i = \{c_0, \dots, c_{C-1}\}$ sets $c_0 := v_i^{\cur}$ and draws $c_1, \dots, c_{C-1} \stackrel{\mathrm{i.i.d.}}{\sim} \Unif(\Sphere^{d_v-1})$ independently of $(v_i^{\cur}, K, \{v_j^{\cur}\}_{j \neq i})$ with $v_i^- := c_1$, and $d_v \ge 8\ln(8C/\delta_0)$.
  \end{itemize}
  Then $U_r(\gamma)$ ($i=0$) or $R_i(\gamma)$ ($i \in \mathcal{I}_{\rev}$) succeeds with probability at least $1 - \delta_0$ whenever
  \begin{equation}
    N \;\le\; 1 + \frac{(\frac{1}{2} - \gamma)^2 \, d_k d_v}{4 \ln\!\big(\frac{4(C-1)}{\delta_0}\big)} - 2\ln\!\left(\frac{4}{\delta_0}\right).
    \label{eq:sd_single}
  \end{equation}
  \item \emph{Common Joint Events $E_{\ge p}(\gamma)$ and $E_S(\gamma)$.} Fix $\gamma \in [0, \frac{1}{2})$ and $\delta \in (0,1)$, let baseline active values $\{v_i^{\cur}\}_{i=0}^{N-1} \stackrel{\mathrm{i.i.d.}}{\sim} \Unif(\Sphere^{d_v-1})$ be independent of $K$, and suppose each evaluated binding $i \in \{0\} \cup \mathcal{I}_{\rev}$ satisfies Part~(b)(i) or (b)(ii) with $\{v_j^{\cur}\}_{j \neq i}$ jointly independent of $(K, \mathcal{C}_i, v_i^{\cur}, v_i^-)$.
  \begin{enumerate}[label=(\arabic*),leftmargin=*,itemsep=2pt]
    \item \emph{Fraction-$p$ ($p \in (0,1)$, zero $\log N$ loss):} With $\delta_0 := \frac{(1-p)\delta}{2}$ (and $d_v \ge 8\ln(\frac{16C}{(1-p)\delta})$ under (ii)), $\Prob(E_{\ge p}(\gamma)) \ge 1 - \delta$ whenever
    \begin{equation}
      N \;\le\; 1 + \frac{(\frac{1}{2} - \gamma)^2 \, d_k d_v}{4\ln\!\big(\frac{8(C-1)}{(1-p)\delta}\big)} - 2\ln\!\left(\frac{8}{(1-p)\delta}\right).
      \label{eq:sd_frac}
    \end{equation}
    \item \emph{All-pass on deterministic $S \subseteq \mathcal{I}_{\rev}$ (including $S = \mathcal{I}_{\rev}$):} With $d_v \ge 8\ln(\frac{8 d_k d_v C}{\delta})$ under (ii), $\Prob(E_S(\gamma)) \ge 1 - \delta$ whenever
    \begin{equation}
      N \;\le\; 1 + \frac{(\frac{1}{2} - \gamma)^2 \, d_k d_v}{4\ln\!\big(\frac{4 d_k d_v C}{\delta}\big)} - 2\ln\!\left(\frac{4 d_k d_v}{\delta}\right).
      \label{eq:sd_all}
    \end{equation}
  \end{enumerate}
\end{enumerate}
\end{formalstatement}

\medskip
\begin{formalstatement}{Proposition}{prop:self_read}{Self-Readout Equivalence and Partial Exact Lookups}
\leavevmode
\begin{enumerate}[label=(\alph*),leftmargin=*,itemsep=4pt]
  \item \emph{Algebraic Self-Read Equivalence.} Substituting $\hat{v}_t^{\old} := W_{t-1} k_t$ into \eqref{eq:sd_intro} yields
  \[
    W_{t-1} + \big(v_t^{\newv} - W_{t-1} k_t\big)k_t^\top
    \;=\;
    W_{t-1}\big(I_{d_k} - k_t k_t^\top\big) + v_t^{\newv} k_t^\top,
  \]
  algebraically identical to unit-step ($\alpha_t = \beta_t = 1$) Delta \eqref{eq:delta_intro}.

  \item \emph{Exact Residual Product Under Partial Exact Lookups.} Partition post-intervention steps $t \in \{t_*+1, \dots, T\}$ into exact-diff steps $\mathcal{T}_{\exact}$ (identical external increment $(v_t^{\newv} - v_t^{\old})k_t^\top$ across $(\mathcal{S}, \mathcal{S}_B^{(0)})$) and fallback Delta steps $\mathcal{T}_{\mathrm{delta}}$, with shared partition, keys, and gates across worlds. Then
  \begin{equation}
    \Delta W_T \;=\; \left(\prod_{t \in \mathcal{T}_{\mathrm{delta}}} \alpha_t\right) \Delta W_{t_*} \oprod{t \in \mathcal{T}_{\mathrm{delta}}}{} \big(I_{d_k} - \beta_t k_t k_t^\top\big).
    \label{eq:partial}
  \end{equation}
  If $\mathcal{T}_{\mathrm{delta}}$ contains $r_{\mathrm{rem}}$ contiguous, non-overlapping chronological Delta blocks each spanning $\R^{d_k}$ with uniform contraction $\le \bar{\rho} < 1$, then $\|\Delta W_T\|_2$ decays as $\bar{\rho}^{r_{\mathrm{rem}}}$. Both the deterministic Frobenius budget of Theorem~\ref{thm:delta} and the spherical contraction bound of Proposition~\ref{prop:spherical_delta} apply strictly to the remaining final-cycle shared Delta steps in $\mathcal{T}_{\mathrm{delta}}$ (requiring backward conditional uniformity and $\beta_j^{(r)} > \gamma/2$ for Proposition~\ref{prop:spherical_delta}).
\end{enumerate}
\end{formalstatement}

\medskip
\begin{formalstatement}{Theorem}{thm:bound}{Independent Per-Round Key Drift}
Initialize $k_0, \dots, k_M \in \Sphere^{d_k-1}$ ($M=N-1$, $k_j^{(0)} := k_j$) at identical $W_0$, and fix $c \in [0, 1]$ ($k_j^{(\ell)} := k_j$ for $c=1$). For $c \in [0, 1)$ ($d_k \ge 2$) and $r \ge 1$, let cycle $\ell \in \{1,\dots,r\}$ use drifted key
\[
  k_j^{(\ell)} \;=\; c\, k_j + \sqrt{1-c^2}\, u_j^{(\ell)},
\]
with independent zero-mean unit perturbations $u_j^{(\ell)} \in \Sphere^{d_k-1} \cap k_j^\perp$ (independent of values) and mutually independent zero-mean unit values $\{v_j^{(\ell)}\}$ independent of keys. Comparing ExactMove ($W_r^{\exact} := v_0 k_0^\top + \sum_{j=1}^M v_j^{(r)}(k_j^{(r)})^\top$) against naive Exact-Diff $W_r^{\drift}$: for $r=0$, $W_0^{\drift} - W_0^{\exact} = 0$; for $r \ge 1$, $W_r^{\drift} - W_r^{\exact} = \sum_{j=1}^M \sum_{\ell=0}^{r-1} v_j^{(\ell)}(k_j^{(\ell)} - k_j^{(\ell+1)})^\top$ and
\begin{equation}
  \E\big[\|W_r^{\drift} - W_r^{\exact}\|_F^2\big] \;=\; 2M(1-c)\big[1 + (r-1)(1+c)\big].
  \label{eq:drift}
\end{equation}
If additionally $\Cov(v_j^{(\ell)}) = \frac{1}{d_v}I_{d_v}$, $k_0 \sim \Unif(\Sphere^{d_k-1})$ is independent of $\{k_j^{(\ell)}\}_{j \ge 1}$, and unit $w \in \Sphere^{d_v-1}$ is fixed (or jointly independent of $\{v_j^{(\ell)}, k_j^{(\ell)}, k_0\}$), then
\begin{equation}
  \E\!\left[\big\langle w,\, (W_r^{\drift} - W_r^{\exact}) k_0\big\rangle^2\right] \;=\; \frac{2M(1-c)\big[1 + (r-1)(1+c)\big]}{d_k d_v}.
  \label{eq:drift_var}
\end{equation}
\end{formalstatement}

\subsection{Preliminary Lemmas}
\label{app:lemmas}

\begin{lemma}[Distribution-Free Two-World Margin Necessary Condition]
\label{lem:margin}
For any states $W^{(A)}, W^{(B)} \in \R^{d_v \times d_k}$, query $k_q \in \R^{d_k}$, candidate set $\mathcal{C} \ni v_+, v_-$ ($v_+ \neq v_-$), and $\gamma \ge 0$,
\[
  \min\!\Big(m(W^{(A)} k_q; v_+, \mathcal{C}),\, m(W^{(B)} k_q; v_-, \mathcal{C})\Big) > \gamma
  \;\implies\;
  \langle v_+ - v_-,\, (W^{(A)} - W^{(B)}) k_q \rangle > 2\gamma.
\]
\end{lemma}
\begin{proof}
Since $v_- \in \mathcal{C} \setminus \{v_+\}$ and $v_+ \in \mathcal{C} \setminus \{v_-\}$,
\begin{align*}
  \langle v_+ - v_-,\, W^{(A)} k_q \rangle &\ge m(W^{(A)}k_q; v_+, \mathcal{C}) > \gamma, \\
  -\langle v_+ - v_-,\, W^{(B)} k_q \rangle = \langle v_- - v_+,\, W^{(B)} k_q \rangle &\ge m(W^{(B)}k_q; v_-, \mathcal{C}) > \gamma.
\end{align*}
Adding the two inequalities yields the claim.
\end{proof}

\medskip
\begin{lemma}[Telescoping Energy Identity and Elementary Spectral Contraction]
\label{lem:energy}
Let $M \ge 0$, $k_1, \dots, k_M \in \Sphere^{d_k-1}$ with $U := \Span(k_1,\dots,k_M)$ and $G := \sum_{j=1}^M k_j k_j^\top$, and $\beta_1,\dots,\beta_M \in [0,2]$. Define $P_{a\to b} := \oprod{j=a}{b}(I_{d_k} - \beta_j k_j k_j^\top)$ and $P := P_{1\to M}$.
\begin{enumerate}[label=(\arabic*),leftmargin=*,itemsep=2pt]
  \item For every $x \in \R^{d_k}$ and $q_j := P_{j+1\to M} x$ ($q_M = x$, $q_0 = P x$),
  \begin{equation}
    \|x\|_2^2 - \|Px\|_2^2 \;=\; \sum_{j=1}^{M} \beta_j(2 - \beta_j)(k_j^\top q_j)^2 \;\ge\; 0,
    \label{eq:app_energy}
  \end{equation}
  so $\|P\|_2 \le 1$, $P|_{U^\perp} = I_{U^\perp}$, and $P(U) \subseteq U$.
  \item If $M \ge 1$ and $\beta_j \in [\beta_{\min}, \beta_{\max}] \subseteq (0,2)$ with $\tilde{\beta} := \min_j \beta_j(2-\beta_j) > 0$, then
  \begin{equation}
    0 \;\le\; \rho := \|P|_U\|_2 \;\le\; \sqrt{1 - \frac{\tilde{\beta}\,\lambda_{\min}^+(G)}{\Big(1 + \beta_{\max}\sqrt{\frac{\Tr(G^2) - M}{2}}\Big)^2}} \;<\; 1.
    \label{eq:app_rho}
  \end{equation}
\end{enumerate}
\end{lemma}
\begin{proof}
\emph{Part (1).} Both sides of \eqref{eq:app_energy} vanish for $M=0$. For $M \ge 1$, the recursion $q_{j-1} = q_j - \beta_j(k_j^\top q_j)k_j$ with $\|k_j\|_2 = 1$ gives
\[
  \|q_{j-1}\|_2^2 \;=\; \|q_j\|_2^2 - \beta_j(2-\beta_j)(k_j^\top q_j)^2.
\]
Summing over $j=1,\dots,M$ establishes \eqref{eq:app_energy} and $\|P\|_2 \le 1$; invariance of $U^\perp$ and $U$ follows factor-by-factor.

\emph{Part (2).} Let $M \ge 1$ and $x \in U$ with $\|x\|_2 = 1$, and set $a_j := k_j^\top q_j$ and $b_j := k_j^\top x$. Telescoping $q_\ell - q_{\ell-1} = \beta_\ell a_\ell k_\ell$ from $\ell=j+1$ to $M$ gives
\[
  x \;=\; q_j + \sum_{\ell=j+1}^M \beta_\ell a_\ell k_\ell
  \quad\implies\quad
  b \;=\; (I_M + U_K D_\beta)\, a,
\]
where $K \in \R^{M \times d_k}$ has rows $k_j^\top$, $U_K$ is the strictly upper-triangular part of $K K^\top$, and $D_\beta = \mathrm{diag}(\beta_1,\dots,\beta_M)$. Since $(K K^\top)_{jj}=1$ and $\Tr((K K^\top)^2) = \Tr(G^2)$, we have $\|U_K\|_F^2 = \frac{1}{2}(\Tr(G^2) - M) \ge 0$. Combining $\|b\|_2^2 = x^\top G x \ge \lambda_{\min}^+(G) > 0$ with $\|b\|_2 \le (1 + \beta_{\max}\|U_K\|_F)\|a\|_2$ and \eqref{eq:app_energy} yields \eqref{eq:app_rho} (with $\rho=0$ attained for orthonormal keys at $\beta_j \equiv 1$).
\end{proof}

\medskip
\begin{lemma}[Exact Spherical Sub-Gaussianity and $\chi^2$ MGF Dominance]
\label{lem:sphere}
Let $d \ge 1$, $v \sim \Unif(\Sphere^{d-1})$, and fix $u \in \Sphere^{d-1}$. Set $X := \langle u, v \rangle$.
\begin{enumerate}[label=(\arabic*),leftmargin=*,itemsep=2pt]
  \item $\E[e^{\lambda X}] \le \exp(\frac{\lambda^2}{2d})$ for all $\lambda \in \R$, hence $\Prob(X \ge t) \le e^{-d t^2 / 2}$ for all $t \ge 0$.
  \item $\E[e^{t X^2}] \le (1 - \frac{2t}{d})^{-1/2}$ for $0 \le t < d/2$. Thus for $k_0,\dots,k_{N-1} \stackrel{\mathrm{i.i.d.}}{\sim} \Unif(\Sphere^{d_k-1})$, $S_i^2 := \sum_{j \neq i}(k_j^\top k_i)^2$, and $\delta_K \in (0,1)$,
  \begin{equation}
    \Prob\!\left(S_i^2 \ge \frac{2(N-1) + 4\ln(1/\delta_K)}{d_k}\right) \;\le\; \delta_K.
    \label{eq:app_chi2}
  \end{equation}
\end{enumerate}
\end{lemma}
\begin{proof}
All odd moments vanish by symmetry, and for $m \ge 1$ ($X^2 \equiv 1$ for $d=1$ Rademacher; $X^2 \sim \mathrm{Beta}(\frac{1}{2}, \frac{d-1}{2})$ for $d \ge 2$),
\[
  \E[X^{2m}] \;=\; \frac{(2m-1)!!}{d(d+2)\cdots(d+2m-2)} \;\le\; \frac{(2m-1)!!}{d^m}.
\]
Using $(2m-1)!!/(2m)! = 1/(2^m m!)$ gives $\E[e^{\lambda X}] \le e^{\lambda^2/(2d)}$, and Chernoff at $\lambda=dt$ yields Part~(1). Comparing term-by-term with $Z \sim \mathcal{N}(0,1)$ ($\E[Z^{2m}]=(2m-1)!!$) gives $\E[e^{t X^2}] \le \E[e^{(t/d)Z^2}] = (1 - 2t/d)^{-1/2}$. Conditioned on $k_i$, applying Chernoff at $t=d_k/4$ to $S_i^2$ with $u := 2(N-1)+4\ln(1/\delta_K)$ yields
\[
  \Prob\!\left(S_i^2 \ge \frac{u}{d_k} \,\Big|\, k_i\right)
  \;\le\; e^{-u/4} 2^{(N-1)/2}
  \;=\; \exp\!\left(-\frac{1-\ln 2}{2}(N-1) - \ln\frac{1}{\delta_K}\right)
  \;\le\; \delta_K.
\]
Taking expectation over $k_i$ proves \eqref{eq:app_chi2}.
\end{proof}

\medskip
\begin{lemma}[Maximum Density of Symmetric Log-Concave Variables]
\label{lem:logconc}
Let $Z$ have symmetric log-concave density $f(x) = e^{-\phi(x)}$ with even convex $\phi : \R \to (-\infty, +\infty]$, $\phi(0) < \infty$, and $\sigma^2 := \E[Z^2] \in (0, \infty)$. Then
\[
  \sup_{x \in \R} f(x) \;=\; f(0) \;\le\; \frac{1}{\sqrt{2}\,\sigma},
  \qquad\text{and}\qquad
  \Prob(|Z+\mu| \le \tau) \;\le\; \frac{\sqrt{2}\,\tau}{\sigma}
  \quad\text{for all } \mu \in \R,\; \tau > 0.
\]
\end{lemma}
\begin{proof}
Evenness and convexity give $\phi(0) \le \phi(x)$, so $\sup_x f(x) = f(0) > 0$. Rescale $Y := f(0)Z$ with density $\tilde{f}(y) = f(y/f(0))/f(0) = e^{-\tilde{\phi}(y)}$, satisfying $\tilde{f}(0)=1$, $\tilde{\phi}(0)=0$, $\int_0^\infty \tilde{f} = \frac{1}{2}$, and $\E[Y^2] = f(0)^2\sigma^2$. Compare $\tilde{f}$ on $[0,\infty)$ against $g(y) := e^{-2y}$ ($\int_0^\infty g = \frac{1}{2}$). By convexity of $\tilde{\phi}$ with $\tilde{\phi}(0)=0$, the slope $q(y) := \tilde{\phi}(y)/y$ is non-decreasing on $(0,\infty)$; define $y_0 := \inf\{y>0 : q(y) \ge 2\} \in [0,\infty]$.
\begin{itemize}[leftmargin=*,itemsep=2pt,topsep=3pt]
  \item If $y_0 \in \{0,\infty\}$, then $\tilde{f}-g$ has constant sign on $(0,\infty)$, so $\int_0^\infty(\tilde{f}-g)=0$ forces $\tilde{f}=g$ a.e.\ and $f(0)^2\sigma^2 = 2\int_0^\infty y^2 e^{-2y}\,dy = \frac{1}{2}$.
  \item If $0 < y_0 < \infty$, then $(y^2 - y_0^2)(\tilde{f}(y) - g(y)) \le 0$ for all $y \ge 0$; integrating on $[0,\infty)$ and using $\int_0^\infty(\tilde{f}-g)=0$ yields
  \[
    \frac{1}{2} f(0)^2\sigma^2 \;=\; \int_0^\infty y^2 \tilde{f}(y)\,dy \;\le\; \int_0^\infty y^2 e^{-2y}\,dy \;=\; \frac{1}{4},
  \]
  hence $f(0) \le \frac{1}{\sqrt{2}\,\sigma}$.
\end{itemize}
Therefore $\Prob(|Z+\mu|\le\tau) \le 2\tau f(0) \le \frac{\sqrt{2}\,\tau}{\sigma}$.
\end{proof}

\subsection{Proofs of \texorpdfstring{Proposition~\ref{prop:rollback}, Theorem~\ref{thm:delta}, and Proposition~\ref{prop:spherical_delta}}{Proposition 1, Theorem 1, and Proposition 4}}
\label{app:proof_thm1}

\begin{proof}[Proofs of Proposition~\ref{prop:rollback}, Theorem~\ref{thm:delta}, and Proposition~\ref{prop:spherical_delta}]
\textbf{Proposition~\ref{prop:rollback}(a).}
Subtracting \eqref{eq:delta_intro} at $t_*$ for Worlds~A and~B with shared $W^- = W_{t_*-1}$ and $k_*$ yields \eqref{eq:inj}. At every subsequent step $s > t_*$, both worlds share $(k_s, v_s^{\newv}, \alpha_s, \beta_s)$, so $\beta_s v_s^{\newv} k_s^\top$ cancels identically and $\Delta W_s = \alpha_s \Delta W_{s-1}(I_{d_k} - \beta_s k_s k_s^\top)$. Induction from $t_*+1$ to $T$ yields \eqref{eq:contraction}, and right-multiplying by $k_q$ gives \eqref{eq:output_diff}.

\smallskip\noindent\textbf{Proposition~\ref{prop:rollback}(b).}
By Lemma~\ref{lem:energy}(1), $\|P_{\pre}^\top\|_2 \le 1$ and $\|P_\ell\|_2 \le 1$. When $U=\R^{d_k}$, $\|P_1\cdots P_r k_*\|_2 \le \prod_{\ell=1}^r \rho_\ell$, so Cauchy--Schwarz gives $|k_*^\top P_{\pre} P_1\cdots P_r k_*| \le \prod_{\ell=1}^r \rho_\ell$. Combining Lemma~\ref{lem:margin} and \eqref{eq:output_diff}, $U_r(\gamma)$ requires
\[
  2\gamma \;<\; \beta_* \|\Delta v\|_2^2\, \bar{\alpha}_{\pre} \prod_{\ell=1}^r (\bar{\alpha}_\ell \rho_\ell),
\]
so \eqref{eq:det_fail} implies deterministic failure. When $U \subsetneq \R^{d_k}$, pre-cycle keys lie in $U$, and $\bar{\alpha}_{\pre}=\bar{\alpha}_\ell=1$, every factor preserves $U$ and fixes $U^\perp$, yielding $k_*^\top P_{\pre}P_1\cdots P_r k_* = \|k_*^\perp\|_2^2 + (k_*^\parallel)^\top P_{\pre}P_1\cdots P_r k_*^\parallel$, whose second term has magnitude at most $(\prod_{\ell=1}^r \rho_\ell)\|k_*^\parallel\|_2^2$.

\smallskip\noindent\textbf{Theorem~\ref{thm:delta}: Deterministic Frobenius-Norm Drop on Subsequent Writes.}
Let $A_s := \alpha_s(I_{d_k} - \beta_s k_s k_s^\top)$ for each step $s \in \{t_1, \dots, T\}$, and define the backward suffix products $P_{T+1 \to T} := I_{d_k}$ and $P_{s \to T} := A_s P_{s+1 \to T} = \oprod{u=s}{T} A_u$. Applying Lemma~\ref{lem:energy}(1) column-wise to $P_{s+1 \to T}$ and using $\alpha_s \in (0, 1]$ gives, for every step $s \in \{t_1, \dots, T\}$,
\[
  \|P_{s \to T}\|_F^2
  \;\le\; \big\|(I_{d_k} - \beta_s k_s k_s^\top) P_{s+1 \to T}\big\|_F^2
  \;=\; \|P_{s+1 \to T}\|_F^2 - \beta_s(2-\beta_s)\big\|k_s^\top P_{s+1 \to T}\big\|_2^2.
\]
Telescoping from $s = t_1$ to $T$ with $\|P_{T+1 \to T}\|_F^2 = \|I_{d_k}\|_F^2 = d_k$ and $\|P_{t_1 \to T}\|_F^2 \ge 0$, and retaining only the distinct evaluated write steps $t_1, \dots, t_M$, yields
\begin{equation}
  \sum_{j=1}^{M} \beta_{t_j}(2-\beta_{t_j})\big\|k_j^\top P_{t_j+1 \to T}\big\|_2^2
  \;\le\; d_k - \|P_{t_1 \to T}\|_F^2
  \;\le\; d_k.
  \label{eq:app_frob_telescope}
\end{equation}
For each evaluated binding $j \in \mathcal{I}_{\rev}$, World~A of $(\mathcal{S}, \mathcal{S}_B^{(j)})$ is the common baseline stream $\mathcal{S}$, and shared pre-swap state, swap-step $(\alpha_{t_j}, \beta_{t_j}, k_j)$, and post-swap operators give $\Delta W_T^{(j)} = \beta_{t_j}(v_j^{\cur} - v_j^-) k_j^\top P_{t_j+1 \to T}$. By Lemma~\ref{lem:margin}, $\|v_j^{\cur} - v_j^-\|_2 \le 2$, and $\|k_j\|_2 = 1$,
\[
  R_j(\gamma)
  \;\implies\;
  2\gamma \;<\; \beta_{t_j}\|v_j^{\cur} - v_j^-\|_2^2 \big(k_j^\top P_{t_j+1 \to T} k_j\big)
  \;\le\; 4 \beta_{t_j} \big\|k_j^\top P_{t_j+1 \to T}\big\|_2
  \;\implies\;
  \beta_{t_j}\big\|k_j^\top P_{t_j+1 \to T}\big\|_2 \;>\; \frac{\gamma}{2}.
\]
Because $\beta_{t_j} \in [0, 1]$, we have $2 - \beta_{t_j} \ge 1 \ge \beta_{t_j}$, and hence whenever $R_j(\gamma)$ holds,
\[
  \beta_{t_j}(2-\beta_{t_j})\big\|k_j^\top P_{t_j+1 \to T}\big\|_2^2
  \;\ge\; \beta_{t_j}^2 \big\|k_j^\top P_{t_j+1 \to T}\big\|_2^2
  \;>\; \frac{\gamma^2}{4}.
\]
Substituting into \eqref{eq:app_frob_telescope} gives $\frac{\gamma^2}{4}\sum_{j=1}^{M}\ind\{R_j(\gamma)\} < d_k$ whenever at least one write passes (and trivially $0 < 4d_k/\gamma^2$ otherwise), proving \eqref{eq:thm1_frob}.

\smallskip\noindent\textbf{Proposition~\ref{prop:spherical_delta}: Gate and Target Necessary Bounds.}
With the same suffix product $P_{s \to T} := \oprod{u=s}{T}\alpha_u(I_{d_k} - \beta_u k_u k_u^\top)$ (including any intervening or trailing steps in $\{t_1, \dots, T\} \setminus \{t_1, \dots, t_M\}$), the bound from Theorem~\ref{thm:delta} together with $\|P_{t_j+1 \to T}\|_2 \le 1$ constrains each evaluated baseline gate $\beta_{t_j}$:
\begin{equation}
  \begin{aligned}
    R_j(\gamma)
    &\implies 2\gamma < \beta_{t_j}\|v_j^{\cur}-v_j^-\|_2^2\big(k_j^\top P_{t_j+1\to T} k_j\big) \le 4\beta_{t_j} \\
    &\implies \beta_{t_j} > \frac{\gamma}{2}
     \implies \beta_{t_j}(2-\beta_{t_j}) \ge \theta.
  \end{aligned}
  \label{eq:app_gate_lb}
\end{equation}
Similarly, setting $P_r := P_{t_1 \to T}$ and applying Proposition~\ref{prop:rollback}(a) and Lemma~\ref{lem:margin} to $(\mathcal{S}, \mathcal{S}_B^{(0)})$ using $\alpha \le 1$, $\beta_* \le B_*$, $\|\Delta v\|_2 \le 2$, and $\|P_{t_*+1 \to t_1-1}\|_2 \le 1$ gives
\begin{equation}
  U_r(\gamma) \;\implies\; 2\gamma < 4 B_* \|P_r k_*\|_2 \;\implies\; \|P_r k_*\|_2^2 > \frac{\gamma^2}{4 B_*^2}.
  \label{eq:app_target_lb}
\end{equation}

\smallskip\noindent\textbf{Proposition~\ref{prop:spherical_delta}(1): Comparison Process on Deterministic $S$.}
Set $\tilde{\beta}_{t_j} := \max(\beta_{t_j}, \gamma/2)$ for $j \in S$ and $\tilde{\beta}_s := \beta_s$ for all other $s \in \{t_1, \dots, T\}$, and define the backward recursion over all steps $s = T, \dots, t_1$ by $\tilde{q}_{T+1} := k_*$ and $\tilde{q}_s := \alpha_s(I_{d_k} - \tilde{\beta}_s k_s k_s^\top)\tilde{q}_{s+1}$, with $\tilde{P}_r k_* := \tilde{q}_{t_1}$. By \eqref{eq:app_gate_lb}, on $R_S(\gamma) := \bigcap_{j\in S} R_j(\gamma)$ we have $\beta_{t_j} > \gamma/2$ for all $j \in S$, so $\tilde{P}_r k_* = P_r k_*$ identically on $R_S(\gamma)$. Unconditionally, every intervening or non-$S$ factor is non-expansive ($\|\tilde{q}_s\|_2^2 \le \|\tilde{q}_{s+1}\|_2^2$ deterministically), and at each $s = t_j$ with $j \in S$, the vector $\tilde{q}_{t_j+1}$ is $\mathcal{F}_j$-measurable (as $S$ is deterministic and $\mathcal{F}_j$ contains all steps $> t_j$), $\tilde{\beta}_{t_j}(2-\tilde{\beta}_{t_j}) \ge \theta$ pointwise, and $k_j \mid \mathcal{F}_j \sim \Unif(\Sphere^{d_k-1})$, implying
\[
  \E\!\left[\|\tilde{q}_{t_j}\|_2^2 \,\big|\, \mathcal{F}_j\right]
  \;\le\; \left(1 - \frac{\theta}{d_k}\right) \|\tilde{q}_{t_j+1}\|_2^2.
\]
Iterating backward from $T$ to $t_1$ yields $\E[\|\tilde{P}_r k_*\|_2^2] \le e^{-\theta|S|/d_k}$. Combining with \eqref{eq:app_target_lb} and Markov's inequality on $\|\tilde{P}_r k_*\|_2^2$ establishes \eqref{eq:thm1_c1}.

\smallskip\noindent\textbf{Proposition~\ref{prop:spherical_delta}(2): Backward Small-Projection Martingale ($d_k \ge 3$).}
Define the backward sequence over all steps $s = T, \dots, t_1$ by $q_{T+1} := k_*$ and $q_s := \alpha_s(I_{d_k} - \beta_s k_s k_s^\top) q_{s+1}$, so $q_{t_j+1}$ is $\mathcal{F}_j$-measurable (with $\mathcal{F}_0 := \sigma(k_*, \{k_s, \alpha_s, \beta_s\}_{s \ge t_1})$) and every non-evaluated step $s \notin \{t_1, \dots, t_M\}$ satisfies $\|q_s\|_2 \le \|q_{s+1}\|_2$ deterministically. Let $u_j := q_{t_j+1} / \|q_{t_j+1}\|_2$ if $q_{t_j+1} \neq 0$ (and $u_j := e_1$ otherwise), and set the small-projection indicator
\[
  I_j \;:=\; \ind\!\left\{|k_j^\top u_j| < \frac{p}{8\sqrt{d_k}}\right\}.
\]
Because $k_j \mid \mathcal{F}_j \sim \Unif(\Sphere^{d_k-1})$ with $d_k \ge 3$, the coordinate $k_j^\top u_j$ has a symmetric log-concave density with variance $1/d_k$. Lemma~\ref{lem:logconc} gives
\[
  \E[I_j \mid \mathcal{F}_j] \;\le\; 2 \cdot \frac{p}{8\sqrt{d_k}} \cdot \sqrt{\frac{d_k}{2}} \;=\; \frac{\sqrt{2}}{8}\,p \;<\; \frac{p}{4}.
\]
Setting $\lambda = \ln 2$, we obtain $\E[e^{\lambda I_j} \mid \mathcal{F}_j] = 1 + \E[I_j \mid \mathcal{F}_j] \le 1 + \frac{p}{4} \le e^{p/4}$. Iterating via the tower property over $j=1,\dots,M$ yields $\E[e^{\lambda\sum_{j=1}^M I_j}] \le e^{pM/4}$, so Markov's inequality gives
\[
  \Prob\!\left(\sum_{j=1}^M I_j \ge \frac{pM}{2}\right) \;\le\; \exp\!\left(-\Big(\frac{\ln 2}{2} - \frac{1}{4}\Big) pM\right).
\]
Now consider the intersection of $\mathcal{G}_{\mathrm{proj}} := \{\sum_{j=1}^M I_j < pM/2\}$ with $E_{\ge p}(\gamma)$. By \eqref{eq:app_gate_lb}, at least $pM$ indices satisfy $\beta_{t_j}(2-\beta_{t_j}) \ge \theta$, so at least $pM/2$ indices satisfy both $\beta_{t_j}(2-\beta_{t_j}) \ge \theta$ and $|k_j^\top u_j| \ge \frac{p}{8\sqrt{d_k}}$. Multiplying the per-step contractions (with intervening steps contributing factors $\le 1$) yields
\[
  \|P_r k_*\|_2^2 \;=\; \|q_{t_1}\|_2^2
  \;\le\; \left(1 - \frac{\theta p^2}{64\,d_k}\right)^{pM/2}
  \;\le\; \exp\!\left(-\frac{\theta p^3 M}{128\,d_k}\right).
\]
Whenever $M \ge \frac{128\,d_k}{\theta p^3}\ln_+(4B_*^2/\gamma^2)$, this forces $\|P_r k_*\|_2^2 \le \frac{\gamma^2}{4B_*^2}$, contradicting \eqref{eq:app_target_lb}. Hence $E_{\ge p}(\gamma) \cap \mathcal{G}_{\mathrm{proj}} = \emptyset$, proving \eqref{eq:thm1_c2}.
\end{proof}

\begin{remark}[Relationship Between Theorem~\ref{thm:delta} and the Untouched-Target Bounds]
Theorem~\ref{thm:delta} establishes the linear $O(d_k)$ capacity order at fixed $\gamma > 0$ directly from the coupled write budget \eqref{eq:thm1_frob} for arbitrary unit keys, without testing $U_r(\gamma)$. Propositions~\ref{prop:rollback}, \ref{prop:spherical_delta}, and~\ref{prop:zero_margin} characterize the retention regimes inside that single-pass budget: (i) exponential-in-$r$ erasure of untouched facts (including under exact rollback) near $N \approx d_k \ll 4d_k/\gamma^2$ while edited writes pass; (ii) sharper $\widetilde{O}(d_k/\gamma)$ margin scaling on prescribed subsets for spherical keys via contraction of $\|P_r k_*\|_2^2$ at rate $\theta/d_k \asymp \gamma/d_k$; and (iii) untouched-fact collapse at strict zero margin ($\gamma=0$, $r \ge 1$), where $4d_k/\gamma^2$ diverges.
\end{remark}

\subsection{Non-Expansive Pre-Factor Extension to KDA and EDA (\texorpdfstring{Corollary~\ref{cor:eda_kda}}{Corollary 2})}
\label{app:proof_cor2}

\begin{corollary}[Non-Expansive Pre-Factor Extension to KDA and EDA]
\label{cor:eda_kda}
Consider the generalized coupled-write recurrence
\begin{equation}
  W_t \;=\; W_{t-1}\, Q_t \big(I_{d_k} - \beta_t k_t k_t^\top\big) + \beta_t v_t^{\newv} k_t^\top,
  \label{eq:app_gen_qt}
\end{equation}
where every pre-factor $Q_t \in \R^{d_k \times d_k}$ satisfies $\|Q_t\|_2 \le 1$ (potentially non-symmetric), $\beta_t \in [0, 1]$, and $\beta_* \le B_*$. Special cases include:
\begin{itemize}[leftmargin=*,itemsep=1pt,topsep=2pt]
  \item Gated-DeltaNet: $Q_t = \alpha_t I_{d_k}$;
  \item Kimi Delta Attention \citep[KDA;][]{kda2025}: $Q_t = D_t = \mathrm{Diag}(\alpha_t)$ with $\alpha_{t,i} \in (0, 1]$;
  \item Erase-then-Delta Attention \citep[EDA;][]{eda2026}: $Q_t = D_t(I_{d_k} - \eta_t e_t e_t^\top)$ with $\|e_t\|_2 = 1$ and $\eta_t \in [0, 2]$.
\end{itemize}
Under Common World~A Coupling, suppose each pair $(\mathcal{S}, \mathcal{S}_B^{(i)})$ shares pre-intervention state, swap-step $(k_{t_i}, Q_{t_i}, \beta_{t_i})$, and all post-swap $(k_s, Q_s, \beta_s, v_s^{\newv})$. Then:
\begin{enumerate}[label=(\arabic*),leftmargin=*,itemsep=2pt]
  \item For arbitrary unit keys $k_1, \dots, k_M \in \Sphere^{d_k-1}$ and without testing $U_r(\gamma)$, the deterministic subsequent-write bound \eqref{eq:thm1_frob} of Theorem~\ref{thm:delta} holds verbatim for every $r \ge 0$.
  \item Defining the expanded backward filtration over all post-$t_j$ steps (including any intervening steps),
  \[
    \mathcal{F}_j \;:=\; \sigma\!\big(k_*,\, \{k_s, Q_s, \beta_s\}_{s > t_j}\big),
  \]
  if $k_j \mid \mathcal{F}_j \sim \Unif(\Sphere^{d_k-1})$ for all $j \in \{1,\dots,M\}$ (note $Q_{t_j}$ at step $t_j$ may depend arbitrarily on $k_j$), then both spherical bounds \eqref{eq:thm1_c1} and \eqref{eq:thm1_c2} of Proposition~\ref{prop:spherical_delta} hold verbatim with identical constants for every $r \ge 0$.
\end{enumerate}
\end{corollary}

\begin{proof}
\textbf{Step 1: Suffix Contraction and Deterministic Frobenius Bound (Part~(1)).}
At any swap step $t_i$, shared $(W_{t_i-1}, Q_{t_i}, \beta_{t_i}, k_{t_i})$ leaves $\Delta W_{t_i} = \beta_{t_i}(v_i^{\cur} - v_i^-) k_i^\top$, and each post-swap step $s > t_i$ right-multiplies $\Delta W$ by $A_s := Q_s(I_{d_k} - \beta_s k_s k_s^\top)$. Because $\|Q_s\|_2 \le 1$, we have $\|Q_s X\|_F^2 \le \|X\|_F^2$ for every matrix $X \in \R^{d_k \times d_k}$ as well as $\|P_{a \to b}\|_2 \le 1$ for every suffix product $P_{a \to b} := \oprod{s=a}{b} A_s$. Hence the column-wise Frobenius drop
\[
  \|P_{s \to T}\|_F^2
  \;\le\; \big\|(I_{d_k} - \beta_s k_s k_s^\top) P_{s+1 \to T}\big\|_F^2
  \;=\; \|P_{s+1 \to T}\|_F^2 - \beta_s(2-\beta_s)\big\|k_s^\top P_{s+1 \to T}\big\|_2^2
\]
holds identically, reproducing \eqref{eq:thm1_frob} for arbitrary unit keys. Sub-multiplicativity $\|P_{a \to b}\|_2 \le 1$ likewise leaves \eqref{eq:app_gate_lb} and \eqref{eq:app_target_lb} unchanged.

\smallskip\noindent\textbf{Step 2: Backward Recursion and Martingale (Part~(2)).}
Define the backward sequence over all steps $s = T, \dots, t_1$ by $q_{T+1} := k_*$ and $q_s := Q_s(I_{d_k} - \beta_s k_s k_s^\top) q_{s+1}$. Each $q_{t_j+1}$ is $\mathcal{F}_j$-measurable (depending only on $k_*$ and steps $s > t_j$, including any intervening operators), every non-evaluated step satisfies $\|q_s\|_2 \le \|q_{s+1}\|_2$, and $\|Q_{t_j}\|_2 \le 1$ pointwise yields
\[
  \|q_{t_j}\|_2^2 \;\le\; \big\|(I_{d_k} - \beta_{t_j} k_j k_j^\top) q_{t_j+1}\big\|_2^2 \;=\; \|q_{t_j+1}\|_2^2 - \beta_{t_j}(2-\beta_{t_j})(k_j^\top q_{t_j+1})^2.
\]
Clamping only $\beta_{t_j}$ to $\tilde{\beta}_{t_j} := \max(\beta_{t_j}, \gamma/2)$ for $j \in S$ while keeping the realized $Q_s$ reproduces \eqref{eq:thm1_c1}. Applying the backward small-projection martingale directly to $u_j = q_{t_j+1}/\|q_{t_j+1}\|_2$ reproduces \eqref{eq:thm1_c2} with identical constants.
\end{proof}

\begin{remark}[Why Gated DeltaNet-2 Falls Outside Corollary~\ref{cor:eda_kda}]
General Gated DeltaNet-2 \citep{gdn2_2026},
\[
  W_t \;=\; W_{t-1}\, D_t\big(I_{d_k} - (b_t \odot k_t)k_t^\top\big) + (w_t \odot v_t^{\newv}) k_t^\top,
\]
falls outside Corollary~\ref{cor:eda_kda} for two distinct reasons: (1) its independent write gate $w_t$ can supply write signal without opening erase gate $b_t$; and (2) the asymmetric erase factor $I_{d_k} - (b_t \odot k_t) k_t^\top$ is not even guaranteed non-expansive on $b_t \in (0, 1)^{d_k}$. For example, taking $k = (1,1)^\top/\sqrt{2}$ and $b = (0.9, 0.1)^\top$ gives
\[
  \big(I_2 - (b \odot k)k^\top\big) \begin{pmatrix} 0 \\ 1 \end{pmatrix}
  \;=\;
  \begin{pmatrix} -0.45 \\ 0.95 \end{pmatrix},
  \qquad
  \left\|\begin{pmatrix} -0.45 \\ 0.95 \end{pmatrix}\right\|_2 \;\approx\; 1.051 \;>\; 1.
\]
\end{remark}

\subsection{Zero-Margin Diagnostic Upper Bound (\texorpdfstring{Proposition~\ref{prop:zero_margin}}{Proposition 5})}
\label{app:proof_zm}

\begin{proposition}[Zero-Margin $\gamma = 0$ Diagnostic Upper Bound Under Conditionally Haar Round-$r$ Values]
\label{prop:zero_margin}
Consider pure Delta ($\alpha_t \equiv 1$) at $\gamma = 0$ ($r \ge 1, d_v \ge 3$) under Proposition~\ref{prop:rollback}(a), with:
\begin{itemize}[leftmargin=*,itemsep=1pt,topsep=2pt]
  \item shared $\beta_* \le B_*$ at step $t_*$, and round-$r$ gates $\beta_j^{(r)} \in [\beta_{\min}, 2-\beta_{\min}]$ ($\beta_{\min} \in (0,1]$) on all $M = N - 1$ revised bindings;
  \item $\mathcal{H}_{r-1}$ denoting the $\sigma$-algebra generated by all keys $K$, prefix key order, target values $(v_0^{\cur}, v_0^-)$, pre-round-$r$ states $(W_{r-1}^{(\mathcal{S})}, W_{r-1}^{(0,B)})$, and all gates up to and including round $r$ ($\{\beta_j^{(r)}\}_{j=1}^M$);
  \item conditional Haar round-$r$ values: $(v_1^{(r)}, \dots, v_M^{(r)}) \mid \mathcal{H}_{r-1} \sim \Unif(\Sphere^{d_v-1})^{\otimes M}$.
\end{itemize}
Then:
\begin{enumerate}[label=(\arabic*),leftmargin=*,itemsep=3pt]
  \item Whenever $\|P_r k_*\|_2 < 1$,
  \begin{equation}
    \Prob\!\left(U_r(0) \,\Big|\, \mathcal{H}_{r-1}\right)
    \;\le\;
    \min\!\left\{1,\; \sqrt{\frac{2-\beta_{\min}}{2\beta_{\min}}}\cdot\frac{B_* \|\Delta v\|_2 \sqrt{d_v}\,|k_*^\top P_{\pre}P_1\cdots P_r k_*|}{\sqrt{1 - \|P_r k_*\|_2^2}}\right\}.
    \label{eq:app_zm_cond}
  \end{equation}
  (When $\|P_r k_*\|_2 = 1$, the bound is trivially $1$; when $U=\R^{d_k}$ and identical cycles have $\rho < 1$, the RHS decays as $O(\sqrt{d_v}\,\rho^r) \to 0$ as $r \to \infty$.)
  \item Assume additionally that $k_j \mid \sigma(\mathcal{F}_j, v_0^{\cur}, v_0^-) \sim \Unif(\Sphere^{d_k-1})$ for all $j \in \{1,\dots,N-1\}$. Set $\tilde{\beta} := \beta_{\min}(2-\beta_{\min})$ and $A := \sqrt{\frac{2-\beta_{\min}}{\beta_{\min}}}\, B_* \|\Delta v\|_2 \sqrt{d_v}$. Then for every fixed $r \ge 1$,
  \begin{equation}
    \Prob\!\left(U_r(0) \,\Big|\, v_0^{\cur}, v_0^-\right)
    \;\le\;
    2 e^{-\tilde{\beta}(N-1)/d_k} + A\, e^{-\tilde{\beta}(N-1)/(2 d_k)},
    \label{eq:app_zm_uncond}
  \end{equation}
  hence $\Prob(U_r(0) \mid v_0^{\cur}, v_0^-) \le \delta$ whenever $N \ge 1 + \frac{2 d_k}{\tilde{\beta}}\ln_+\!\big(\frac{A+2}{\delta}\big)$.
\end{enumerate}
\end{proposition}

\begin{proof}
\textbf{Part (1): Conditional Anti-Concentration.}
Write $y^{(A)} = z_r + \delta_r$ and $y^{(B)} = z_r - \delta_r$ with midpoint readout $z_r := \frac{1}{2}(y^{(A)} + y^{(B)})$ and half-difference $\delta_r := \frac{1}{2}(y^{(A)} - y^{(B)}) = \frac{1}{2}\beta_* \gamma_{\eff} \Delta v$, where $\gamma_{\eff} := k_*^\top P_{\pre}P_1\cdots P_r k_*$. By Lemma~\ref{lem:margin}, $U_r(0)$ requires $\gamma_{\eff} > 0$. Setting $u := \Delta v / \|\Delta v\|_2$, simultaneous $\langle \Delta v, z_r+\delta_r\rangle > 0$ and $\langle \Delta v, z_r-\delta_r\rangle < 0$ requires
\[
  |\langle u, z_r \rangle| \;<\; \langle u, \delta_r \rangle \;=\; \frac{1}{2}\beta_* \|\Delta v\|_2 \gamma_{\eff} \;\le\; \frac{1}{2} B_* \|\Delta v\|_2 \gamma_{\eff} \;=:\; \tau.
\]
Unrolling round $r$ with $\alpha \equiv 1$ gives
\[
  z_r \;=\; W_{r-1}^{\mathrm{avg}} P_r k_* + \sum_{j=1}^{M} \beta_j^{(r)}\big(k_j^\top P_{j+1\to M}^{(r)} k_*\big) v_j^{(r)},
  \qquad
  W_{r-1}^{\mathrm{avg}} := \tfrac{1}{2}\big(W_{r-1}^{(\mathcal{S})} + W_{r-1}^{(0,B)}\big).
\]
Conditioned on $\mathcal{H}_{r-1}$, both $\mu := \langle u, W_{r-1}^{\mathrm{avg}} P_r k_* \rangle$ and $c_j := \beta_j^{(r)}(k_j^\top P_{j+1\to M}^{(r)} k_*)$ are fixed, while $X_j := \langle u, v_j^{(r)} \rangle$ are i.i.d.\ Haar coordinates on $\Sphere^{d_v-1}$ ($d_v \ge 3$), each having symmetric log-concave density $\propto (1-x^2)^{(d_v-3)/2}\ind_{|x|\le 1}$ with variance $1/d_v$. Set $Z_{\mathrm{last}} := \sum_{j=1}^M c_j X_j$. By Lemma~\ref{lem:energy}(1) and monotonicity of $\beta \mapsto \frac{\beta}{2-\beta}$ on $[\beta_{\min}, 2)$,
\begin{align*}
  \sigma_{\mathrm{last}}^2 \;:=\; \mathrm{Var}(Z_{\mathrm{last}} \mid \mathcal{H}_{r-1})
  &= \frac{1}{d_v}\sum_{j=1}^{M}\frac{\beta_j^{(r)}}{2-\beta_j^{(r)}}\cdot\beta_j^{(r)}(2-\beta_j^{(r)})\big(k_j^\top P_{j+1\to M}^{(r)} k_*\big)^2 \\
  &\ge \frac{\beta_{\min}}{(2-\beta_{\min})d_v}\big(1 - \|P_r k_*\|_2^2\big).
\end{align*}
Whenever $\|P_r k_*\|_2 < 1$, we have $\sigma_{\mathrm{last}}^2 > 0$, so $J_+ := \{j : c_j \neq 0\}$ is non-empty. Omitting zero-$c_j$ terms and applying closure of log-concave densities under convolution \citep{prekopa1973logarithmic,saumard2014log}, $Z_{\mathrm{last}} \mid \mathcal{H}_{r-1}$ has a symmetric log-concave density with variance $\sigma_{\mathrm{last}}^2 > 0$. Applying Lemma~\ref{lem:logconc} to $\Prob(|Z_{\mathrm{last}} + \mu| < \tau \mid \mathcal{H}_{r-1})$ yields \eqref{eq:app_zm_cond}.

\smallskip\noindent\textbf{Part (2): Integrating Over Keys.}
Backward induction with $\beta_j^{(r)}(2-\beta_j^{(r)}) \ge \tilde{\beta}$ pointwise and $k_j \mid \sigma(\mathcal{F}_j, v_0^{\cur}, v_0^-) \sim \Unif(\Sphere^{d_k-1})$ gives
\[
  \E\!\left[\|P_r k_*\|_2^2 \,\big|\, v_0^{\cur}, v_0^-\right] \;\le\; \left(1 - \frac{\tilde{\beta}}{d_k}\right)^{N-1} \;\le\; e^{-\tilde{\beta}(N-1)/d_k}.
\]
Splitting on $\mathcal{E}_{\mathrm{bad}} := \{\|P_r k_*\|_2^2 > \frac{1}{2}\}$, Markov's inequality bounds $\Prob(\mathcal{E}_{\mathrm{bad}} \mid v_0^{\cur}, v_0^-) \le 2 e^{-\tilde{\beta}(N-1)/d_k}$. On $\mathcal{E}_{\mathrm{bad}}^c$, we have $\sqrt{1-\|P_r k_*\|_2^2} \ge 1/\sqrt{2}$ and $|k_*^\top P_{\pre}P_1\cdots P_r k_*| \le \|P_r k_*\|_2$; taking expectation of \eqref{eq:app_zm_cond} and applying Jensen's inequality proves \eqref{eq:app_zm_uncond}. Finally, since $e^{-2x} \le e^{-x}$ for $x \ge 0$, we have $2e^{-2x} + Ae^{-x} \le (A+2)e^{-x} \le \delta$ whenever $N \ge 1 + \frac{2d_k}{\tilde{\beta}}\ln_+((A+2)/\delta)$.
\end{proof}

\subsection{Proofs of \texorpdfstring{Theorem~\ref{thm:sd}, Corollary~\ref{cor:sep}, Propositions~\ref{prop:additive_boundary}--\ref{prop:self_read}, and Theorem~\ref{thm:bound}}{Theorem 2, Corollary 1, Propositions 2-3, and Theorem 3}}
\label{app:proof_rest}

\begin{proof}[Proof of Theorem~\ref{thm:sd}]
\textbf{Part (a).}
Immediate telescoping induction on $L$: insertion adds $v_i^{(0)} k_i^\top$, and each subsequent update adds $(v_i^{\newv}-v_i^{\old})k_i^\top$, canceling $v_i^{\old} k_i^\top$ identically.

\smallskip\noindent\textbf{Part (b).}
By Part~(a), for $v \in \{v_i^{\cur}, v_i^-\}$ the readout is $y_i = v + \xi_i$ with $\xi_i := \sum_{j \neq i}(k_j^\top k_i) v_j^{\cur}$. Define the three bad events:
\begin{itemize}[leftmargin=*,itemsep=2pt,topsep=3pt]
  \item $\mathcal{E}_K := \big\{S_i^2 := \sum_{j \neq i}(k_j^\top k_i)^2 \ge \frac{2(N-1)+4\ln(4/\delta_0)}{d_k}\big\}$, with $\Prob(\mathcal{E}_K) \le \delta_0/4$ by Lemma~\ref{lem:sphere}(2);
  \item $\mathcal{E}_{\mathrm{sep}} := \big\{\max_{v \in \{v_i^{\cur}, v_i^-\}}\max_{c \in \mathcal{C}_i \setminus \{v\}} \langle v, c \rangle > \frac{1}{2}\big\}$, which satisfies $\Prob(\mathcal{E}_{\mathrm{sep}}) = 0$ under (i) and $\le (2C-3)e^{-d_v/8} \le 2C e^{-d_v/8} \le \delta_0/4$ under (ii) via Lemma~\ref{lem:sphere}(1);
  \item $\mathcal{E}_V := \big\{\exists v \in \{v_i^{\cur}, v_i^-\},\, c \in \mathcal{C}_i \setminus \{v\} : \langle v-c, v+\xi_i \rangle \le \gamma\big\}$.
\end{itemize}
Condition on $\mathcal{Z}_i := (K, \mathcal{C}_i, v_i^{\cur}, v_i^-) \in \mathcal{E}_K^c \cap \mathcal{E}_{\mathrm{sep}}^c$, and take any pair $(v, c)$ with $w := v - c$ and $s := \frac{1}{2}\|w\|_2^2 = 1 - \langle v, c \rangle \ge \frac{1}{2} > \gamma$. If $S_i^2 = 0$, then $\xi_i = 0$ and $\langle w, v + \xi_i\rangle = s \ge \frac{1}{2} > \gamma$ deterministically. If $S_i^2 > 0$, joint independence of $\{v_j^{\cur}\}_{j \neq i}$ from $\mathcal{Z}_i$ and Lemma~\ref{lem:sphere}(1) give $\E[e^{\lambda\langle w, \xi_i\rangle} \mid \mathcal{Z}_i] \le \exp(\frac{\lambda^2\|w\|_2^2 S_i^2}{2 d_v})$, so Chernoff yields
\[
  \Prob\!\left(\langle w, v+\xi_i\rangle \le \gamma \,\big|\, \mathcal{Z}_i\right)
  \;\le\; \exp\!\left(-\frac{(s-\gamma)^2\, d_v}{4 s S_i^2}\right).
\]
Since $s \mapsto \frac{(s-\gamma)^2}{4s}$ is strictly increasing on $(\gamma, \infty)$, evaluating at $s \ge \frac{1}{2}$ and union-bounding over all $2(C-1)$ pairs $(v, c)$ gives
\[
  \Prob(\mathcal{E}_V \mid \mathcal{Z}_i)
  \;\le\; 2(C-1)\exp\!\left(-\frac{(\frac{1}{2}-\gamma)^2\, d_k d_v}{2\big(2(N-1)+4\ln(4/\delta_0)\big)}\right)
  \;\le\; \frac{\delta_0}{2}
\]
whenever \eqref{eq:sd_single} holds. Taking expectation yields $\Prob(\mathcal{E}_V \cap \mathcal{E}_K^c \cap \mathcal{E}_{\mathrm{sep}}^c) \le \delta_0/2$, hence total failure probability is at most $\delta_0$.

\smallskip\noindent\textbf{Part (c).}
\emph{(1)} Under \eqref{eq:sd_frac}, Part~(b) gives $\Prob(U_r(\gamma)^c) \le \delta/2$ and $\Prob(R_j(\gamma)^c) \le \frac{(1-p)\delta}{2}$ for every $j \in \mathcal{I}_{\rev}$. For $F := \frac{1}{M}\sum_{j \in \mathcal{I}_{\rev}} \ind\{R_j(\gamma)^c\}$, linearity gives $\E[F] \le \frac{(1-p)\delta}{2}$ and Markov gives $\Prob(F > 1-p) \le \frac{\E[F]}{1-p} \le \delta/2$; union-bounding with $U_r(\gamma)^c$ proves $\Prob(E_{\ge p}(\gamma)^c) \le \delta$.

\emph{(2)} Whenever \eqref{eq:sd_all} gives $N \ge 1$, its RHS is strictly $< d_k d_v$ (as $\frac{1}{16\ln 4} < 1$), so $|S|+1 \le N \le d_k d_v$ holds automatically. Applying Part~(b) at $\delta_0 = \delta/(|S|+1)$ and union-bounding over $\{0\} \cup S$ proves $\Prob(E_S(\gamma)) \ge 1-\delta$.
\end{proof}

\medskip
\begin{proof}[Proof of Corollary~\ref{cor:sep}]
For the upper bound, Theorem~\ref{thm:delta} already yields the deterministic ceiling $N - 1 = M < 4 d_k / (p \gamma^2) = O(d_k)$ for arbitrary unit keys without testing $U_r(\gamma)$ (and Proposition~\ref{prop:spherical_delta} sharpens the margin dependence to $\widetilde{O}(d_k/\gamma)$ on spherical keys when retaining $U_r(\gamma)$). For the lower bound, Theorem~\ref{thm:sd}(c)(1) covers $E_{\ge p}(\gamma)$ ($p < 1$) and Theorem~\ref{thm:sd}(c)(2) covers $E_{\mathcal{I}_{\rev}}(\gamma)$ ($p = 1$). Because $C, \gamma, \delta, p, B_*$ are fixed and $d_v = \Theta(d_k^\kappa)$ ($\kappa > 0$), the leading $d_k d_v$ term dominates the subtracted logarithmic terms in \eqref{eq:sd_frac}--\eqref{eq:sd_all} for sufficiently large $d_k$, yielding $N_{\mathrm{ED}}^* = \Omega(d_k^{1+\kappa})$ (resp.\ $\Omega(d_k^{1+\kappa}/\log d_k)$) against $N_{\mathrm{Delta}}^* = O(d_k)$.
\end{proof}

\medskip
\begin{proof}[Proof of Proposition~\ref{prop:additive_boundary}]
\textbf{Part (a).}
Under equal-weight additive updates $W_t = W_{t-1} + v_t^{\newv} k_t^\top$ from $W_0 = 0$ with $r_0 = 0$ revisions on key~$0$ and $r_j = r$ on each $j \in \mathcal{I}_{\rev}$, the readout at key~$i$ decomposes as $y_i = W_T k_i = v_i^{\cur} + \xi_i$, where
\[
  \xi_i \;=\; \sum_{\ell=0}^{r_i - 1} v_i^{(\ell)} + \sum_{j \neq i} (k_j^\top k_i) \sum_{\ell=0}^{r_j} v_j^{(\ell)}.
\]
Conditioned on $(K, \mathcal{C}_i, v_i^{\cur}, v_i^-)$, all historical values $\{v_i^{(\ell)}\}_{\ell < r_i}$ and all other-key values $\{v_j^{(\ell)}\}_{j \neq i, \ell \le r_j}$ are mutually independent $\Unif(\Sphere^{d_v-1})$ vectors. By Lemma~\ref{lem:sphere}(1), for any $u = v - c$ ($v \in \{v_i^{\cur}, v_i^-\}$, $c \in \mathcal{C}_i \setminus \{v\}$), the inner product $\langle u, \xi_i \rangle$ is sub-Gaussian with variance proxy
\[
  \sigma_i^2(u) \;=\; \frac{\|u\|_2^2}{d_v}\left[r_i + \sum_{j \neq i}(r_j + 1)(k_j^\top k_i)^2\right].
\]
On the high-probability key event \eqref{eq:app_chi2} of Lemma~\ref{lem:sphere}(2), the bracketed factor is $O(r + (r+1)N/d_k)$. Repeating the Chernoff, union-bound, and Markov argument of Theorem~\ref{thm:sd}(b)--(c) at fixed $r \ge 1$ and $\gamma \in [0, 1/2)$ (with $d_v$ sufficiently large relative to $r\log C / (\frac{1}{2}-\gamma)^2$) gives $\Prob(E_{\ge p}(\gamma)) \ge 1 - \delta$ up to $N = \Omega_r(d_k d_v / \log C)$, with the load factor shrinking as $(r+1)^{-1}$ as $r$ grows.

\smallskip\noindent\textbf{Part (b).}
Fix any revised key $j \in \mathcal{I}_{\rev}$ and let $s := v_j^{(r-1)}$ denote its immediate superseded value, placed identically into the shared candidate set $\mathcal{C}_j$ of Worlds~A and~B in place of one fresh distractor. Under equal-weight additive updates,
\[
  y_j^{(A)} \;=\; v_A + s + \tilde{\xi}_j,
  \qquad
  y_j^{(B)} \;=\; v_B + s + \tilde{\xi}_j,
\]
where $v_A := v_j^{\cur}$, $v_B := v_j^-$, and $\tilde{\xi}_j := \xi_j - s$ is independent of $(v_A, v_B, s)$. Because $v_A, v_B, s \in \Sphere^{d_v-1}$ are unit vectors, $\langle v_A - s, v_A + s \rangle = \|v_A\|_2^2 - \|s\|_2^2 = 0$ and likewise $\langle v_B - s, v_B + s \rangle = 0$. Therefore, beating $s$ with margin $> \gamma \ge 0$ in both worlds requires
\[
  \langle v_A - s, \tilde{\xi}_j \rangle > \gamma \ge 0
  \qquad\text{and}\qquad
  \langle v_B - s, \tilde{\xi}_j \rangle > \gamma \ge 0,
\]
which holds only if $s^\top \tilde{\xi}_j < \min(v_A^\top \tilde{\xi}_j, v_B^\top \tilde{\xi}_j)$. Under independent spherical Distinct writes and independent alternative $v_B$, the triple $(s, v_A, v_B)$ is i.i.d.\ $\Unif(\Sphere^{d_v-1})$ independent of $\tilde{\xi}_j$, so $(s^\top \tilde{\xi}_j, v_A^\top \tilde{\xi}_j, v_B^\top \tilde{\xi}_j)$ is exchangeable given $\tilde{\xi}_j$ (and strictly continuous when $\tilde{\xi}_j \neq 0$; if $\tilde{\xi}_j = 0$, the strict margin fails identically). Thus $\Prob(R_j(\gamma)) \le 1/3$ for every $j \in \mathcal{I}_{\rev}$. Setting $S_{\mathrm{pass}} := \frac{1}{M}\sum_{j \in \mathcal{I}_{\rev}} \ind\{R_j(\gamma)\}$, linearity gives $\E[S_{\mathrm{pass}}] \le 1/3$, and Markov yields $\Prob(E_{\ge p}(\gamma)) \le \Prob(S_{\mathrm{pass}} \ge p) \le \frac{1}{3p}$ (in particular, $\le 5/12 < 1/2$ at $p = 0.80$).
\end{proof}

\medskip
\begin{proof}[Proofs of Proposition~\ref{prop:self_read} and Theorem~\ref{thm:bound}]
\textbf{Proposition~\ref{prop:self_read}.}
Part~(a) follows directly by expanding the outer product. Part~(b) follows by induction over $t \in \{t_*+1, \dots, T\}$: steps in $\mathcal{T}_{\exact}$ leave $\Delta W$ unchanged, while steps in $\mathcal{T}_{\mathrm{delta}}$ right-multiply by $\alpha_t(I_{d_k} - \beta_t k_t k_t^\top)$, yielding \eqref{eq:partial}; the deterministic and random consequences follow from Proposition~\ref{prop:rollback}(b), Theorem~\ref{thm:delta}, and Proposition~\ref{prop:spherical_delta}.

\smallskip\noindent\textbf{Theorem~\ref{thm:bound}.}
For $r=0$, $W_0^{\drift} = W_0^{\exact}$. For $r \ge 1$, per-binding telescoping gives
\[
  v_j^{(0)}(k_j^{(0)})^\top + \sum_{\ell=1}^r \big(v_j^{(\ell)} - v_j^{(\ell-1)}\big)(k_j^{(\ell)})^\top - v_j^{(r)}(k_j^{(r)})^\top
  \;=\;
  \sum_{\ell=0}^{r-1} v_j^{(\ell)}\big(k_j^{(\ell)} - k_j^{(\ell+1)}\big)^\top.
\]
By zero-mean mutual independence of $\{v_j^{(\ell)}\}$ (independent of keys), cross-terms vanish and
\[
  \E\!\left[\|W_r^{\drift}-W_r^{\exact}\|_F^2\right]
  \;=\;
  \sum_{j=1}^M \sum_{\ell=0}^{r-1} \E\!\left[\|k_j^{(\ell)} - k_j^{(\ell+1)}\|_2^2\right].
\]
For $c=1$, every difference is $0$. For $c \in [0,1)$, $\ell=0$ gives $\|k_j - k_j^{(1)}\|_2^2 = 2(1-c)$ and each $\ell \ge 1$ gives $(1-c^2)\E[\|u_j^{(\ell)} - u_j^{(\ell+1)}\|_2^2] = 2(1-c^2)$; summing establishes \eqref{eq:drift}. Finally, under $\Cov(v_j^{(\ell)}) = \frac{1}{d_v}I_{d_v}$ and fixed (or jointly independent) unit $w$, we have $\E[\langle w, v_j^{(\ell)}\rangle^2 \mid w] = 1/d_v$, and independence of $k_0 \sim \Unif(\Sphere^{d_k-1})$ gives
\[
  \E\!\left[\big((k_j^{(\ell)}-k_j^{(\ell+1)})^\top k_0\big)^2\right]
  \;=\;
  \frac{\E[\|k_j^{(\ell)}-k_j^{(\ell+1)}\|_2^2]}{d_k},
\]
establishing \eqref{eq:drift_var}.
\end{proof}

%% file: appendix/B_tables.tex
\newpage
\section{Experimental Protocols and Extended Results}
\label{app:tables}

This appendix provides complete experimental protocols, numerical verification audits, and extended tables organized by paper section:
\begin{itemize}[leftmargin=*,itemsep=2pt,topsep=4pt]
  \item \textbf{Appendix~\ref{app:protocols}} covers controlled counterfactual audits, scaling sweeps, history controls, and trained models (Section~\ref{sec:controlled}).
  \item \textbf{Appendix~\ref{app:gdn13b}} gives the formal state-difference decomposition and extended audits on frozen 1.3B Gated-DeltaNet (Section~\ref{sec:gdn13b}).
  \item \textbf{Appendix~\ref{app:boundaries}} details key-drift, partial-lookup, MediaWiki 64\,KiB replay, and 128\,KiB transactional boundary audits (Section~\ref{sec:boundaries}).
  \item \textbf{Appendix~\ref{app:repro}} provides reproducibility notes and the AI assistance disclosure.
\end{itemize}

\subsection{Controlled Benchmarks, Scaling Sweeps, and Trained Models (Section~\ref{sec:controlled})}
\label{app:protocols}
\label{app:supp_tables}

Table~\ref{tab:update_compare} summarizes the linear fast-weight recurrence families analyzed throughout the paper, their write interfaces, and their theoretical capacity regimes under repeated revisions.

\begin{table}[htbp]
\centering
\caption{Linear fast-weight update rules under fixed-active-set repeated revisions ($N$ bindings, $r \ge 1$ cycles). Standard coupled-gate Delta / Gated-DeltaNet couples erasure and write step size through $\beta_t$, yielding a deterministic $<4d_k/\gamma^2$ subsequent-write ceiling and spherical untouched-target contraction (Theorem~\ref{thm:delta} and Proposition~\ref{prop:spherical_delta}); decoupled-gate variants lie outside these coupled-gate bounds.}
\label{tab:update_compare}
\resizebox{\textwidth}{!}{%
\begin{tabular}{@{}llllc@{}}
\toprule
Recurrence Family & State Update ($W_t \in \R^{d_v \times d_k}$) & Write Interface & Repeated-Revision Behavior & Fixed-$r$ Capacity \\
\midrule
Linear Attention & $W_{t-1} + v_t^{\newv} k_t^\top$ & $v_t^{\newv}$ only & Accumulates stale values linearly with $r$ & Degrades in $r$ \\
Delta / Gated-DeltaNet & $\alpha_t W_{t-1}(I - \beta_t k_t k_t^\top) + \beta_t v_t^{\newv} k_t^\top$ & $v_t^{\newv}$ only (coupled $\beta_t$) & Contracts unchanged $k_0$ via $\prod(I-\beta_s k_s k_s^\top)$ & $O(d_k)$ (Thm.~\ref{thm:delta}) \\
KDA / EDA & $W_{t-1} Q_t (I - \beta_t k_t k_t^\top) + \beta_t v_t^{\newv} k_t^\top$ & $v_t^{\newv}$ only ($\|Q_t\|_2 \le 1$, coupled $\beta_t$) & Same coupled contraction with $Q_t = D_t(I - \eta_t e_t e_t^\top)$ & $O(d_k)$ (Cor.~\ref{cor:eda_kda}) \\
Exact-Diff & $W_{t-1} + (v_t^{\newv} - v_t^{\old}) k_t^\top$ & Exact $(v_t^{\newv}, v_t^{\old})$ & Exact telescoping sum $\sum_i v_i^{\cur} k_i^\top$ & $\Omega(d_k d_v / \log C)$ (Thm.~\ref{thm:sd}) \\
Gate-Decoupled (GDN-2) & $W_{t-1} D_t (I - (b_t \odot k_t) k_t^\top) + (w_t \odot v_t^{\newv}) k_t^\top$ & $v_t^{\newv}$ only (separate $b_t, w_t$) & Outside coupled-gate bound; $I-(b\odot k)k^\top$ may expand & Open / beyond scope \\
\bottomrule
\end{tabular}}
\end{table}

\paragraph{Shared-$W_0$ Audits and Scaling.}
In the spherical shared-$W_0$ audit ($d_k=64, d_v=32, N=96, C=64$, 64 trials, $r=8$), we compare empirical readouts across FP64, FP32, and BF16 against Proposition~\ref{prop:rollback}. On MultiWOZ~2.4 \citep{ye2022multiwoz} with frozen Qwen3-Embedding-0.6B \citep{qwen3embedding2025} and Kronecker routers, each of three grids evaluates the same 30 single-write targets paired with 3 background seeds ($90$ windows/grid); target-clustered 95\% CIs resample the 30 target means ($20{,}000$ draws, NumPy default RNG seed 42, linear percentiles). Across all 270 windows there are $0/270$ reversals where Exact-Diff trails Delta, and across 87 head-aligned windows per grid $\gamma_{\eff} = k_*^\top P_{\pre} P^r k_q$ strongly predicts PairJoint failure (Table~\ref{tab:p0_mwoz}).

In the five-scale sweeps ($d_k \in \{32,64,128,256,512\}$, $d_v = \mathrm{round}(4\sqrt{d_k})$, $C=64$, $r=16$), we estimate critical loads $N^*$ via log-linear interpolation alongside fixed-$d_v$, shared-codebook, and validation-tuned $\beta$ controls (Table~\ref{tab:p0_scaling_summary}). In the matched-FP32 Common-World-A sweep (64 paired streams/point from $W_0=0$, pre-locked $C=64, \gamma=0.05, p=0.80, r\in\{1,8\}$; Table~\ref{tab:joint_gamma}), 432 explicit from-scratch World-B replays verify a maximum readout discrepancy of $1.022\times 10^{-6}$. Because these three-scale sweeps fix $C=64$ below the asymptotic random-candidate threshold $d_v \ge 86.75$, their fitted slopes serve as finite-grid checks.

\begin{table}[htbp]
\centering
\caption{Summary of spherical shared-$W_0$ counterfactual audits, multi-scale capacity slopes, validation-tuned $\beta$ grid checks, and Common-World-A spot diagnostics (companion to Sections~\ref{sec:p0}--\ref{sec:joint_gamma}).}
\label{tab:p0_scaling_summary}
\small
\begin{tabular}{@{}p{0.24\textwidth}p{0.23\textwidth}p{0.46\textwidth}@{}}
\toprule
Audit / Sweep & Condition & Key Quantitative Result \\
\midrule
\multicolumn{3}{@{}l}{\textit{Panel A: Spherical Shared-$W_0$ Counterfactual Audit ($d_k=64, d_v=32, N=96, C=64, r=8$, 64 trials)}} \\
Prop.~\ref{prop:rollback} discrepancy & FP64 / FP32 / BF16 & $9.35\times 10^{-16}$ / $4.40\times 10^{-7}$ / $2.60\times 10^{-2}$ \\
BF16 two-world avg.\ acc. & Exact-Diff vs.\ Delta ($\beta=1$) & $90.63\%$ vs.\ $3.91\%$ distinct ($2.34\%$ rollback; rev.\ $89.5\%$) \\
Paired contrast (BF16) & Exact-Diff $-$ Delta ($\beta=1$) & $+86.72\,$pp $[80.47, 92.19]$ \\
\midrule
\multicolumn{3}{@{}l}{\textit{Panel B: Multi-Scale Slopes ($C=64, r=16$) and Validation-Tuned $\beta$ Grid ($d_k=64, r=8$)}} \\
5-scale, Unch.\ PJ $\ge 50\%$ & $d_v=\mathrm{round}(4\sqrt{d_k})$, $d_k\le 512$ & Slope $1.556$ (ED, $N^*=6{,}026$) vs.\ $1.056$ (Delta, $N^*=347$; $17.4\times$) \\
5-scale, 2W avg.\ $\ge 50\%$ & $d_v=\mathrm{round}(4\sqrt{d_k})$, $d_k\le 512$ & Slope $1.471$ (ED) vs.\ $1.059$ (Delta) \\
Fixed-$d_v$ control & $d_v = 32$ held constant & Linear slopes $0.934$ (ED) vs.\ $0.980$ (Delta; $7.7\text{--}10.0\times$ gap) \\
Shared 64-value codebook & 4 scales, $d_k \le 256$ & ED slope $1.539 \to 1.091$ vs.\ Delta $1.055$ ($d_k=256$: $\approx 728$ vs.\ $160$) \\
Tuned $\beta$ (below rank) & $N = 48 < d_k$ & Tuned fixed $\beta$: $86.46\%$ revised / $100\%$ unchanged PJ \\
Tuned $\beta$ (above rank) & $N = 96 > d_k$ & No fixed/decaying $\beta$ hits $85\%$ rev.\ floor (max val $71.6\%/70.3\%$; test $27.1\%$ unch.\ / $73.1\%$ rev.\ vs.\ ED $94.8\% / 96.6\%$) \\
\midrule
\multicolumn{3}{@{}l}{\textit{Panel C: Matched-FP32 Common-World-A Spot Checks ($d_k=128, d_v=45, r=8$, 64 paired streams)}} \\
At $N = 128$ & Delta ($\beta=0.5$) vs.\ ED & Delta: $92.37\%$ rev.\ pass, $0/64$ unch.\ survival vs.\ ED $64/64$ \\
At $N = 256$ & $E_{\ge 0.80}(0.05)$ vs.\ $E_{\mathrm{all}}(0.05)$ & ED passes $E_{\ge 0.80}$ on $61/64$ ($+95.31\,$pp $[89.06, 100.0]$); $E_{\mathrm{all}}$ is $0/64$ \\
\bottomrule
\end{tabular}
\end{table}

\begin{table}[htbp]
\centering
\caption{Complete MultiWOZ~2.4 shared-$W_0$ two-world average accuracy at $r=8$ (30 targets $\times$ 3 seeds, 90 windows; target-clustered 95\% CIs, 20,000 draws). Strict margin $\min(m_A,m_B)>0.05$ passes on $51, 55, 71/90$ windows for Exact-Diff vs.\ $5, 11, 15/90$ for Delta.}
\label{tab:p0_mwoz}
\resizebox{\textwidth}{!}{%
\begin{tabular}{@{}lccccccccc@{}}
\toprule
Setting & Mean rk/$d_k$ & $r=0$ & Disp.\ $r=8$ & Delta $r=8$ & Tog.\ $r=8$ & ED $r=8$ & ED$-$Delta [Cluster CI] & FP64 $L_2$ err & AUROC$_{\text{PJ}}$ ($n_+$) \\
\midrule
M100 ($8{\times}128{\times}64$) & 96/128 & 78.3\% & 78.3\% & 23.9\% & 21.7\% & 75.6\% & $+51.67\,$pp [41.1, 62.2] & $1.79{\times}10^{-15}$ & 0.892 (8/87) \\
M100 ($8{\times}256{\times}32$) & 99/256 & 81.1\% & 81.1\% & 28.3\% & 30.6\% & 81.1\% & $+52.78\,$pp [41.1, 64.4] & $1.72{\times}10^{-15}$ & 0.942 (14/87) \\
M25 ($8{\times}128{\times}64$)  & 26/128 & 88.3\% & 88.3\% & 35.0\% & 34.4\% & 87.8\% & $+52.78\,$pp [39.4, 66.1] & $9.60{\times}10^{-16}$ & 0.935 (19/87) \\
\bottomrule
\end{tabular}}
\end{table}

\begin{table}[htbp]
\centering
\caption{Complete matched-FP32 Common-World-A joint-event crossing capacities ($C=64, \gamma=0.05, p=0.80$, 64 paired streams/point from $W_0=0$ in step-by-step FP32; $2{,}000$-draw bootstrap 95\% CIs).}
\label{tab:joint_gamma}
\resizebox{\textwidth}{!}{%
\begin{tabular}{@{}llcccc@{}}
\toprule
Scale $(d_k, d_v)$ & $r$ & Exact-Diff $N^*_{50}$ (Bracket; CI) & Delta $\beta=1.0$ $N^*_{50}$ (CI) & Delta $\beta=0.5$ $N^*_{50}$ (CI) & ED / D1.0 \\
\midrule
$(32, 23)$  & $r=1$ & 37.5 ([32, 48]; [36.0, 38.6]) & 17.0 ([15.6, 18.1]) & 19.3 ([17.5, 21.1]) & 2.21$\times$ \\
$(64, 32)$  & $r=1$ & 110.9 ([96, 128]; [108.8, 112.9]) & 40.3 ([37.7, 43.6]) & 45.8 ([42.1, 51.1]) & 2.75$\times$ \\
$(128, 45)$ & $r=1$ & 304.6 ([256, 384]; [297.7, 310.4]) & 92.1 ([85.2, 100.6]) & 114.9 ([108.2, 124.7]) & 3.31$\times$ \\
\midrule
$(32, 23)$  & $r=8$ & 38.9 ([32, 48]; [37.6, 40.0]) & 15.5 ([14.6, 16.9]) & 13.9 ([13.1, 14.7]) & 2.51$\times$ \\
$(64, 32)$  & $r=8$ & 108.4 ([96, 128]; [105.9, 110.3]) & 35.7 ([33.0, 37.6]) & 33.3 ([30.2, 35.9]) & 3.04$\times$ \\
$(128, 45)$ & $r=8$ & 310.4 ([256, 384]; [305.8, 313.5]) & 77.7 ([74.9, 80.5]) & 71.6 ([65.8, 75.4]) & 4.00$\times$ \\
\midrule
\multicolumn{2}{@{}l}{3-Scale Slope ($r=8$)} & \textbf{1.499} ($r=1$: 1.512) & 1.163 ($r=1$: 1.221) & 1.185 ($r=1$: 1.287) & --- \\
\bottomrule
\end{tabular}}
\end{table}

\paragraph{History and Mechanism Controls.}
Three companion step-by-step FP32 controls isolate stale-candidate competition, pure insertion ($r=0$), and Corollary~\ref{cor:eda_kda}:
\begin{itemize}[leftmargin=*,itemsep=2pt,topsep=3pt]
  \item \emph{History-stability and scalar-decoupled control (Tables~\ref{tab:history_summary} and~\ref{tab:history_controls}):} Evaluates 11 arms across $(d_k,d_v)\in\{(32,23),(64,32),(128,45)\}$ and $r\in\{1,8,32\}$ (64 streams/point, suffix-aligned identical final dictionary and immediate superseded value across $r$, both fresh and stale-inclusive candidates). Across $1{,}584$ explicit from-scratch World-B replays, global maximum $L_2$ discrepancy is $3.644\times 10^{-6}$. Matched-init Tied $e=b=0.50$ fails at $r=1$ stale ($<64$) because additive initialization ($b_{\mathrm{init}}=1$) leaves equal weight $0.5$ on the initial and cycle-1 values.
  \item \emph{Pure-insertion ($r=0$) vs.\ single-cycle stale ($r=1$) control (Table~\ref{tab:r0_control}):} Starts from $W_0=0$ over grids $N\in[12,64]/[24,192]/[48,384]$ (64 streams/point; explicit $r=0$ World-B replay max error $4.062\times 10^{-7}$).
  \item \emph{Single-head fixed-gate mechanism check for Corollary~\ref{cor:eda_kda} (Table~\ref{tab:kda_eda_mech}):} Uses 64 paired streams/point with shared non-uniform diagonal decay $\alpha_{t,i} \sim \Unif[0.996, 1.0]$ and independent unit erase addresses $e_t$ (global max explicit World-B replay error $1.400\times 10^{-6}$). Adding non-uniform $D_t$ (KDA) and independent erasure (EDA) tightens $r=1$ capacity monotonically below Delta, while untied GDN-2 lifts $r=1$ over tied KDA yet remains well below Exact-Diff; by $r=8$, cumulative diagonal decay pushes every decaying arm below the grid floor while Exact-Diff holds $112.4$ and $311.5$.
\end{itemize}
Table~\ref{tab:history_spot_checks} reports the point-level paired contrasts and stale-error diagnostics accompanying Tables~\ref{tab:history_controls} and~\ref{tab:r0_control}.

\begin{table}[htbp]
\centering
\caption{Point-level paired contrasts and stale-error spot checks for the history-stability and pure-insertion FP32 controls (companion to Tables~\ref{tab:r0_control}, \ref{tab:history_summary}, and~\ref{tab:history_controls}).}
\label{tab:history_spot_checks}
\small
\begin{tabular}{@{}p{0.23\textwidth}p{0.22\textwidth}p{0.48\textwidth}@{}}
\toprule
Control & Condition & Quantitative Finding \\
\midrule
Equal-weight Add (stale) & $(128,45), r=1$ & $0/64$ pass at every $N \ge 64$; stale top-1 rate $48.4\text{--}50.1\%$ at $N\in\{64,96,128\}$ \\
Baselines vs.\ Exact-Diff & $(128,45), N=128, r=32$ & ED $100.0\%$ vs.\ Delta ($\beta=1.0, 0.5$), Add, and 4 scalar decoupled arms $0.0\%$ ($+100.0\,$pp $[100.0, 100.0]$); matched-init Tied $e=b=0.50$ scores $4.7\%$ \\
High-load saturation & $(128,45), N=256, r\in\{8,32\}$ & All non-ED arms $0.0\%$ ($\gamma=0.05$ and $0.00$) vs.\ ED $98.4\%$ ($+98.44\,$pp $[95.31, 100.0]$, stale top-1 rate $0.0\%$) \\
Matched-init Tied ($0.50$) & 3-scale slope, $r=32$ & Slope falls to $1.153$ at $\gamma=0.05$ ($1.082$ at $\gamma=0.00$) \\
Small-$\beta$ Delta ($\beta\le 0.10$) & $r=0$ vs.\ $r=1$ stale ($\beta\in\{0.10,0.05,0.02\}$) & Near ED/Add at $r=0, \gamma=0$ ($N^*_{50}=43.0\text{--}44.2 / 136.5\text{--}141.0 / >384$), yet collapses below floor ($<12/<24/<48$) at $r=0, \gamma=0.05$ and $r=1$ stale ($\gamma=0$) \\
\bottomrule
\end{tabular}
\end{table}

\begin{table}[htbp]
\centering
\caption{Three-scale history-stability and decoupled controls in stepwise FP32 ($C=64, \gamma=0.05, p=0.80$, 64 streams/point, shared final dictionary across $r\in\{1,8,32\}$; companion to Table~\ref{tab:history_summary}). Lists $N^*_{50}$ at $d_k=32/64/128$ and log-log slopes; inequalities mark grid floor.}
\label{tab:history_controls}
\resizebox{\textwidth}{!}{%
\begin{tabular}{@{}lcccccc@{}}
\toprule
Arm (FP32, $b_{\mathrm{rev}}=1$ for Dec.) & \multicolumn{3}{c}{Fresh Candidates ($N^*_{50}$: $32/64/128$ [slope])} & \multicolumn{3}{c}{Stale-Inclusive Candidates ($N^*_{50}$: $32/64/128$ [slope])} \\
\cmidrule(lr){2-4}\cmidrule(lr){5-7}
 & $r=1$ & $r=8$ & $r=32$ & $r=1$ & $r=8$ & $r=32$ \\
\midrule
Exact-Diff & \textbf{39.0/110.8/312.5} [1.50] & \textbf{39.0/110.8/312.5} [1.50] & \textbf{39.0/110.8/312.5} [1.50] & \textbf{38.9/110.5/312.5} [1.50] & \textbf{38.9/110.5/312.5} [1.50] & \textbf{38.9/110.5/312.5} [1.50] \\
Add (new-value only) & $<12$/27.3/110.1 [---] & $<12$/$<24$/$<64$ [---] & $<12$/$<24$/$<64$ [---] & $<12$/$<24$/$<64$ [---] & $<12$/$<24$/$<64$ [---] & $<12$/$<24$/$<64$ [---] \\
Delta ($\beta=1.0$) & 17.6/38.1/96.0 [1.23] & 16.4/33.8/78.0 [1.13] & 16.6/33.7/77.4 [1.11] & 17.4/38.1/96.0 [1.23] & 16.4/33.8/78.0 [1.13] & 16.6/33.7/77.4 [1.11] \\
Delta ($\beta=0.5$) & 18.7/48.6/113.4 [1.30] & 14.7/30.8/73.3 [1.16] & 13.9/29.8/70.1 [1.17] & 18.4/48.6/113.4 [1.31] & 14.7/30.8/73.3 [1.16] & 13.9/29.8/70.1 [1.17] \\
Decoupled ($e=0.10$) & 12.5/44.5/179.0 [1.92] & $<12$/$<24$/$<64$ [---] & $<12$/$<24$/$<64$ [---] & $<12$/$<24$/$<64$ [---] & $<12$/$<24$/$<64$ [---] & $<12$/$<24$/$<64$ [---] \\
Decoupled ($e=0.25$) & 20.8/72.2/177.9 [1.55] & $<12$/32.9/79.9 [---] & $<12$/$<24$/64.0 [---] & 12.3/36.8/124.8 [1.67] & $<12$/$<24$/$<64$ [---] & $<12$/$<24$/$<64$ [---] \\
Decoupled ($e=0.50$) & 26.2/67.6/171.0 [1.35] & 16.0/35.1/83.9 [1.20] & 15.0/33.2/72.8 [1.14] & 25.4/67.6/171.0 [1.38] & 16.0/35.1/83.9 [1.20] & 15.0/33.2/72.8 [1.14] \\
Decoupled ($e=1.00$) & 17.8/43.2/105.4 [1.28] & 16.4/33.8/78.7 [1.13] & 16.6/33.7/77.4 [1.11] & 17.9/43.2/105.4 [1.28] & 16.4/33.8/78.7 [1.13] & 16.6/33.7/77.4 [1.11] \\
Tied InitAdd ($0.50$) & $<12$/43.4/164.3 [---] & 21.1/53.1/114.9 [1.22] & 19.4/43.0/96.0 [1.15] & $<12$/$<24$/$<64$ [---] & 20.2/52.5/114.9 [1.26] & 18.8/43.0/96.0 [1.18] \\
\bottomrule
\end{tabular}}
\end{table}

\begin{table}[htbp]
\centering
\caption{Controlled single-head FP32 mechanism check for KDA, EDA, and GDN-2 ($C=64, p=0.80$, 64 streams/point, stale candidates, shared $\alpha_{t,i}\sim\Unif[0.996,1]$ and independent unit $e_t$). Entries list $N^*_{50}$ at $\gamma=0.05/\gamma=0.00$.}
\label{tab:kda_eda_mech}
\resizebox{\textwidth}{!}{%
\begin{tabular}{@{}lcccc@{}}
\toprule
Arm (FP32, shared $D_t$ for KDA/EDA/GDN-2) & $(64, 32), r=1$ & $(128, 45), r=1$ & $(64, 32), r=8$ & $(128, 45), r=8$ \\
\midrule
Exact-Diff & \textbf{111.1 / 135.5} & \textbf{307.0 / $>$384} & \textbf{112.4 / 139.1} & \textbf{311.5 / $>$384} \\
Delta ($\beta=0.50$, $D_t=I$) & 45.8 / 57.9 & 107.2 / 126.6 & 31.6 / 38.3 & 74.3 / 87.0 \\
KDA ($D_t$, $\eta=0$, $\beta=0.50$) & 39.8 / 51.7 & 81.3 / 106.3 & $<$24 / 26.6 & $<$48 / $<$48 \\
EDA ($D_t$, $\eta=0.25$, $\beta=0.50$) & 32.0 / 41.2 & 70.5 / 83.9 & $<$24 / $<$24 & $<$48 / $<$48 \\
EDA ($D_t$, $\eta=0.50$, $\beta=0.50$) & 25.4 / 34.9 & 58.1 / 75.7 & $<$24 / $<$24 & $<$48 / $<$48 \\
GDN-2 tied ($D_t$, $b=w=0.50$) & 39.8 / 51.7 & 81.3 / 106.3 & $<$24 / 26.6 & $<$48 / $<$48 \\
GDN-2 untied ($D_t$, $b=0.25, w=1.0$) & 51.6 / 70.1 & 121.4 / 138.8 & $<$24 / $<$24 & $<$48 / $<$48 \\
GDN-2 asym.\ ($D_t$, $b=0.9/0.1, w=1.0$) & 52.2 / 59.4 & 106.7 / 119.6 & $<$24 / 27.0 & $<$48 / $<$48 \\
GDN-2 asym.\ ($D_t$, $b=0.4/0.1, w=1.0$) & 44.9 / 62.4 & 120.1 / 138.1 & $<$24 / $<$24 & $<$48 / $<$48 \\
\bottomrule
\end{tabular}}
\end{table}

\paragraph{Trained Scaffolds and MultiWOZ Transfer.}
In the synthetic trained-model comparison (Section~\ref{sec:p1c}, Table~\ref{tab:p1c_full}), all seven recurrence rules share an 8\,KiB BF16 recurrent state ($H=4, d_k=d_v=32$ for 1L, 800 AdamW steps; $L=2, H=2$ for 2L Gated-DeltaNet, 1,000 steps; trained in FP32 and evaluated with stepwise BF16 state) on the 256-key / 64-value task ($N_{\mathrm{train}} \le 48, r_{\mathrm{train}} \le 3$) across seeds $2026, 2027, 2028$. The minimal scaffold omits short convolutions, log-space safe decay, and output gating; parameter counts reflect gate-head size (Table~\ref{tab:p1c_full}). Across 16 FP32 diagnostic streams at $N=64, r=8$, all post-0 operator differences across worlds are exactly $0.0$ for every 1L rule, whereas 2L Gated-DeltaNet exhibits Layer-2 key divergence across worlds ($\max|k_A - k_B|=0.19$).

In the MultiWOZ-derived correlated-text transfer study (Section~\ref{sec:mwoz_transfer}, Figure~\ref{fig:mwoz_transfer}, Tables~\ref{tab:mwoz_transfer} and~\ref{tab:mwoz_transfer_full}), the protocol separates data hygiene, scoring, and matched optimization:
\begin{itemize}[leftmargin=*,itemsep=2pt,topsep=3pt]
  \item \emph{Splits and anti-leakage controls:} Uses official MultiWOZ~2.4 splits ($2{,}594$ train, $345$ val, $309$ test dialogues with $\ge 2$ valid bindings across 27 slots with $\ge 4$ training-ontology values) and frozen Qwen3-Embedding-0.6B vectors over disjoint synthetic session pools (indices 0--279 train, 280--339 val, 340--399 test), with strictly train-only centering and negative padding (zero val/test value leakage).
  \item \emph{Scoring and in-ontology audit:} Because initial slot values come from annotated dialogue events, $59/2{,}934$ val and $41/2{,}572$ test first bindings fall outside the slot's training ontology; our fixed-candidate in-ontology audit (Ont) marks strict training-ontology membership only. Candidate columns are randomly permuted and scored by strict inequality ($\text{gold} > \max_{\text{other}}$, unit-verified to score $0.0$ on all-zero logits); unscaled margins (RawMargin) measure head-averaged inner products before temperature $\tau$.
  \item \emph{Matched 5-arm training and initialization:} All five arms share an 8\,KiB BF16 state ($H=4, d_k=d_v=32$), train for $1{,}800$ AdamW steps across seeds $2026\text{--}2028$ on identical minibatches ($N_{\mathrm{train}}\in\{8,12,16,24\}$, $r_{\mathrm{train}}\in\{0,1,2,3\}$) with a 50/50 balanced loss between binding~0 and bindings~$1\dots N{-}1$, receive identical revision-step flags and equal-width gate inputs (zero-padded in the old-value slot for the new-only arm), and copy shared initial weights per seed with $W_{\mathrm{write,new}}=I$ and $W_{\mathrm{write,old}}=0$ (step-0 functional equivalence $<10^{-6}$). Checkpoints and per-stream boolean pass archives are stored for all seeds and arms; paired 384-stream contrasts and write-matrix diagnostics appear in Table~\ref{tab:mwoz_paired_audit}.
\end{itemize}

\begin{table}[htbp]
\centering
\caption{Full 3-seed diagnostics for the 8\,KiB BF16 trained scaffold (seeds $2026\text{--}2028$, 64 streams/point; companion to Table~\ref{tab:p1c}). $^*$ExactDiff-Net allocates 148,808 parameters ($\approx 98{,}496$ active, gate head unused); FP32 propagation error covers 16 streams.}
\label{tab:p1c_full}
\resizebox{\textwidth}{!}{%
\begin{tabular}{@{}lccccccccc@{}}
\toprule
Rule (8\,KiB) & Params & Loss & $N{=}32, r{=}0$ & $N{=}48, r{=}3$ & $N{=}64, r{=}0$ & \multicolumn{2}{c}{$N{=}64, r{=}8$ Stale Diag.} & Learned Rev. Gates & FP32 Rel.\ Err \\
\cmidrule(lr){7-8}
 & & (mean) & PJ / Rev & PJ / Rev & PJ / Rev & Old-Top1 & $\Delta$Logit & ($\bar{\alpha}/\bar{\beta}$ or $\bar{b},\bar{w}$) & (max, 16 str.) \\
\midrule
DeltaNet (1L) & 148,808 & 0.0204 & 0.990 / 1.00 & 0.130 / 0.992 & 0.781 / 0.979 & 0.006 & $+9.49$ & $\bar{\beta}=0.45$ & $4.19\times 10^{-5}$ \\
Gated-DN (1L) & 148,808 & 0.0244 & 0.995 / 1.00 & 0.141 / 0.991 & 0.745 / 0.976 & 0.008 & $+9.04$ & $\bar{\alpha}=0.86, \bar{\beta}=0.40$ & $4.38\times 10^{-5}$ \\
Gated-DN (2L) & 165,960 & 0.0454 & 0.984 / 0.996 & 0.359 / 0.959 & 0.729 / 0.937 & 0.007 & $+9.62$ & L2 $\max|\Delta k|=0.19$ & --- \\
KDA (1L) & 164,804 & 0.0327 & 0.990 / 1.00 & 0.078 / 0.982 & 0.661 / 0.968 & 0.010 & $+9.50$ & $\bar{\alpha}=0.92, \bar{\beta}=0.66$ & $5.24\times 10^{-5}$ \\
EDA (1L) & 181,704 & 0.0406 & 0.995 / 0.999 & 0.062 / 0.974 & 0.693 / 0.959 & 0.014 & $+10.26$ & $\bar{\alpha}=0.92, \bar{\beta}=0.94, \bar{\eta}=0.00$ & $5.48\times 10^{-5}$ \\
GDN-2 (1L) & 197,312 & 0.0186 & 1.00 / 1.00 & 0.177 / 0.992 & 0.906 / 0.992 & 0.009 & $+11.17$ & $\bar{\alpha}=0.995, \bar{b}=0.40, \bar{w}=0.99$ & --- \\
ExactDiff-Net & 148,808$^*$ & 0.0010 & 1.00 / 1.00 & 1.00 / 0.999 & 0.984 / 0.997 & 0.000 & $+18.01$ & exact diff & --- \\
\bottomrule
\end{tabular}}
\end{table}

\begin{table}[htbp]
\centering
\caption{Full 3-seed MultiWOZ-derived transfer diagnostics (seeds $2026\text{--}2028$, 128 shared streams/condition; companion to Table~\ref{tab:mwoz_transfer}), covering loss, validation, $N=32$ and $N=48$ metrics, fixed-gate ablation ($W_{\mathrm{write,old}}=0$), write alignment, and key geometry.}
\label{tab:mwoz_transfer_full}
\resizebox{\textwidth}{!}{%
\begin{tabular}{@{}lcccccccl@{}}
\toprule
Arm (8\,KiB state) & Params & Loss & Val J80 & Test $N{=}32, r{=}8$ & Test $N{=}48$ Tog. & Causal Abl.\ ($W_{\mathrm{old}}{=}0$) & \multicolumn{2}{c}{Learned Gates / Write / Key Geo.\ ($N{=}32, r{=}8$)} \\
 & & & $16,r0$ / $24,r3$ & J80 / 2W / Ont / PJ / Rev / Old & J80 / 2W / PJ & J80 / Rev / Old & Rev.\ Gates \& $\cos$ & Key Rank / $\Delta qk$ \\
\midrule
GDN-2 (new only) & 968,321 & 0.1037 & 0.995 / 0.732 & 0.391 / 0.167 / 0.385 / 0.224 / 0.835 / 0.042 & 0.219 / 0.029 / 0.039 & --- & $\bar{b}=0.35, \bar{w}=0.69$ & 12.7 / 0.255 \\
GDN-2 (old gate only) & 968,321 & 0.1034 & 0.997 / 0.747 & 0.385 / 0.164 / 0.385 / 0.213 / 0.843 / 0.039 & 0.185 / 0.018 / 0.042 & --- & $\bar{b}=0.32, \bar{w}=0.69$ & 12.6 / 0.261 \\
GDN-2 (old+new write) & 984,705 & 0.0393 & 1.00 / 0.914 & 0.542 / 0.365 / 0.534 / 0.589 / 0.819 / 0.026 & 0.050 / 0.018 / 0.341 & 0.000 / 0.264 / 0.204 & $\bar{b}=0.03, \bar{w}=0.93, \cos=0.884$ & 12.2 / 0.265 \\
GDN-2 tied (old+new) & 919,941 & 0.0631 & 0.974 / 0.865 & 0.562 / 0.323 / 0.549 / 0.339 / 0.893 / 0.012 & 0.300 / 0.083 / 0.125 & 0.000 / 0.574 / 0.188 & $\bar{\beta}=0.52, \cos=0.884$ & 5.1 / 0.137 \\
Exact-Diff (explicit) & 721,665 & 0.0372 & 0.997 / 0.948 & \textbf{0.841 / 0.732 / 0.815 / 0.745 / 0.911 / 0.010} & \textbf{0.529 / 0.367 / 0.612} & --- & exact diff & 11.3 / 0.278 \\
\bottomrule
\end{tabular}}
\end{table}

\begin{table}[htbp]
\centering
\caption{Paired 384-stream ($3\times 128$) MultiWOZ-derived transfer contrasts, fixed-gate raw-margin causal ablation, and learned write-matrix subtraction alignment (companion to Table~\ref{tab:mwoz_transfer_full}).}
\label{tab:mwoz_paired_audit}
\small
\begin{tabular}{@{}p{0.37\textwidth}p{0.18\textwidth}p{0.15\textwidth}p{0.22\textwidth}@{}}
\toprule
\multicolumn{4}{@{}l}{\textit{Panel A: Paired Test-Stream Contrasts (World-A Joint80; Two-World Joint80 in brackets)}} \\
Contrast & Condition & $\Delta$ (pp) & Wins / Losses / Ties \\
\midrule
GDN-2 (old gate only) $-$ GDN-2 (new only) & $N=32, r=8$ & $-0.5$ & $37 / 39 / 308$ \\
GDN-2 (old+new write) $-$ GDN-2 (old gate only) & $N=32, r=1$ & $+27.3$ & $115 / 10 / 259$ \\
GDN-2 (old+new write) $-$ GDN-2 (old gate only) & $N=32, r=2$ & $+26.3$ & $119 / 18 / 247$ \\
GDN-2 (old+new write) $-$ GDN-2 (old gate only) & $N=32, r=4$ & $+27.3$ & $118 / 13 / 253$ \\
GDN-2 (old+new write) $-$ GDN-2 (old gate only) & $N=32, r=8$ & $+15.6$ [$+20.1$] & $98 / 38 / 248$ [$99 / 22 / 263$] \\
Exact-Diff $-$ GDN-2 (old+new write) & $N=32, r=8$ & $+30.0$ [$+36.7$] & $125 / 10 / 249$ [$157 / 16 / 211$] \\
Exact-Diff $-$ GDN-2 tied (old+new) & $N=32, r=8$ & $+27.9$ [$+40.9$] & $113 / 6 / 265$ [$164 / 7 / 213$] \\
Exact-Diff $-$ GDN-2 tied (old+new) & $N=48, r=8$ & $+27.1$ [$+30.2$] & $124 / 20 / 240$ [$121 / 5 / 258$] \\
Exact-Diff $-$ GDN-2 tied (old+new) & $N=48, r=8$ tog. & $+22.9$ [$+28.4$] & $119 / 31 / 234$ [$119 / 10 / 255$] \\
Exact-Diff $-$ GDN-2 (old+new write) & $N=48, r=8$ & $+47.1$ [$+34.9$] & $183 / 2 / 199$ [$139 / 5 / 240$] \\
\midrule
\multicolumn{4}{@{}l}{\textit{Panel B: Fixed-Gate Causal Ablation ($N=32, r=8$) and Learned Subtraction Geometry (GDN-2 old+new write)}} \\
Diagnostic & \multicolumn{2}{l}{Subset / Arm} & Measured Value \\
\midrule
Unscaled cur-minus-prev ($W_{\mathrm{write,old}} \to 0$) & \multicolumn{2}{l}{Untied / Tied old+new} & $+1.117 \to +0.101$ / $+0.489 \to +0.186$ \\
Mean $\cos(W_{\mathrm{write,old}}(u), -W_{\mathrm{write,new}}(u))$ & \multicolumn{2}{l}{Train / Test / Unseen test-only} & $0.888$ / $0.884$ / $0.895$ \\
Mean $\|W_{\mathrm{write,old}}(u)\|_2 / \|W_{\mathrm{write,new}}(u)\|_2$ & \multicolumn{2}{l}{Train / Test / Unseen test-only} & $0.954$ / $0.947$ / $0.965$ \\
Matrix residual $\|W_{\mathrm{write,old}} + W_{\mathrm{write,new}}\|_F / \|W_{\mathrm{write,new}}\|_F$ & \multicolumn{2}{l}{3-seed mean} & $0.740$ \\
\bottomrule
\end{tabular}
\end{table}

\clearpage
\subsection{Pretrained 1.3B Gated-DeltaNet Dissection and Causal Surgery (Section~\ref{sec:gdn13b})}
\label{app:gdn13b}

\paragraph{Checkpoint, Templates, and Layer Selection.}
All pretrained experiments use frozen m-a-p/1.3B-100B-GatedDeltaNet-pure (HuggingFace rev.\ 930ed6a, fla 0.6.1 commit c5b112b; 24 layers, 8 heads/layer, $d_k=d_v=256$, zero softmax attention, zero weight edits). On a short prefix probe across all 24 layers, our FP32 implementation of \eqref{eq:delta_intro} matches the fla kernel to $8\times 10^{-6}$ $L_2$ (chunk vs.\ cached logit cosine $0.999994$). Templates T1 (Registry: ``Key $k = v$.'') and T2 (Notes: ``The color of $k$ is $v$.'') pass no-revision development checks ($100.0\%$ PJ on T1; $100.0\%/93.8\%$ on T2). Disjoint development streams ($n=12$, seed offset 0) on T2 lock top-6 retrieval layers $\mathrm{RET6} = \{16, 17, 18, 19, 20, 22\}$ (T1 dev shared top 5, placing L21 6th) and bottom-6 mask controls $\mathrm{BOT6} = \{0, 1, 2, 3, 6, 9\}$ prior to held-out tests (seed offset $50{,}000$).

\paragraph{Formal State-Difference Decomposition.}
For each head and twin-world pair over suffix steps $t \in [t_{\mathrm{split}}, T)$, define:
\begin{align*}
  D_{\mathrm{init}} &:= W_{t_{\mathrm{split}}}^{(A)} - W_{t_{\mathrm{split}}}^{(B)}, &
  D_{\mathrm{scalar}}^{(\omega)} &:= \Big(\prod_{t} \alpha_t^{(\omega)}\Big) D_{\mathrm{init}}, \\
  D_{\mathrm{proj}}^{(\omega)} &:= D_{\mathrm{init}} \oprod{t}{} \alpha_t^{(\omega)}\big(I - \beta_t^{(\omega)} k_t^{(\omega)}(k_t^{(\omega)})^\top\big), &
  W_{\mathrm{mid}} &:= \tfrac{1}{2}\big(W_T^{(A)} + W_T^{(B)}\big),
\end{align*}
and actual final difference $D_{\mathrm{actual}} := W_T^{(A)} - W_T^{(B)}$. Expanding the recurrence yields the exact three-term decomposition
\begin{equation}
  D_{\mathrm{actual}} \;=\; D_{\mathrm{proj}} + D_{\mathrm{op}} + D_{\mathrm{write}},
  \qquad
  \bar{\Delta}_{\mathrm{proj}} \;:=\; \tfrac{1}{2}\sum_{\omega\in\{A,B\}}\big(D_{\mathrm{scalar}}^{(\omega)} - D_{\mathrm{proj}}^{(\omega)}\big),
  \label{eq:app_gdn_decomp}
\end{equation}
where $D_{\mathrm{op}}$ and $D_{\mathrm{write}}$ absorb deeper-layer operator and write drift across worlds. Headwise metrics are scalar decay retention $R_{\mathrm{scalar}} := \|D_{\mathrm{scalar}}\|_F / \|D_{\mathrm{init}}\|_F$ and projection survival $\rho_{\mathrm{proj}} := \|D_{\mathrm{proj}}\|_F / \|D_{\mathrm{scalar}}\|_F$. Over candidate logits $\ell_A, \ell_B$, the two-world logit contrast and worst-world margin are
\[
  \mathrm{2W} \;:=\; \tfrac{1}{2}\Big[\big(\ell_A(v_A) - \ell_B(v_A)\big) + \big(\ell_B(v_B) - \ell_A(v_B)\big)\Big],
  \qquad
  \min m \;:=\; \min(m_A, m_B).
\]
In BF16 chunk mode ($T \le 1{,}222$), reconstruction error on $W_T^{(B)}$ stays $\le 1.47\times 10^{-3}$ (Toggle; $\le 2.09\times 10^{-3}$ with Neutral), and three-term closure stays within $3.44\text{--}3.75\%$ (Toggle), $4.91\text{--}6.64\%$ (Neutral), and $2.16\text{--}6.64\%$ across surgery audits.

\paragraph{Dissection, Gate Sweep, and Surgery.}
Table~\ref{tab:gdn13b_dissection_sweep} summarizes the natural-gate head dissection ($n=24$ Toggle, $n=48$ unmodified Distinct), the 5-arm single-component cache swap from Neutral into Toggle, and the aggregate sham, layer-mask, and binary sensitivity checks across the 12-cell surgical audit. Table~\ref{tab:gdn13b_gate_sweep} details the RET6 write-gate logit sweep ($s \in \{0.0, +1.5, +2.5, +3.5, +4.0\}$, $n=48$/template) and Toggle-minus-Neutral paired interactions. Table~\ref{tab:gdn13b_surg_full} lists all 12 held-out cells of the same-mask RET6 surgical restoration audit ($n=36$/cell; each template reuses its 36 streams across its 6 cells, so all 12-cell CIs are cellwise intervals).

\begin{table}[htbp]
\centering
\caption{Consolidated 1.3B Gated-DeltaNet natural-gate head dissection, 5-arm single-component cache swap, and 12-cell surgical restoration aggregate checks (companion to Section~\ref{sec:gdn13b} and Table~\ref{tab:gdn13b_surg_full}).}
\label{tab:gdn13b_dissection_sweep}
\small
\begin{tabular}{@{}p{0.28\textwidth}p{0.66\textwidth}@{}}
\toprule
\multicolumn{2}{@{}l}{\textit{Panel A: Natural-Gate Head Concentration (EqualLen-Toggle, $n=24$) and Unmodified Distinct Baseline ($n=48$)}} \\
Metric & Measured Result (T1 Registry / T2 Notes) \\
\midrule
Long-memory heads ($R_{\mathrm{scalar}} > 0.10$) & $41/192$ (T1) and $47/192$ (T2); T1 $\rho_{\mathrm{proj}}$ declines across $\bar{\beta}$ bins: $0.853 \to 0.814 \to 0.783 \to 0.505$ (1 head in top bin) \\
RET6 signal concentration & Carries $76.1\%$ (T1) and $71.7\%$ (T2) of $\|D_{\mathrm{actual}} q_T\|_2$, and $74.1\% / 70.2\%$ of $\|\bar{\Delta}_{\mathrm{proj}} q_T\|_2$ \\
Leading low-$\beta$ heads & L17H2 ($\alpha=1.0000$, $\bar{\beta}=0.070/0.044$, $\rho_{\mathrm{proj}}=0.861/0.939$), L20H3 ($\bar{\beta}=0.027$, $\rho_{\mathrm{proj}}=0.94$), L18H3 ($\bar{\beta}=0.034/0.026$) \\
Unmodified Distinct ($n=48$, key 1) & $18.8\%$ latest accuracy in both templates; $39.6\%$ (T1) and $27.1\%$ (T2) stale initial-value hits \\
\midrule
\multicolumn{2}{@{}l}{\textit{Panel B: Five-Arm Single-Component Cache Swap (Worst-World Margin $\min m$, Neutral Components Inserted into Toggle)}} \\
Template ($N, r$) & Neutral \; / \; Toggle \; $\to$ \; +NeutDiff \; / \; +NeutMidBg \; / \; +NeutConv \\
\midrule
T1 Registry ($N=16, r=12$) & $+1.84$ \; / \; $+1.26$ \; $\to$ \; $+1.27$ \; / \; $+1.64$ \; / \; $+0.53$ \\
T2 Notes ($N=8, r=8$) & $+0.73$ \; / \; $+0.15$ \; $\to$ \; $+0.12$ \; / \; $+0.50$ \; / \; $+0.66$ \\
\midrule
\multicolumn{2}{@{}l}{\textit{Panel C: Aggregate Sham, Layer-Mask, and Binary Sensitivity Checks Across All 12 Surgical Cells ($n=36$/cell)}} \\
Diagnostic & Summary Across 12 Held-Out Cells \\
\midrule
RET6 ProjLost vs.\ same-mask shams & Beats KeyRot 12/12 on $\Delta\mathrm{2W}$ ($+0.161$ to $+0.603$, min lower CI $+0.072$) and $\Delta\min m$ ($+0.076$ to $+0.324$, min lower CI $+0.028$); beats RandMat 12/12 ($+0.174$ to $+0.555$) \\
Equal-norm sham baseline shifts & 6/24 sham-vs.-NoSurgery CIs exclude zero (e.g., $-0.125$ $[-0.227, -0.025]$ for KeyRot on T2 Toggle $s=0$) \\
Layer-mask and $D_{\mathrm{scalar}}$ controls & RET6 captures $94.5\text{--}100.8\%$ of All24 $\Delta\mathrm{2W}$; BOT6 yields near-zero mixed shifts; within RET6, mean $\cos(\bar{\Delta}_{\mathrm{proj}}, D_{\mathrm{scalar}}) \in [0.319, 0.418]$ and equal-norm $D_{\mathrm{scalar}}$ adds $+0.550$ to $+0.951$ extra $\Delta\mathrm{2W}$ over ProjLost (12/12) \\
Binary PJ and revised-key accuracy & Under $\arg\max$, RET6 beats KeyRot 9/12 cells ($+2.8$ to $+16.7\,$pp, 3 ties), peaking at T1 Distinct $s=+4.0$ ($6/0$, unadj.\ McNemar $p=0.03125$, Holm min $p=0.375$); strict $\min m > 0$: 10 positive, 2 tied (T1 Distinct $s=+4.0$: $+13.9\,$pp, $5/0$, $p=0.0625$). World~A revised accuracy shifts $-5.6$ to $+2.8\,$pp (declining in 7/12 cells) \\
\bottomrule
\end{tabular}
\end{table}

\begin{table}[htbp]
\centering
\caption{RET6 write-gate logit sweep ($s \in \{0.0, +1.5, +2.5, +3.5, +4.0\}$, endpoints $0.0 \to +4.0$, $n=48$/template) and Toggle-minus-Neutral paired interactions on frozen 1.3B Gated-DeltaNet.}
\label{tab:gdn13b_gate_sweep}
\small
\begin{tabular}{@{}p{0.20\textwidth}p{0.13\textwidth}p{0.17\textwidth}p{0.16\textwidth}p{0.24\textwidth}@{}}
\toprule
Condition & L17H2 $\bar{\beta}$ & Latest Acc. & Strict Stale & Unchanged PJ ($\min m$) \\
\midrule
T1 Distinct ($12, 8$) & $0.087 \to 0.700$ & $16.7\% \to 43.8\%$ & $37.5\% \to 8.3\%$ ($48/48$ diff.) & $91.7\%$ ($+1.50$) $\to 43.8\%$ ($-0.29$); Toggle PJ $93.8\% \to 33.3\%$ \\
T2 Distinct ($8, 8$) & $0.051 \to 0.624$ & $22.9\% \to 35.4\%$ (pk $37.5\%$ at $+2.5$) & $27.7\% \to 2.1\%$ ($47/48$ diff.) & $64.6\%$ ($+0.23$) $\to 12.5\%$ ($-1.22$); Toggle PJ $70.8\% \to 10.4\%$ \\
\midrule
\multicolumn{5}{@{}l}{\textit{Paired Toggle$-$Neutral Interactions ($s=+4.0$ vs.\ $0.0$, 95\% CIs):}} \\
T1 Registry & \multicolumn{4}{p{0.73\textwidth}}{$\Delta\text{PJ} = -27.1\,$pp $[-47.9, -6.3]$; \; $\Delta\min m = -0.348$ $[-0.767, +0.072]$; \; $\Delta\mathrm{2W} = +0.173$ $[+0.062, +0.287]$} \\
T2 Notes & \multicolumn{4}{p{0.73\textwidth}}{$\Delta\text{PJ} = -8.3\,$pp $[-27.1, +12.5]$; \; $\Delta\min m = -0.477$ $[-0.798, -0.163]$; \; $\Delta\mathrm{2W} = +0.315$ $[+0.212, +0.419]$} \\
\bottomrule
\end{tabular}
\end{table}

\begin{table}[htbp]
\centering
\caption{Complete 12-cell same-mask RET6 surgical restoration audit on frozen 1.3B Gated-DeltaNet ($n=36$/cell; companion to Table~\ref{tab:gdn13b_surg}). All controls share the 6-layer RET6 mask; contrasts compare ProjLost vs.\ KeyRot (20,000-draw 95\% CIs, two-sided McNemar $p$), and Dsc is equal-norm $D_{\mathrm{scalar}}$.}
\label{tab:gdn13b_surg_full}
\resizebox{\textwidth}{!}{%
\begin{tabular}{@{}lcccccccccc@{}}
\toprule
Template \& Cond. & $s$ & L17H2 $\bar{\beta}/\rho$ & \multicolumn{4}{c}{Single-Arm 2W (PJ\%)} & \multicolumn{3}{c}{RET6 ProjLost $-$ Same-Mask KeyRot} & Rev \\
\cmidrule(lr){4-7}\cmidrule(lr){8-10}
 & & & NoSurg & RET6 & KeyRot & Dsc & $\Delta$2W [95\% CI] & $\Delta\min m$ [95\% CI] & $\Delta$PJ ($p_{\text{McN}}$) & Base$\to$RET6 \\
\midrule
T1 Toggle   & $0.0$  & $0.08/0.89$ & $3.94$ (97.2) & $4.19$ (97.2) & $3.93$ (97.2) & $4.99$ (97.2) & $+0.258$ $[0.190, 0.322]$ & $+0.089$ $[0.054, 0.123]$ & $0.0$ ($1.00$) & $75.0\to 72.2$ \\
T1 Distinct & $0.0$  & $0.09/0.88$ & $3.65$ (94.4) & $3.90$ (94.4) & $3.60$ (94.4) & $4.68$ (94.4) & $+0.298$ $[0.195, 0.405]$ & $+0.104$ $[0.056, 0.156]$ & $0.0$ ($1.00$) & $11.1\to 8.3$ \\
T1 Toggle   & $+2.5$ & $0.39/0.77$ & $2.88$ (55.6) & $3.34$ (61.1) & $2.93$ (55.6) & $4.29$ (77.8) & $+0.408$ $[0.308, 0.508]$ & $+0.196$ $[0.135, 0.260]$ & $+5.6$ ($0.500$) & $33.3\to 36.1$ \\
T1 Distinct & $+2.5$ & $0.41/0.75$ & $2.56$ (69.4) & $3.03$ (77.8) & $2.44$ (66.7) & $3.92$ (88.9) & $+0.582$ $[0.471, 0.695]$ & $+0.290$ $[0.227, 0.354]$ & $+11.1$ ($0.125$) & $22.2\to 19.4$ \\
T1 Toggle   & $+4.0$ & $0.68/0.73$ & $2.37$ (27.8) & $2.89$ (38.9) & $2.35$ (30.6) & $3.85$ (52.8) & $+0.540$ $[0.400, 0.698]$ & $+0.266$ $[0.187, 0.357]$ & $+8.3$ ($0.375$) & $50.0\to 50.0$ \\
T1 Distinct & $+4.0$ & $0.70/0.70$ & $2.05$ (33.3) & $2.59$ (47.2) & $1.99$ (30.6) & $3.46$ (61.1) & $+0.603$ $[0.467, 0.734]$ & $+0.324$ $[0.240, 0.410]$ & $+16.7$ ($0.031$) & $36.1\to 33.3$ \\
\midrule
T2 Toggle   & $0.0$  & $0.04/0.94$ & $2.99$ (55.6) & $3.16$ (61.1) & $2.86$ (55.6) & $3.73$ (69.4) & $+0.302$ $[0.192, 0.413]$ & $+0.163$ $[0.095, 0.234]$ & $+5.6$ ($0.500$) & $69.4\to 63.9$ \\
T2 Distinct & $0.0$  & $0.05/0.93$ & $2.76$ (55.6) & $2.97$ (63.9) & $2.81$ (55.6) & $3.53$ (72.2) & $+0.161$ $[0.072, 0.247]$ & $+0.076$ $[0.028, 0.127]$ & $+8.3$ ($0.250$) & $13.9\to 11.1$ \\
T2 Toggle   & $+2.5$ & $0.29/0.83$ & $2.11$ (13.9) & $2.49$ (16.7) & $2.00$ (13.9) & $3.15$ (22.2) & $+0.490$ $[0.349, 0.634]$ & $+0.252$ $[0.161, 0.344]$ & $+2.8$ ($1.00$) & $33.3\to 33.3$ \\
T2 Distinct & $+2.5$ & $0.32/0.78$ & $1.77$ (27.8) & $2.14$ (30.6) & $1.66$ (19.4) & $2.74$ (38.9) & $+0.477$ $[0.381, 0.571]$ & $+0.283$ $[0.215, 0.351]$ & $+11.1$ ($0.125$) & $30.6\to 33.3$ \\
T2 Toggle   & $+4.0$ & $0.59/0.77$ & $1.79$ (11.1) & $2.20$ (11.1) & $1.83$ (11.1) & $2.85$ (25.0) & $+0.375$ $[0.254, 0.500]$ & $+0.203$ $[0.141, 0.266]$ & $0.0$ ($1.00$) & $61.1\to 58.3$ \\
T2 Distinct & $+4.0$ & $0.63/0.70$ & $1.45$ (13.9) & $1.85$ (16.7) & $1.39$ (11.1) & $2.40$ (27.8) & $+0.467$ $[0.300, 0.644]$ & $+0.284$ $[0.203, 0.371]$ & $+5.6$ ($0.500$) & $27.8\to 27.8$ \\
\bottomrule
\end{tabular}}
\end{table}

\paragraph{Hybrid Cache-Sufficiency Probe (Qwen3.5-2B).}
To test how a production hybrid architecture behaves under the same two-world lookup protocol, we probe one frozen 3:1 hybrid checkpoint, Qwen3.5-2B (24 layers: 18 Gated-DeltaNet layers with 16 heads/layer, $d_k=d_v=128$, 288 linear heads total; 6 full-attention layers at $\{3, 7, 11, 15, 19, 23\}$; PyTorch fallback under transformers 5.5.0, with cached recurrent, convolution, and KV tensors stored in BF16). Because Qwen3.5 linear layers read precomputed recurrent states only at sequence length~1, queries are rolled out token-by-token (max candidate logit difference vs.\ full forward on stream~0 Toggle: $0.125$ on Registry, $0.0625$ on Notes). During prefill, earlier linear layers feed into downstream full-attention KV caches; averaging selected caches to $\tfrac{1}{2}(A+B)$ at query onset therefore tests \emph{query-time cache sufficiency} rather than attributing prefill computation.

Table~\ref{tab:qwen35_hybrid} summarizes the Registry ($N=12, r=8$) and Notes ($N=8, r=8$) probes ($n=20$ streams each) together with a fixed-convolution-midpoint $2\times 2$ factorial on the shared Registry Neutral and Distinct streams. Averaging both caches (Both-Midpoint) yields exactly $0.000$ two-world contrast ($0\%$ strict PJ). Retaining only full-attention KV differences (KV-Only) achieves $20/20$ ($100\%$) argmax PJ in all eight Registry and Notes cells (and $20/20$ strict positive-margin PJ, $\min m > 0$, with zero ties on both Registry Neutral and Distinct cells covered by the $2\times 2$ audit) while preserving $91.8\text{--}95.6\%$ of intact two-world contrast; for both the $2\times 2$ interaction ($+0.028$ $[-0.034, +0.091]$ Neutral; $+0.056$ $[-0.013, +0.131]$ Distinct) and convolution-difference effects ($-0.028$ and $+0.028$), the point estimates were small and the intervals included zero. Retaining only recurrent-state differences (Linear-Only) yields much smaller contrast ($0.356\text{--}0.994$), with a strictly negative paired Distinct$-$Neutral drop on Registry ($-0.219$ $[-0.338, -0.106]$; strict PJ $45\% \to 25\%$, vs.\ argmax $50\% \to 35\%$ due to $1$ and $4$ zero-margin ties). Across the 288 linear heads, our FP32 three-term decomposition closes within $3.36\text{--}4.10\times 10^{-5}$ (replay vs.\ BF16 cache relative error $0.17\%$ on state norm and $7.8\text{--}8.0\%$ on cross-world difference norm). Averaged over the 20 streams at natural gates ($s=0$), $133\text{--}147/288$ heads maintain $R_{\mathrm{scalar}} > 0.10$ whereas only $1\text{--}5/288$ satisfy both $R_{\mathrm{scalar}} > 0.10$ and $\bar{\beta} \ge 0.50$ (high-retention mean $\bar{\beta}=0.109\text{--}0.139$, $\rho_{\mathrm{proj}}=0.769\text{--}0.809$). Under natural gates, surgical projection restoration inside Linear-Only vs.\ key-rotated sham is inconclusive across all four Toggle/Distinct cells (95\% CIs cross zero: Registry $-0.006$ $[-0.219, +0.213]$ and $+0.094$ $[-0.081, +0.269]$; Notes $+0.081$ $[-0.131, +0.294]$ and $+0.131$ $[-0.081, +0.344]$). Globally shifting suffix write-gate logits across all 18 linear layers ($s=+4.0$, $n=12$ Registry streams) moves $84\text{--}105/288$ heads into $(R_{\mathrm{scalar}}>0.10, \bar{\beta}\ge 0.50)$ while Full Hybrid candidate PJ stays $100\%$ (Distinct contrast $10.05 \to 8.44$, Toggle $11.02 \to 12.39$, reflecting total multi-layer shift effects rather than a RET6-equivalent targeted ablation).

\begin{table}[htbp]
\centering
\caption{Query-time cache-sufficiency diagnostic on frozen Qwen3.5-2B ($n=20$/template; 18 Gated-DeltaNet + 6 full-attention layers). Panel~A completes the fixed-convolution-midpoint $2\times 2$ check on Registry with strict positive-margin PJ ($\min m > 0$); Panel~B lists 288-head stream-averaged gate profiles and Notes cache contrasts.}
\label{tab:qwen35_hybrid}
\small
\begin{tabular}{@{}p{0.26\textwidth}p{0.21\textwidth}p{0.21\textwidth}p{0.22\textwidth}@{}}
\toprule
\multicolumn{4}{@{}l}{\textit{Panel A: Registry ($N=12, r=8$, $n=20$) Fixed-Conv-Midpoint $2\times 2$ Audit (Strict PJ\% / Contrast [95\% CI])}} \\
Cache Arm at Query Onset & EqualLen-Neutral & EqualLen-Distinct & Paired Dist.$-$Neut. CI \\
\midrule
Both-Midpoint (KV/Lin/Conv mid) & $0.0\%$ / $0.000$ $[0.000, 0.000]$ & $0.0\%$ / $0.000$ $[0.000, 0.000]$ & --- \\
Linear-Only (Lin intact) & $45.0\%$ / $0.625$ $[0.506, 0.750]$ & $25.0\%$ / $0.406$ $[0.344, 0.475]$ & $-0.219$ $[-0.338, -0.106]$ \\
KV-Only (KV intact) & $100\%$ / $13.42$ $[12.61, 14.28]$ & $100\%$ / $9.80$ $[9.04, 10.61]$ & $-3.619$ $[-4.119, -3.138]$ \\
KV+Linear (Conv mid) & $100\%$ / $14.07$ $[13.22, 14.97]$ & $100\%$ / $10.26$ $[9.49, 11.08]$ & $-3.809$ $[-4.366, -3.272]$ \\
Full Hybrid (all intact) & $100\%$ / $14.04$ $[13.19, 14.95]$ & $100\%$ / $10.29$ $[9.51, 11.12]$ & $-3.753$ $[-4.300, -3.216]$ \\
\midrule
\multicolumn{4}{@{}l}{\textit{Panel B: Natural-Gate 288-Head Profile ($s=0$, $n=20$) and Notes ($N=8, r=8$) Cache Contrasts}} \\
Template \& Condition & Full / KV / Lin Contrast & $R_{\mathrm{scalar}}>0.10$ (Quad.\ $\bar{\beta}\ge 0.5$) & Hi-Ret $\bar{\beta}$ / $\rho_{\mathrm{proj}}$ \\
\midrule
Registry Neutral & $14.04$ / $13.42$ / $0.625$ & $133/288$ ($3/288$) & $0.132$ / $0.769$ \\
Registry Toggle & $11.17$ / $10.67$ / $0.538$ & $147/288$ ($1/288$) & $0.109$ / $0.809$ \\
Registry Distinct & $10.29$ / $9.80$ / $0.406$ & $136/288$ ($5/288$) & $0.139$ / $0.790$ \\
Notes Neutral & $15.41$ / $14.55$ / $0.675$ & $139/288$ ($4/288$) & $0.133$ / $0.774$ \\
Notes Toggle & $10.11$ / $9.51$ / $0.450$ & $145/288$ ($1/288$) & $0.110$ / $0.801$ \\
Notes Distinct & $9.16$ / $8.70$ / $0.356$ & $135/288$ ($3/288$) & $0.133$ / $0.779$ \\
\bottomrule
\end{tabular}
\end{table}

\clearpage
\subsection{Empirical Boundaries, Key Drift, and MediaWiki Replay (Section~\ref{sec:boundaries})}
\label{app:boundaries}

\paragraph{Key Drift, Cross-Head Mismatch, and Partial Lookup Audits.}
We verify the boundary theorems of Section~\ref{sec:boundaries} across four controlled probes (Table~\ref{tab:boundaries_drift_lookup}):
(i) fresh per-round key drift ($d_k=64, d_v=32, N=96, M=95$, 32 trials) across all 20 $(c,r)$ cells ($c\in\{0.99,0.95,0.90,0.80\}$, $r\in\{2,4,8,16,32\}$);
(ii) a 4-head, 4-target cross-head routing mismatch check ($N=96$/head, $r=16$);
(iii) an FP64 algebraic self-readout identity check ($W_{t-1}k_t$ vs.\ $\beta=1$ Delta); and
(iv) offline collision-ranked partial exact lookups and old-value noise injection on 30 MultiWOZ~2.4 windows (M100, $8\times 128\times 64$).

\begin{table}[htbp]
\centering
\caption{Quantitative summary of key-drift, cross-head mismatch, self-readout, and partial-lookup boundary audits (companion to Section~\ref{sec:boundaries} and Figure~\ref{fig:drift}).}
\label{tab:boundaries_drift_lookup}
\small
\begin{tabular}{@{}p{0.34\textwidth}cccc@{}}
\toprule
\multicolumn{5}{@{}l}{\textit{Panel A: Independent Per-Round Key Drift at $r=32$ ($d_k=64, d_v=32, N=96, M=95$, 32 trials)}} \\
Method / Diagnostic & $c = 0.99$ & $c = 0.95$ & $c = 0.90$ & $c = 0.80$ \\
\midrule
ExactMove accuracy & $90.6\%$ & $100.0\%$ & $100.0\%$ & $96.9\%$ \\
Naive Exact-Diff accuracy & $71.9\%$ & $28.1\%$ & $12.5\%$ & $9.4\%$ \\
Delta accuracy & $0.0\%$ & $0.0\%$ & $3.1\%$ & $6.3\%$ \\
20-cell RMS check ($r \in \{2,4,8,16,32\}$) & \multicolumn{4}{p{0.58\textwidth}}{Empirical / Thm.~\ref{thm:bound} ratio $0.9961\text{--}1.0062$ (within $0.62\%$; $46.47$ vs.\ $46.46$ at $c=0.80, r=32$)} \\
\midrule
\multicolumn{5}{@{}l}{\textit{Panel B: Cross-Head Routing Mismatch, FP64 Self-Readout, and MultiWOZ Partial/Noisy Lookups}} \\
Audit & \multicolumn{4}{l}{Measured Result} \\
\midrule
4-head mismatch ($N=96$/head, $r=16$) & \multicolumn{4}{p{0.58\textwidth}}{Exact-Diff: $1.00, 0.00, 0.25$ at $p_{\mathrm{miss}} \in \{0.00, 0.05, 0.15\}$ vs.\ Delta: $0.00$} \\
FP64 self-readout ($W_{t-1}k_t$ vs.\ $\beta=1$ Delta) & \multicolumn{4}{p{0.58\textwidth}}{Max algebraic discrepancy $0.000 \times 10^0$} \\
MultiWOZ~2.4 M100 (30 win., $8{\times}128{\times}64$) & \multicolumn{4}{p{0.58\textwidth}}{Partial exact ($10\%$ or $25\%$ collision-ranked writes): $9/30$ each vs.\ pure Delta $10/30$ and full ED $21/30$} \\
MultiWOZ~2.4 M100 old-value noise & \multicolumn{4}{p{0.58\textwidth}}{Injecting $10\%$ old-value noise into full Exact-Diff reduces unchanged accuracy from $21/30$ to $15/30$} \\
\bottomrule
\end{tabular}
\end{table}

\begin{figure}[htbp]
  \centering
  \includegraphics[width=0.92\textwidth]{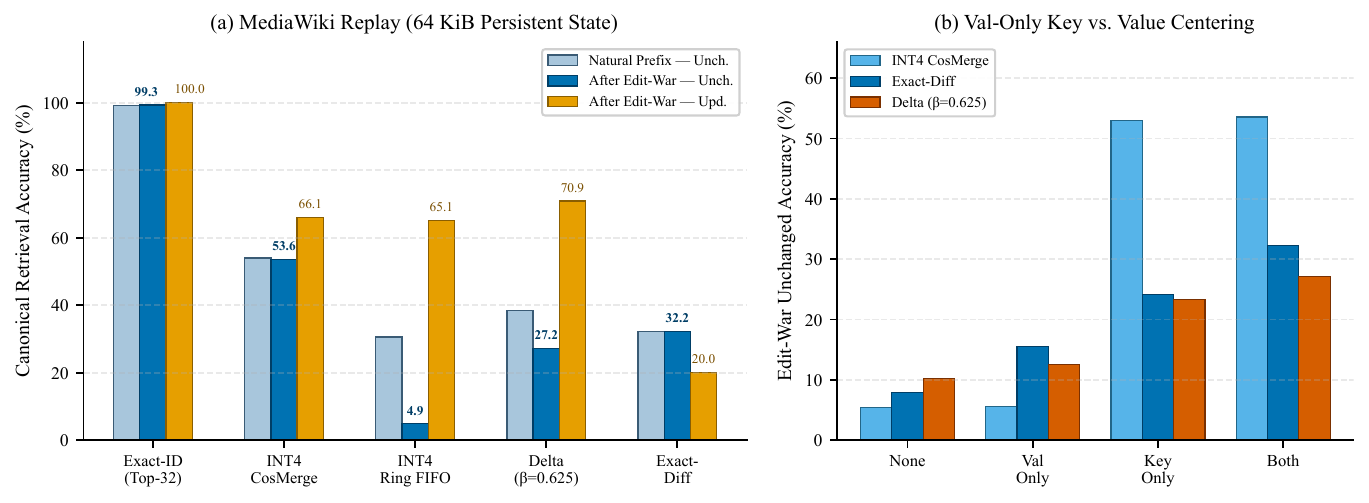}
  \caption{MediaWiki replay at a 64\,KiB persistent-state budget (50 locked pages, $N_{\mathrm{active}}=3{,}037$; companion to Table~\ref{tab:mw64}). (a) Canonical unchanged and updated recall. (b) Validation-only key and value centering ablation.}
  \label{fig:mw64}
\end{figure}

\paragraph{MediaWiki Replay and 128\,KiB Simulation.}
The locked 64\,KiB MediaWiki replay covers 71 Wikipedia Infobox pages ($4{,}139$ events, $621$ updates, $131$ rollbacks; $3{,}069$ global / $2{,}576$ test values) embedded with frozen Qwen3-Embedding-0.6B and split into 21 validation and 50 test pages ($N_{\mathrm{active}} = 3{,}037$: $2{,}707$ unchanged $+ 330$ updated; natural prefix $L=3{,}533$, extending to $L=7{,}005$ after 7 edit-war passes; validation-calibrated alias resolver $\tau=0.45$ with 263 explicit aliases). The 64\,KiB budget bounds persistent state only (excluding the shared candidate tracker and value dictionary; Table~\ref{tab:app_bytes}), and INT4 CosMerge expands to $481{,}440\,$B in float32 at runtime. Key centering alone drives CosMerge ($5.5\% \to 52.9\%$), whereas both key and value centering aid Exact-Diff ($7.9\% \to 24.1\%$ / $15.5\% \to 32.2\%$; Figure~\ref{fig:mw64}).

In a separate 128\,KiB Python transactional simulation using a PostgreSQL before/after interface (updates uniform on the top 20\% hot rows, with separate random initializations across $L$), we test regimes above archive capacity. Table~\ref{tab:boundaries_mediawiki_pg} consolidates the paired MediaWiki page contrasts and the 128\,KiB simulation results.

\begin{table}[htbp]
\centering
\caption{Paired test-page contrasts for the locked 64\,KiB MediaWiki replay (50 test pages on one shared chronological stream; companion to Table~\ref{tab:mw64}) and capacity-overflow diagnostics for the 128\,KiB PostgreSQL transactional simulation.}
\label{tab:boundaries_mediawiki_pg}
\small
\begin{tabular}{@{}p{0.27\textwidth}p{0.22\textwidth}p{0.44\textwidth}@{}}
\toprule
\multicolumn{3}{@{}l}{\textit{Panel A: Locked 64\,KiB MediaWiki Replay (50 Test Pages, $N_{\mathrm{active}}=3{,}037$)}} \\
Comparison / Metric & Scope & Result (with Paired 95\% CI) \\
\midrule
INT4 CosMerge slots & Full test stream & Merges correlated keys into $1{,}629$ slots, zero evictions \\
ED $-$ INT4 CosMerge & Unchanged ($50/50$ lost) & $32.21\%$ vs.\ $53.56\%$ ($-21.35\,$pp $[-25.22, -17.59]$) \\
ED $-$ INT4 CosMerge & Updated ($45/50$, 5 ties) & $66/330 = 20.00\%$ vs.\ $218/330 = 66.06\%$ ($-46.06\,$pp $[-53.94, -39.78]$) \\
ED $-$ INT4 CosMerge & Explicit aliases & Binding-weighted paired CIs include zero (updated micro $[-18.03, 0.00]\,$pp; page macro $[-25.58, -0.44]\,$pp) \\
ED vs.\ Delta ($\beta=0.625$) & Edit-war unch.\ drift & $+0.07\,$pp vs.\ $-11.30\,$pp net drift ($+5.06\,$pp $[+1.28, +8.96]$ at edit-war) \\
ED $-$ Delta ($\beta=0.625$) & Updated bindings & $-50.91\,$pp $[-56.96, -45.56]$ \\
Exact-ID (alias-resolved) & All $3{,}037$ / $263$ aliases & $53.5\% / 57.6\%$ (unch./upd.) vs.\ $19.9\% / 33.3\%$ on explicit aliases \\
\midrule
\multicolumn{3}{@{}l}{\textit{Panel B: 128\,KiB PostgreSQL Transactional Simulation (Top-20\% Hot Updates)}} \\
Arm & Budget / Capacity & Accuracy Across Load $N$ \\
\midrule
Exact-ID ($9\,$B payload) & Cap $14{,}561$ entries & $100.0\%$ canonical accuracy for all $N \in [1{,}000, 6{,}500]$ \\
Packed INT4 CosMerge & Cap $4{,}032$ entries & $96.3\%$ balanced at $N=1{,}500, L=12{,}000$; drops to $49.0\% / 49.5\%$ at $N=4{,}500 / 6{,}500$ \\
Exact-Diff ($64{\times}32{\times}32$) & Dense state (no cap) & $70.0\% / 58.8\%$ at $N=4{,}500 / 6{,}500$ on orthogonalized keys \\
Raw vector aliases & CosMerge vs.\ ED & $9.5\%$ vs.\ $8.8\%$ (without a shared resolver) \\
\bottomrule
\end{tabular}
\end{table}

\begin{table}[htbp]
\centering
\caption{Exact 64\,KiB ($65{,}536\,$B) persistent byte accounting for MediaWiki replay. Shared embedding caches, causal candidate tracker, and external uint16 value-ID dictionary sit outside the persistent state budget.}
\label{tab:app_bytes}
\resizebox{\textwidth}{!}{%
\begin{tabular}{@{}llrrrl@{}}
\toprule
Arm & Persistent State Layout & B/Entry & Header & Strict Cap & Notes \\
\midrule
Exact-Diff / Delta & $8\times 128\times 32$ BF16 tensor ($65{,}536\,$B) & --- & 0\,B & --- & Dense tensor \\
INT4 CosMerge & $16\,$B INT4k + $16\,$B INT4v + $0.5\,$B head + $4\,$B ts + $0.5\,$B pad & 37.0 & 16\,B & 1,770 & Encoded 32.5\,B $\Rightarrow$ 2,016; runtime float32 $481{,}440\,$B \\
INT4 Ring FIFO & Circular FIFO ring (no per-entry timestamp) & 32.5 & 16\,B & 2,016 & FIFO order via ring cursor \\
Exact-ID (Open Addr.) & $8\,$B uint64 hash + $2\,$B uint16 val + $4\,$B uint32 ts ($\le 75\%$ load) & 14.0/slot & 16\,B & 3,510 & $4{,}680$ slots; compact 14\,B $\Rightarrow$ 4,680; payload 10\,B $\Rightarrow$ 6,552 \\
\bottomrule
\end{tabular}}
\end{table}

\subsection{Reproducibility and AI Assistance Disclosure}
\label{app:repro}

All held-out test splits, bootstrap seeds, and per-stream archives were locked prior to reporting; code and verification scripts will be released publicly. Generative AI assistants were used to help with experiment scripting, automated consistency checks, plotting, and manuscript editing; all theorems, proofs, experimental protocols, and numerical claims were independently verified by the authors, who take full responsibility for the final content.

%% file: references.bib
@inproceedings{schlag2021linear,
  title={Linear Transformers Are Secretly Fast Weight Programmers},
  author={Schlag, Imanol and Irie, Kazuki and Schmidhuber, J{\"u}rgen},
  booktitle={International Conference on Machine Learning (ICML)},
  pages={9355--9366},
  year={2021}
}

@inproceedings{katharopoulos2020transformers,
  title={Transformers are {RNN}s: Fast Autoregressive Transformers with Linear Attention},
  author={Katharopoulos, Angelos and Vyas, Apoorv and Pappas, Nikolaos and Fleuret, Fran{\c{c}}ois},
  booktitle={International Conference on Machine Learning (ICML)},
  pages={5156--5165},
  year={2020}
}

@inproceedings{yang2024parallelizing,
  title={Parallelizing Linear Transformers with the Delta Rule over Sequence Length},
  author={Yang, Songlin and Wang, Bailin and Zhang, Yu and Shen, Yikang and Kim, Yoon},
  booktitle={Advances in Neural Information Processing Systems (NeurIPS)},
  year={2024}
}

@inproceedings{yang2025gated,
  title={Gated Delta Networks: Improving {M}amba2 with Delta Rule},
  author={Yang, Songlin and Kautz, Jan and Hatamizadeh, Ali},
  booktitle={International Conference on Learning Representations (ICLR)},
  year={2025}
}

@article{schmidhuber1992learning,
  title={Learning to Control Fast-Weight Memories: An Alternative to Dynamic Recurrent Networks},
  author={Schmidhuber, J{\"u}rgen},
  journal={Neural Computation},
  volume={4},
  number={1},
  pages={131--139},
  year={1992}
}

@inproceedings{gu2024mamba,
  title={Mamba: Linear-Time Sequence Modeling with Selective State Spaces},
  author={Gu, Albert and Dao, Tri},
  booktitle={Conference on Language Modeling (COLM)},
  year={2024}
}

@inproceedings{dao2024transformers,
  title={Transformers are {SSM}s: Generalized Models and Efficient Algorithms Through Structured State Space Duality},
  author={Dao, Tri and Gu, Albert},
  booktitle={International Conference on Machine Learning (ICML)},
  year={2024}
}

@article{hopfield1982neural,
  title={Neural Networks and Physical Systems with Emergent Collective Computational Abilities},
  author={Hopfield, John J.},
  journal={Proceedings of the National Academy of Sciences},
  volume={79},
  number={8},
  pages={2554--2558},
  year={1982}
}

@inproceedings{ramsauer2021hopfield,
  title={Hopfield Networks is All You Need},
  author={Ramsauer, Hubert and Sch{\"a}fl, Bernhard and Lehner, Johannes and Seidl, Philipp and Widrich, Michael and Gruber, Lukas and Holzleitner, Markus and Pavlovi{\'c}, Milena and Sandve, Geir Kjetil and Greiff, Victor and Kreil, David and Kopp, Michael and Klambauer, G{\"u}nter and Brandstetter, Johannes and Hochreiter, Sepp},
  booktitle={International Conference on Learning Representations (ICLR)},
  year={2021}
}

@article{strohmer2009randomized,
  title={A Randomized {K}aczmarz Algorithm with Exponential Convergence},
  author={Strohmer, Thomas and Vershynin, Roman},
  journal={Journal of Fourier Analysis and Applications},
  volume={15},
  number={2},
  pages={262--278},
  year={2009}
}

@article{oswald2015convergence,
  title={Convergence Analysis for {K}aczmarz-Type Methods in a {H}ilbert Space Framework},
  author={Oswald, Peter and Zhou, Weiqi},
  journal={Linear Algebra and its Applications},
  volume={478},
  pages={131--161},
  year={2015}
}

@article{prekopa1973logarithmic,
  title={On Logarithmic Concave Measures and Functions},
  author={Pr{\'e}kopa, Andr{\'a}s},
  journal={Acta Scientiarum Mathematicarum},
  volume={34},
  pages={335--343},
  year={1973}
}

@article{saumard2014log,
  title={Log-Concavity and Strong Log-Concavity: A Review},
  author={Saumard, Adrien and Wellner, Jon A.},
  journal={Statistics Surveys},
  volume={8},
  pages={45--114},
  year={2014}
}

@article{bobkov2015concentration,
  title={On Concentration Functions of Random Variables},
  author={Bobkov, Sergey G. and Chistyakov, Gennadiy P.},
  journal={Journal of Theoretical Probability},
  volume={28},
  number={3},
  pages={976--988},
  year={2015}
}

@inproceedings{ye2022multiwoz,
  title={Multi{WOZ} 2.4: A Multi-Domain Task-Oriented Dialogue Dataset with Essential Annotation Corrections to Improve State Tracking Evaluation},
  author={Ye, Fanghua and Manotumruksa, Jarana and Yilmaz, Emine},
  booktitle={Annual Meeting of the Special Interest Group on Discourse and Dialogue (SIGDIAL)},
  pages={351--360},
  year={2022}
}

@article{qwen3embedding2025,
  title={{Qwen3} Embedding: Advancing Text Embedding and Reranking Through Foundation Models},
  author={Zhang, Yanzhao and Li, Mingxin and Long, Dingkun and Zhang, Xin and Lin, Huan and Yang, Baosong and Xie, Pengjun and Yang, An and Liu, Dayiheng and Lin, Junyang and Huang, Fei and Zhou, Jingren},
  journal={arXiv preprint arXiv:2506.05176},
  year={2025}
}

@inproceedings{jelassi2024repeat,
  title={Repeat After Me: Transformers Are Better Than State Space Models at Copying},
  author={Jelassi, Samy and Brandfonbrener, David and Kakade, Sham M. and Malach, Eran},
  booktitle={International Conference on Machine Learning (ICML)},
  year={2024}
}

@inproceedings{arora2024zoology,
  title={Zoology: Measuring and Improving Recall in Efficient Language Models},
  author={Arora, Simran and Eyuboglu, Sabri and Timalsina, Aman and Johnson, Isys and Poli, Michael and Zou, James and Rudra, Atri and R{\'e}, Christopher},
  booktitle={International Conference on Learning Representations (ICLR)},
  year={2024}
}

@article{du2025mom,
  title={{MoM}: Linear Sequence Modeling with Mixture-of-Memories},
  author={Du, Jusen and Sun, Weigao and Lan, Disen and Hu, Jiaxi and Cheng, Yu},
  journal={arXiv preprint arXiv:2502.13685},
  year={2025}
}

@article{gdn2_2026,
  title={Gated {D}elta{N}et-2: Decoupling Erase and Write in Linear Attention},
  author={Hatamizadeh, Ali and Choi, Yejin and Kautz, Jan},
  journal={arXiv preprint arXiv:2605.22791},
  year={2026}
}

@article{kda2025,
  title={Kimi Linear: An Expressive, Efficient Attention Architecture},
  author={{Kimi Team} and Zhang, Yu and Lin, Zongyu and Yao, Xingcheng and Hu, Jiaxi and Meng, Fanqing and Liu, Chengyin and Men, Xin and Yang, Songlin and Li, Zhiyuan and others},
  journal={arXiv preprint arXiv:2510.26692},
  year={2025}
}

@article{eda2026,
  title={Erase-then-Delta Attention: Decoupling Erase and Write Addresses in Delta-Rule Linear Attention},
  author={Li, Xiao and Zhang, Chengruidong and Luo, Hao and Lin, Xi and Wang, Zekun and Qiu, Zihan and Mao, Yunfei and Chen, Langshi and Yuan, Man and Sun, Minmin and Jiang, Huiqiang and Zhang, Siqi and Men, Rui and Hu, Wei and Cheng, Gong and Zheng, Bo and Liu, Dayiheng and Zhou, Jingren},
  journal={arXiv preprint arXiv:2606.26560},
  year={2026}
}

@article{howlinearremembers2026,
  title={How Linear Attention Remembers},
  author={Lee, Kichang and Park, JaeYeon and Kim, Songkuk and Ko, JeongGil},
  journal={arXiv preprint arXiv:2609.33093},
  year={2026}
}

@article{statebench2026,
  title={A Fine-Grained Hierarchy and Benchmark for State Tracking in Language Models},
  author={Petty, Jackson and Merrill, William and Sabharwal, Ashish},
  journal={arXiv preprint arXiv:2611.03094},
  year={2026}
}

@article{zhang2026sila,
  title={{SILA}: Enhancing Long-Context Retrieval Capability of Linear Attention via Selective Ignoring},
  author={Zhang, Jiayu and Chen, Shuyang and Zheng, Qian and Yan, Rui and Pan, Gang and Tang, Huajin},
  journal={OpenReview preprint},
  year={2026}
}

@article{lindqvist2026eliciting,
  title={Eliciting the Recall Capacity of Linear Attention},
  author={Lindqvist, Johan and Orvieto, Antonio},
  journal={arXiv preprint arXiv:2611.32969},
  year={2026}
}

@article{zou2026kla,
  title={{Kaczmarz} Linear Attention},
  author={Zou, Jiaxuan and Ren, Ruifeng and Liu, Yong},
  journal={arXiv preprint arXiv:2605.08587},
  year={2026}
}

@inproceedings{merrill2024illusion,
  title={The Illusion of State in State-Space Models},
  author={Merrill, William and Petty, Jackson and Sabharwal, Ashish},
  booktitle={International Conference on Machine Learning (ICML)},
  year={2024}
}

@inproceedings{tumma2026preconditioned,
  title={Preconditioned {DeltaNet}: Curvature-Aware Sequence Modeling for Linear Recurrences},
  author={Tumma, Neehal and Loo, Noel and Rus, Daniela},
  booktitle={International Conference on Machine Learning (ICML)},
  year={2026}
}

@inproceedings{nichani2025understanding,
  title={Understanding Factual Recall in Transformers via Associative Memories},
  author={Nichani, Eshaan and Lee, Jason D. and Bietti, Alberto},
  booktitle={International Conference on Learning Representations (ICLR)},
  year={2025}
}

@misc{qwen3next2025,
  title={{Qwen3-Next}: Towards Ultimate Training \& Inference Efficiency},
  author={{Qwen Team}},
  howpublished={Qwen Technical Blog},
  year={2025}
}
